\documentclass[times, review, 10pt]{elsarticle}
\usepackage{rotating}
\usepackage{amssymb}
\usepackage[fleqn]{amsmath}
\usepackage{graphicx}
\usepackage{amsmath}
\usepackage{longtable}
\usepackage{a4wide}
\usepackage{subcaption}
\usepackage{mathtools}
\usepackage{pifont}
\usepackage{soul}
\usepackage{algorithmic}
\usepackage{algorithm}
\usepackage{xcolor}
\usepackage{color}
\usepackage{lineno}
\usepackage{makecell} 
\usepackage{pdflscape}
\usepackage{adjustbox}
\usepackage[utf8]{inputenc}
\usepackage{tabularx}
\usepackage{setspace}
\usepackage{blindtext}
\usepackage{multirow}
\usepackage{notoccite} 
\usepackage{lscape} 
\usepackage{caption} 
\usepackage{mwe}
\usepackage{tikz}
\usetikzlibrary{shapes,arrows}
\usepackage{xcolor}
\usepackage{booktabs}
\usepackage{hyperref}
\usepackage{booktabs}
\usepackage{makecell}
\usepackage{array}
\usepackage{xcolor}
\usepackage{booktabs}
\usepackage{makecell}

\usepackage{booktabs}
\usepackage{caption}
\usepackage{xcolor}

\usepackage{amsthm}

\newcommand{\RNum}[1]{\lowercase\expandafter{\romannumeral #1\relax}}
\newcommand{\RNumU}[1]{\uppercase\expandafter{\romannumeral #1\relax}}

\usepackage{algorithm}
\usepackage{algorithmic}

\usepackage{natbib}
\journal{Elsevier}

\begin{document}
\begin{frontmatter}

\title{\texorpdfstring
{$\mathbf{CoreX}$-RdNN: A Unified Framework for Stable, Balanced, and Structured Shallow \& ensemble deep Randomized Learning}
{CoreX-RdNN: A Unified Framework for Stable, Balanced, and Structured Shallow and ensemble deep Randomized Learning}}

\author[inst1]{A. Rahaman}
\ead{phd2401141001@iiti.ac.in}
\author[inst1]{M. Sajid}
\ead{phd2101241003@iiti.ac.in}
\author[inst1]{M. Tanveer\corref{Correspondingauthor}}
\ead{mtanveer@iiti.ac.in}

\affiliation[inst1]{organization={Department of Mathematics, Indian Institute of Technology Indore},
            addressline={Simrol}, 
            city={Indore},
            postcode={453552}, 
            state={Madhya Pradesh},
            country={India}}
            \cortext[Correspondingauthor]{Corresponding author}

\begin{abstract}
{Random vector functional link (RVFL) networks enable
efficient training by keeping the random input-to-hidden weights fixed
and estimating only the output weights using standard ridge regularization.
The output layer of RVFL combines the hidden features with the original
inputs, which reach it through the direct link. However, extreme hidden
activations in RVFL networks can influence the model's predictions, and
direct links can carry redundant information from correlated inputs,
which can hinder prediction. Standard ridge regularization also penalizes
output weights individually, even when the corresponding features are
strongly related.} To address these limitations, we propose the $\mathbf{Core}$
$\mathbf{E\!x}$tension of RVFL ($\mathbf{CoreX}$-RVFL), a unified
framework {with three complementary modules.}
$(i)$ $\mathbf{CoreX}$-RVFL-S (\textit{Stabilization Module})
{uses the mean of the non-extreme activations of each
hidden feature and centers all activations of that feature using this
mean, so that extreme activations have less influence on the center
used for the output layer.}
$(ii)$ $\mathbf{CoreX}$-RVFL-B (\textit{Balancing Module})
{uses signed Pearson correlation to select input
features for the direct link and thereby limit the redundant
information passed to the output layer.}
$(iii)$ $\mathbf{CoreX}$-RVFL-G (\textit{Graph Structuring Module})
{incorporates relationships among the combined input
and hidden features into output-weight estimation. It connects pairs
of features in an undirected graph when their absolute Pearson
correlation exceeds a threshold. The resulting graph Laplacian
penalizes differences between the output-weight vectors of connected
features.}
We further introduce $\mathbf{CoreX}$- ensemble deep RVFL ($\mathbf{CoreX}$-edRVFL), which
{applies the same modules at each layer of an ensemble deep network and combines the layer predictions by majority voting.
On 39 multiclass and 34 binary UCI datasets, $\mathbf{CoreX}$-RVFL
achieves the highest mean accuracies of 80.10\% and 85.31\%,
respectively. On the two deep benchmark groups of 12 and 8 datasets,
$\mathbf{CoreX}$-edRVFL achieves the highest mean accuracies of
84.28\% and 80.22\%, respectively.}
Code is available at \url{https://github.com/mtanveer1/CoreX-RdNN}.
\end{abstract}

\end{frontmatter}

\section{{Introduction}}
{The randomized neural networks (RdNNs) \cite{zhang2016survey} represent a class of machine learning models that leverage randomization to achieve high computational efficiency while preserving strong theoretical guarantees, including the universal approximation property \cite{igelnik1995stochastic}.} RdNNs are developed to overcome the fundamental limitations of conventional neural networks, which depend on backpropagation (BP) driven iterative  \cite{VANTHIEU2025130898}. BP training paradigm requires repeated gradient computations, making it computationally expensive, prone to local minima, and highly sensitive to hyperparameter selection, including learning rate and weight initialization \cite{carvalho2011metaheuristics}.

{To address these challenges, RdNNs such as the random vector functional link (RVFL) neural network \cite{pao1994learning} adopt a non-iterative learning framework, wherein a subset of network parameters, typically input weights and biases, is randomly assigned based on some predefined probability distributions, while only a small fraction of parameters undergo optimization \cite{suganthan2021origins}, significantly reducing training complexity, accelerating convergence, and enhancing the network’s robustness to initialization \cite{SARKAR2025110201}. Unlike conventional neural networks, RVFL incorporates direct links between the input and output layers, serving as a built-in regularization mechanism that enhances generalization \cite{sajid2025rvfl}. RVFL utilizes a single hidden layer with fixed, randomly initialized input-to-hidden weights, aligning with the principles of Occam’s Razor and PAC learning theory, while simultaneously reducing the number of trainable parameters \cite{MAURYA2026116097}. Crucially, RVFL optimizes only the output layer weights, typically using pseudo-inverse or least-squares methods \cite{KUMAR2026111453}, making it a computationally efficient yet effective learning framework \cite{11342307}.}

{{Owing to the distinctive architecture of RVFL, numerous studies have focused on enhancing its performance through shallow, deep, and ensemble deep \cite{GANAIE2022105151} variants, enabling its application across a wide range of domains \cite{Tanveer2024}.} A detailed overview of these developments is presented in Section \ref{Sec:Literature}. Over time, RVFL networks and their extensions have addressed several limitations of conventional artificial neural networks (ANNs), offering computationally efficient and effective learning models \cite{malik2023random}. Nevertheless, key challenges persist, constraining their stability, robustness, and generalization. (i) A key issue lies in the hidden layer outputs, which are derived from randomly generated input-to-hidden weights. This randomness can lead to unstable classifiers and noisy feature representations, resulting in inconsistent performance across datasets \cite{akhtar2026cawi}. (ii) In addition, the RVFL architecture incorporates a direct input-to-output connection, intended to preserve raw input information. While this facilitates comprehensive feature utilization, it overlooks inter-feature dependencies. When input features are highly correlated, the model may become biased, favoring dominant features and diminishing the influence of other informative inputs. This leads to reduced adaptability and weaker generalization in diverse or unseen scenarios. (iii) Furthermore, during the estimation of output layer weights, RVFL disregards potential correlations among the features of the concatenated input-hidden features. Ignoring these relationships may hinder the model’s ability to capture the underlying data structure effectively. }

{Motivated by these challenges, this paper presents structured, {unbiased}, robust, and stable shallow and ensemble deep  RVFL frameworks, addressing three critical limitations:} (i) instability of hidden layer outputs, (ii) biased feature dominance in the model, and (iii) lack of intrinsic feature relationship preservation during weight optimization. To the best of our knowledge, no existing RVFL variant simultaneously resolves these issues. To bridge this gap, we propose a suite of modular extensions, collectively termed the $\mathbf{Core}$ E`$\mathbf{x}$'tension of RVFL ($\mathbf{CoreX}$-RVFL) framework.

First, we present $\mathbf{CoreX}$-RVFL-S (\textit{Stabilization Module}), which improves hidden layer stability by estimating a trimmed mean for each hidden feature and subtracting it from every activation arising from random initialization. {Second, we propose $\mathbf{CoreX}$-RVFL-B (Balancing Module), which mitigates biased and imbalanced feature propagation through threshold-based mechanisms derived from statistical properties, thereby ensuring fair feature contributions while retaining essential information.} Third, we introduce $\mathbf{CoreX}$-RVFL-G (Graph Structuring Module), which incorporates graph-based Laplacian regularization to embed inter-feature relationships into the learning process. We then integrate these modules into a unified model, $\mathbf{CoreX}$-RVFL, a core extension of RVFL that jointly achieves stability, fairness, and structural awareness. {Building upon this shallow formulation, we further extend the framework to an ensemble deep setting through $\mathbf{CoreX}$-ensemble deep RVFL ($\mathbf{CoreX}$-edRVFL). {$\mathbf{CoreX}$-edRVFL stacks multiple randomized
RVFL blocks and combines the class predictions from all layers by
majority voting.} $\mathbf{CoreX}$-edRVFL improves representational capacity, reduces variance via ensemble averaging, and yields more robust and generalizable predictions.}

\noindent {The main contributions of this paper are summarized as follows:}
\begin{itemize}
\item We propose a family of modular and unified extensions to both the shallow and ensemble deep RVFL frameworks, namely $\mathbf{CoreX}$-RVFL-S, $\mathbf{CoreX}$-RVFL-B, $\mathbf{CoreX}$-RVFL-G, $\mathbf{CoreX}$-RVFL, and $\mathbf{CoreX}$-edRVFL.

\item {$\mathbf{CoreX}$-RVFL-S enhances hidden layer stability by normalizing the feature matrix via a trimming mechanism based on central tendency measures, effectively suppressing noise and controlling variance induced by random initialization. This enhances model robustness and stability, ensuring consistent learning outcomes.}
\item $\mathbf{CoreX}$-RVFL-B selectively incorporates low-correlated input features directly into the output layer using statistical correlation metrics. This mitigates feature dominance and promotes a more balanced and informative representation of features.

\item {$\mathbf{CoreX}$-RVFL-G preserves inter-feature relationships of the extended (concatenated input-hidden) feature space in the output weight matrix by incorporating a graph Laplacian derived from feature correlations.} This enforces cohesive contributions from structured intrinsic features during the training process.

\item {$\mathbf{CoreX}$-RVFL integrates all three modules into a unified framework, jointly ensuring stable hidden representations, balanced feature influence, and structure-aware optimization, which collectively improve robustness and generalization.}

\item $\mathbf{CoreX}$-edRVFL extends the $\mathbf{CoreX}$ paradigm to a deep architecture by stacking multiple randomized RVFL blocks. {Each layer casts one vote for its predicted class,
and the class with the most votes becomes the final prediction
(Figure~\ref{fig:new_edrvfl}).It reduces variance through ensemble averaging, resulting in richer feature abstractions and more stable, generalizable predictions.}

\item {Extensive experiments on diverse UCI benchmark datasets demonstrate the robustness, stability, and strong generalization performance of the proposed models: $\mathbf{CoreX}$-RVFL-S, $\mathbf{CoreX}$-RVFL-B, $\mathbf{CoreX}$-RVFL-G, $\mathbf{CoreX}$-RVFL, and $\mathbf{CoreX}$-edRVFL. Across various scenarios, these models consistently outperform standard shallow, deep, and ensemble RVFL baselines.}
\end{itemize}

\noindent The remainder of this paper is organized as follows: Section \ref{Sec:Literature} reviews recent advancements in RVFL. Section \ref{Sec:Related_work} provides an overview of the RVFL framework. Section \ref{Sec:Proposed_work} presents the mathematical formulation of the proposed models. Section \ref{Sec:Experiments_Results} reports experimental evaluations.
Finally, Section \ref{Sec:Conclusion} summarizes the key findings and outlines future research directions.

\section{{Literature Review}}\label{Sec:Literature}
{
{RdNNs were introduced to address several limitations of traditional artificial neural networks (ANNs) \cite{suganthan2021origins}, and have since been widely adopted across diverse domains, ranging from effective adaptation to vision datasets \cite{10536023} to improved robustness against adversarial attacks \cite{9761760}. Among these, RVFL stands out as a widely used RdNN model due to its distinctive architecture and fast learning capability, which have inspired extensive research aimed at enhancing its performance across various applications. This section provides a concise overview of recent and state-of-the-art (SOTA) shallow and ensemble deep RVFL variants, thereby establishing the motivation for the proposed models.}
}

\subsection{{Shallow RVFL-Based Learning Models}}

{
One significant direction is the integration of fuzziness into RVFL algorithms. Among these, Ganaie et al. \cite{10431593} proposed a graph-embedded intuitionistic fuzzy RVFL network for class imbalance (CI) learning (GE-IFRVFL-CIL) to tackle CI learning. Building on this idea, while GE-IFRVFL-CIL effectively handles CI, interpretability remains a challenge in traditional RVFL models. Decision-making in humans often follows an IF-THEN reasoning approach, which enhances transparency. {To incorporate this interpretability into RVFL, a decision-making neuro-fuzzy RVFL (NF-RVFL) model \cite{10416391} was introduced. By integrating a neuro-fuzzy system into RVFL, this model enhances transparency and makes the decision-making process more understandable and explainable.}
{GE-IFRVFL-CIL adjusts the influence of training samples
through class-dependent weighting, and NF-RVFL uses fuzzy rules to
improve interpretability. Selecting which correlated input features
enter the direct link remains a separate design decision.}
Beyond fuzzy-based enhancements, other approaches have focused on optimizing RVFL’s learning capabilities. For instance, in \cite{10.1007/978-3-030-63823-8_48} the authors presented two models, namely class-var-RVFL and total-var-RVFL, which leverage both the original and the projected randomized space’s dispersion of training data to optimize output layer weights.
{These variance criteria act during output-weight
estimation. How to estimate the center of each hidden feature when
its training activations contain extreme values remains a separate
question.}
Further improvements have been made in nonlinear system identification. The kernel exponentially extended random vector functional link network (KERVFLN) \cite{CHAKRAVORTI2020106117} has been introduced for nonlinear system identification.
{The kernel and input expansion in KERVFLN target
nonlinear system responses. Screening redundant direct-link inputs
in tabular classification falls outside the scope of that study.}
}
{
{Another approach, the discriminative manifold RVFLNN (DMRVFLNN) \cite{LI2021106507}, increases the interclass distances using a soft label matrix.} More recently, researchers have focused on optimizing RVFL’s learning capabilities through novel structural adaptations. Notable advancements include the granular ball RVFL (GB-RVFL) model, the graph-embedding GB-RVFL (GE-GB-RVFL) \cite{SAJID2025111142} model, and the graph random vector functional link based on multiview learning (GRVFL-MV) \cite{TANVEER2025121947} model.
{DMRVFLNN uses a graph to model similarities among
training samples within each class. GE-GB-RVFL models relationships
among groups of samples, and GRVFL-MV uses the geometry of data from
multiple views. These formulations leave open how correlations
among individual input and hidden features in a single tabular
representation can guide the estimation of their output weights.}
}


\subsection{{Deep and Ensemble RVFL-Based Learning Models}}
{
{The RVFL framework has inspired a wide range of research due to its efficiency, simplicity, and effectiveness across diverse tasks \cite{GANAIE2026133112}. Building upon the standard RVFL model, two prominent research directions have emerged to further enhance its capabilities: (i) ensemble learning and (ii) deep learning. In this context, Shi et al. \cite{shi2021random} proposed deep RVFL (dRVFL) and ensemble deep RVFL (edRVFL) networks. The dRVFL extends the conventional RVFL architecture by incorporating multiple hidden layers, enabling the model to capture more complex hierarchical representations of the data. In contrast, edRVFL adopts an implicit ensemble learning strategy, where each hidden layer functions as an individual classifier and their outputs are aggregated, thereby improving stability and predictive performance \cite{KUMARI2026108240}.}
{In the original edRVFL, the same input features enter
several layer-wise predictors through the direct links. Correlated
inputs can therefore supply redundant information to multiple
predictors. The ensemble combines their outputs after each predictor
estimates its weights, leaving hidden-feature centering and direct-link
feature selection as separate choices within each layer.}
}{
Over the years, several edRVFL-based variants have been developed to meet application-specific needs. For instance, Gao et al. \cite{gao2023online} proposed the dynamic edRVFL, incorporating online decomposition, online training, and online dynamic ensemble learning to support streaming data.
{The online decomposition and updates depend on the
order in which observations arrive. Their role is to track changes over
time in sequential forecasting.}
}
{
Cheng et al. \cite{cheng2024ship} tailored edRVFL for predictive analytics in ship order book dynamics, while He et al. \cite{he2023ensemble} developed the model-embedded self-supervised edRVFL (ME-SedRVFL) for underwater acoustic signal processing, particularly for direction-of-arrival (DOA) estimation. These advancements demonstrate the versatility of RVFL and its ensemble variants across domains ranging from healthcare to signal processing. {For single-view tabular classification, both methods
leave relationships among input and hidden features unmodeled when
estimating the output weights at each layer.}
}

\subsection{{Research Gap and Motivation}}
Despite these promising advancements, {the reviewed
studies leave open how to address three issues together in a
single-view tabular RVFL classifier. These are the sensitivity of
hidden-feature centers to extreme activations, redundancy among
direct-link inputs, and how to account for relationships between
features when estimating output weights.}

{Consider a dataset with two columns that record
temperature in degrees Celsius and Fahrenheit. Both columns carry
the same information, and standard RVFL passes both to the output
layer through the direct link. Giving the same measurement two
coefficients can change how strongly ridge regularization limits
its contribution to the prediction. A few extreme training hidden activations can also pull the arithmetic mean of a hidden feature
away from where most of its values lie. If this mean is used for
centering, those few activations can shift the reference point
for every value of the feature passed to the output layer.
Finally, after screening the direct-link inputs, a retained input
and a hidden feature can still be strongly correlated. Standard
ridge regularization penalizes their output weights separately,
leaving their correlation unused in deciding how strongly to
penalize differences between those weights.}

This paper aims to address these challenges through a unified
framework that This paper aims to address these challenges through a unified
framework that {estimates each hidden feature's
center using a trimmed training mean and subtracts that center
from every activation. It reduces redundancy in the direct link
by screening inputs with signed Pearson correlation. Standard ridge
penalizes each feature's output weights separately, leaving feature
correlations out of the penalty. The framework incorporates these
correlations into weight estimation through a graph penalty that
encourages connected features to have similar output weights.}

\section{Related Works}\label{Sec:Related_work}
{In this section, we first introduce the required notation and subsequently present the mathematical formulation of the RVFL framework.}
\subsection{Notation}
Consider the training dataset, denoted as \(({a}_i, {b}_i)\), where \({a}_i \in \mathbb{R}^{1 \times N}\) and \({b}_i \in \mathbb{R}^{1 \times T}\), for \(i = 1, 2, \ldots, M\). Here, \(N\) represents the number of features in each input sample, and \(T\) is the total number of classes in the dataset, while \(M\) indicates the total number of training samples. In the context of classification, \({b}_i\) refers to a one-hot encoded vector that signifies the class label corresponding to the input sample \({a}_i\). We define the collections of all input samples and target values as follows:  \(A=[a_1^t,\ldots,a_M^t]^t\in\mathbb{R}^{M\times N}\) and \(B=[b_1^t,\ldots,b_M^t]^t\in\mathbb{R}^{M\times T}\) $\text{,}$ where the \((\cdot)^t\) represents the transpose operator. These matrices, \({A}\) and \({B}\), encapsulate all input samples and their corresponding target values, respectively. $e$ is the number of hidden nodes.
\subsection{RVFL}
\begin{figure}[ht]
    \centering
    
\scalebox{0.4}{%

\begin{tikzpicture}[x=3cm, y=1.5cm, >=stealth]

\foreach \i in {1,...,3} {
    \node[circle, draw, fill=red!50, minimum size=1.3cm, ultra thick] (I-\i) at (0, -\i) {};
    \node[anchor=east, font=\large] at (I-\i.west) {$ $};
}
\node[align=center, font=\Large] at (0, -4) {$\vdots$};
\node[circle, draw, fill=red!50, minimum size=1.3cm, ultra thick] (I-4) at (0, -5) {};
\node[anchor=east, font=\large] at (I-4.west) {$ $};

\foreach \i in {1,2,3} {
    \node[circle, draw, fill=blue!70, minimum size=1.3cm, ultra thick] (H-\i) at (.5+\i, -7) {};
}
\node[align=center, font=\Large] at (4, -7) {$\cdots$};
\node[circle, draw, fill=blue!70, minimum size=1.3cm, ultra thick] (H-4) at (4.5, -7) {};

\foreach \i in {1,...,3} {
    \node[circle, draw, fill=cyan!50, minimum size=1.3cm, ultra thick] (O-\i) at (6, -\i) {};
    \node[anchor=west, font=\large] at (O-\i.east) {$ $};
}
\node[align=center, font=\Large] at (6, -4) {$\vdots$};
\node[circle, draw, fill=cyan!50, minimum size=1.3cm, ultra thick] (O-4) at (6, -5) {};
\node[anchor=west, font=\large] at (O-4.east) {$ $};

\foreach \i in {1,...,4} {
    \foreach \j in {1,...,4} {
        \draw[gray, ultra thick] (I-\i) -- (H-\j);
    }
}

\foreach \i in {1,...,4} {
    \foreach \j in {1,...,4} {
        \draw[blue, ultra thick] (H-\i) -- (O-\j);
    }
}

\foreach \i in {1,...,4} {
    \foreach \j in {1,...,4} {
        \draw[red, ultra thick] (I-\i) -- (O-\j);
    }
}

\node[align=center, font=\Huge\bfseries] at (-0, 0.2) {\textbf{Input Layer} \\ ${A}$};
\node[align=center, font=\Huge\bfseries] at (6, 0.2) {\textbf{Output Layer} \\ ${E}_2{\beta} = \hat{{B}}$};
\node[align=center, font=\Huge\bfseries] at (3, -8.5) {\textbf{Hidden Layer} \\ ${E}_1 = \sigma({A}{W_1} + {\beta}_1)$};

\node[red, align=center, rotate=0, font=\Huge\bfseries] at (3, -.5) {\textbf{Direct Link}};

\draw[dashed, ultra thick] (-0.5, -0.45) rectangle (0.5, -5.55);
\draw[dashed, ultra thick] (1, -7.7) rectangle (5, -6.3);
\draw[dashed, ultra thick] (5.5, -0.45) rectangle (6.5, -5.55);

\end{tikzpicture}

}
    \caption{Architecture of the RVFL neural network.}
    \label{fig:rvfl_architecture}
\end{figure}
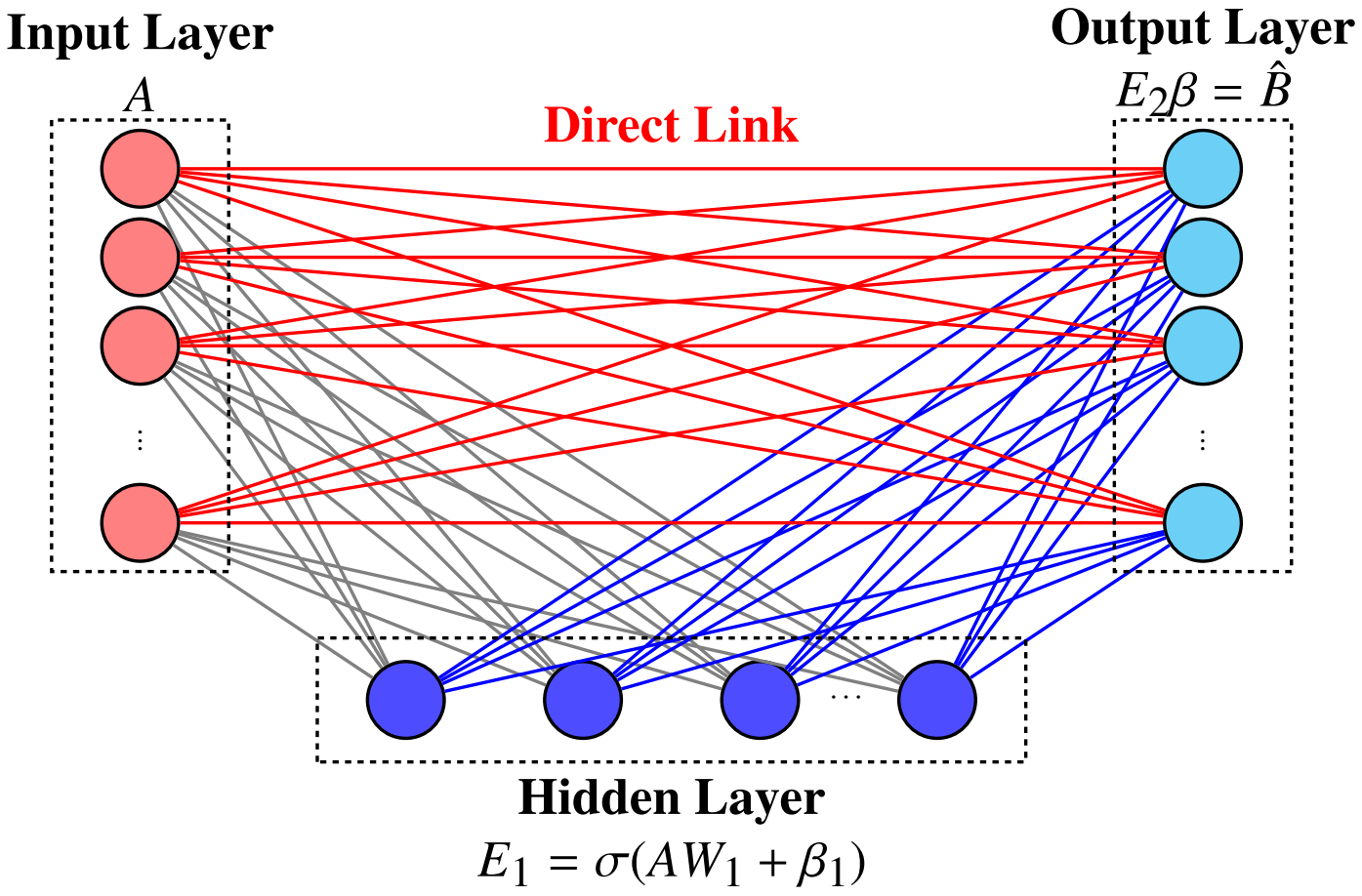

{The RVFL neural network consists of three layers: an input layer, a hidden layer, and an output layer. The weights connecting the input and hidden layers, along with the hidden layer biases, are randomly initialized and remain fixed during the training process.} {The output layer receives inputs from both the hidden layer and the original input features through direct connections, without the inclusion of biases. The output weights are typically estimated using analytical methods such as the Moore–Penrose pseudoinverse or least squares optimization. Figure \ref{fig:rvfl_architecture} illustrates the architectural structure of the RVFL model.}

The hidden layer matrix, represented by \({E_1}\) and its mathematical representation is:
\begin{equation}
{E_1} = \sigma({A} {W}_1 + {\beta}_1)  \in \mathbb{R}^{M \times e}\text{,}
\label{eq:1}
\end{equation}
where \({W}_1 \in \mathbb{R}^{N \times e}\) is a matrix of weights, initialized randomly from a uniform distribution in the range \([-1, 1]\), and \({\beta}_1 \in \mathbb{R}^{M \times e}\) is the bias matrix. The original input features are concatenated with the hidden layer features to form the matrix \({E}_2\), expressed as:
\begin{equation}
{E}_2 = \begin{bmatrix} {A} \mid {E}_1 \end{bmatrix} \in \mathbb{R}^{M \times (N + e)}.
\label{eq:concatenated_features}
\end{equation}
The predicted output \(\hat{{B}}\) is given by:$\hat{{B}} = {E}_2 {\beta},
\label{eq:output_layer}$ where \(\beta \in \mathbb{R}^{(N + e) \times T}\) is the weight matrix connecting the concatenated feature matrix to the output layer.

\section{Proposed Models}\label{Sec:Proposed_work}
{
In this section, we first present the formulation of the proposed
models, followed by their detailed mathematical derivations.
{Standard RVFL and ensemble deep RVFL (edRVFL) serve
as the shallow and deep baselines, respectively.}
We begin with {three proposed single-module extensions
of standard RVFL.} $\mathbf{CoreX}$-RVFL-S {centers
each hidden feature by subtracting its trimmed training mean from
every activation.} Next, $\mathbf{CoreX}$-RVFL-B
{uses signed Pearson correlation to select input
features for the direct link and limit redundant information at the
output layer.} Then, $\mathbf{CoreX}$-RVFL-G introduces graph-based
Laplacian regularization to {account for relationships
among features when estimating the output weights.} Finally, these
three modules are unified into {the proposed shallow
model,} $\mathbf{CoreX}$-RVFL. Subsequently, we extend
$\mathbf{CoreX}$-RVFL to the {edRVFL architecture},
resulting in $\mathbf{CoreX}$-edRVFL, {the proposed
ensemble deep model. It applies the three modules at each layer
and combines the layer-wise predictions by majority voting.}
}

\subsection{\texorpdfstring{$\mathbf{CoreX}$-RVFL-S}{CoreX-RVFL-S}}

\label{subsec:corex_rvfls}
RVFL relies on randomly generated input-to-hidden layer weights, which can lead to unstable hidden representations and increased sensitivity to noisy features when they propagate to the hidden layer. This inherent randomness may result in performance variability and reduced reliability, particularly in critical applications.

{To reduce the influence of extreme activations on the estimated location
of each hidden feature, CoreX-RVFL-S centers each column of the hidden
feature matrix using a two-sided trimmed mean. The trimming ratio
$\alpha$ determines which observations contribute to the estimate of
the center.}

{The training process in the $\mathbf{CoreX}$-RVFL-S begins with the input feature matrix $A$, which generates the hidden layer $E_1$ via a randomly initialized weight matrix $W_1$. Then, the trimmed hidden layer, $E_{{trimmed}}$, is computed using the central mean tendency. Finally, the enhanced trimmed feature matrix constructed by concatenating the input layer and the trimmed hidden layer outputs is passed to the output layer using the output weight matrix $\beta_S \in \mathbb{R}^{(N + e) \times T}$ to generate the final prediction. {The output layer's weight matrix ($\beta_{S_{min}}$) is learned using a closed-form solution, as detailed below.}}

{First, we propose the procedure to construct the trimmed hidden layer $E_{{trimmed}} \in \mathbb{R}^{M \times e}$ by applying a trimmed mean preprocessing technique to the hidden layer $E_1$ features. For each column \(j \in \{1, \dots, e\}\) of 
$E_1$, we extract \(h_j = E_1[:, j]\), sort it in ascending order as \(h_j^{{sorted}} = \text{sort}(h_j)\), and trim \(k = \lfloor \alpha \cdot M \rfloor\) samples from both ends of $h_j$ for estimating the feature-wise center.} {
Here, $\alpha \in [0,0.45]$ denotes the trimming ratio and $\lfloor \cdot \rfloor$
denotes the greatest integer (floor) function. Since a valid
two-sided trimmed mean requires $\alpha<0.5$, we adopt the more conservative
upper bound $\alpha=0.45$. At this maximum trimming level, up to $45\%$ of the observations are removed from each end, corresponding to at most $90\%$ of the data being excluded in total, while at least the central $10\%$ of the observations is retained for estimating the feature-wise center.
Thus, the selected range ensures that a non-vanishing central subset
of the observations is always preserved.
A detailed mathematical justification of this range is provided in
Supplementary Section~S1.2. The trimmed mean is computed as:
}
\begin{align}
\mu_j = \frac{1}{M - 2k} \sum_{i=k+1}^{M-k} h_j^{{sorted}}[i].
\label{eq:2}
\end{align}

{After estimating $\mu_j$ from the central observations, we subtract it
from every entry of the original column:
$E_{\mathrm{trimmed}}[i,j] = E_1[i,j] - \mu_j$ for $i=1,\ldots,M$.
All $M$ activations are retained, including those excluded when
estimating $\mu_j$. Since every entry in column $j$ is shifted by the
same amount, centering preserves the ordering, pairwise differences,
and variance within that column. The centered hidden feature matrix
is then concatenated with the input matrix to form
$E_S = [A \mid E_{\mathrm{trimmed}}]$.} {At prediction time, each new activation of hidden
feature \(j\) is centered by subtracting the stored training center
\(\mu_j\).}

The optimization problem of the proposed $\mathbf{CoreX}$-RVFL-S is formulated as:
\begin{equation}
{\beta_{S_{min}}} = \underset{\beta_S}{\operatorname{argmin}} \frac{\rho}{2} \|{E}_S \beta_S - {B}\|_2^2 + \frac{1}{2} \|\beta_S\|_2^2,
\label{eq:optimization}
\end{equation}
where $\rho$ is the regularization parameter. The closed-form solution for $\beta_S$ is given by:
\begin{align}
\beta_{S_{min}} =
\begin{cases} 
\left( E_S^t E_S + \frac{1}{\rho} I \right)^{-1} E_S^t B, & \text{if } (N + e) \leq M, \\
E_S^t \left( E_S E_S^t + \frac{1}{\rho} I \right)^{-1} B, & \text{if } M < (N + e),
\end{cases}
\label{eq:3}
\end{align}
where $I$ is an identity matrix of conformal dimension.
The procedure is presented in Algorithm \ref{alg:algorithm1}.

\begin{algorithm}
\caption{Algorithm of the proposed \texorpdfstring{$\mathbf{CoreX}$-RVFL-S}{CoreX-RVFL-S} model.}
\label{alg:algorithm1}
\textbf{Input:} Training dataset $A \in \mathbb{R}^{M \times N}$ and trimming constant $\alpha$.\\
\textbf{Output:} Output weights of $\mathbf{CoreX}$-RVFL-S. \\
\vspace{-0.5cm}
\begin{algorithmic}[1]
\STATE Find the hidden layer feature matrix $E_1$ using \eqref{eq:1}.

\STATE \label{alg1:step2} Initialize $E_{{trimmed}}$ as a zero matrix of the same size as $E_1$ and an empty list $\mathcal{L}$.
\STATE for $j = 1$ : $e$.

    \STATE \hspace{1em} {Set $h_j \leftarrow E_1[:,j]$ and form a sorted copy}
    $h_j^{{sorted}} \leftarrow \text{sort}(h_j)$.
    \STATE \hspace{1em} $k = \lfloor \alpha \cdot M \rfloor$.
    \STATE \hspace{1em} Calculate $\mu_j$ using \eqref{eq:2}
    {from entries $k+1$ through $M-k$ of $h_j^{{sorted}}$}.
    \STATE \hspace{1em} $E_{{trimmed}}[:,j] \leftarrow E_1[:,j] - \mu_j$.
    {This centers all $M$ original activations in their original sample order.}
    \STATE \hspace{1em} Append $\mu_j$ to $\mathcal{L}$.

\STATE end for.
\STATE \label{alg1:step9} $E_S \leftarrow \begin{bmatrix} A \mid E_{{trimmed}} \end{bmatrix}$.
\STATE Calculate $\beta_{S_{min}}$ using \eqref{eq:3}.
\end{algorithmic}
\end{algorithm}

\noindent
{\textbf{Complexity of} $\mathbf{CoreX}$-RVFL-S: The time complexity of the proposed $\mathbf{CoreX}$-RVFL-S is mainly influenced by: (i) the need for matrix inversion in \eqref{eq:3} and (ii) the trimming process in the hidden layer.  Following {\cite{SAJID2025111142}}, time required to compute the inverse in  ({\ref{eq:3}}) is $\mathcal{O}(M^3)$ if $M \leq (N + e)$ or $\mathcal{O}((N + e)^3)$ if $(N + e) < M$. In the trimming process, first sorting a column of size $M$ using the time sort algorithm takes $\mathcal{O}(MlogM)$, doing this for $e$ number of columns takes $\mathcal{O}(eMlogM)$. Secondly, to calculate the mean for $e$ number of columns, each less than or equal to $M$ number of entries, it takes $\mathcal{O}(eM)$. Third, subtracting the mean from each column with $M$ entries gives $\mathcal{O}(eM)$ complexity. Thus, the total complexity becomes $\mathcal{O}(M^3) + \mathcal{O}(eM \log M) + 2\mathcal{O}(eM) \approx \mathcal{O}(M^3) + \mathcal{O}(eM \log M), \text{if } M \leq (N + e)$ or $\mathcal{O}((N + e)^3) + \mathcal{O}(eM \log M) + 2\mathcal{O}(eM) \approx \mathcal{O}((N + e)^3) + \mathcal{O}(eM \log M),\text{if } (N + e) < M$.} {
The space complexity of $\mathbf{CoreX}$-RVFL-S is
$\mathcal{O}\!\left(M(N+e)+\min\{M,N+e\}^{2}\right)$.
}

\subsection{\texorpdfstring{$\mathbf{CoreX}$-RVFL-B}{CoreX-RVFL-B}}
\label{subsec:corex_rvflb}
To prevent highly correlated features from dominating the direct-link pathway, we propose the $\mathbf{CoreX}$-RVFL-B model. It uses {signed} Pearson correlation \cite{10440470} to {select} input features for direct propagation to the output layer, thereby reducing linear redundancy while retaining informative input content. The training process in the $\mathbf{CoreX}$-RVFL-B begins with the input feature matrix $A$, from which the hidden layer representation $E_1$ is generated using a randomly initialized weight matrix $W_1$. Then, using threshold ($thd$), we construct {the selected direct-link feature matrix} $A_{F_{low}}$. Finally, {the enhanced feature matrix formed by concatenating $A_{F_{low}}$ with $E_1$} is fed to the output layer via the output weight matrix $\beta_B\in \mathbb{R}^{(\bar{N} + e) \times T}$ to generate the final prediction. {The output layer's weight matrix ($\beta_{B_{min}}$) is computed via a closed-form solution, with the detailed mathematical formulation provided in the following subsection.}

$\mathbf{CoreX}$-RVFL-B innovatively incorporates feature selection based on correlation, governed by a threshold parameter \(thd \in [-1, 1]\). This flexibility enables the model to interpolate between the conventional RVFL (when \(thd = 1\)) and RVFL without direct link (RVFLwoDL \cite{HUANG2006489}, when \(thd = -1\)).
For input feature matrix ${A}
\in \mathbb{R}^{M \times N}$ the respective correlation matrix ${C} \in \mathbb{R}^{N \times N}$ is computed, where each element ${c}_{ij}$ quantifies the correlation between $i^{th}$ feature $f_i$ and $j^{th}$ feature $f_j$ of ${A}$. To quantify these relationships, we employ correlation measures. The {Pearson correlation} detects linear relationships between features and is defined as:
\begin{equation}
{c}_{ij} = corr({f}_i ,{f}_j) = \frac{\sum_{k=1}^M (f_{i,k} - \bar{f}_i)(f_{j,k} - \bar{f}_j)}{
\sqrt{\sum_{k=1}^M (f_{i,k} - \bar{f}_i)^2 \cdot \sum_{k=1}^M (f_{j,k} - \bar{f}_j)^2}}\text{,}
\label{eq:4}
\end{equation}
where $\bar{f}_i$ and $\bar{f}_j$ are the means of $f_i$ and $f_j$, respectively.

{
For the tabular feature spaces considered in this study, Pearson correlation
provides a simple, interpretable, and computationally efficient measure of
pairwise linear redundancy between features. This makes it suitable for the
correlation-based balancing mechanism of $\mathbf{CoreX}$-RVFL-B, whose
objective is to reduce the dominance of highly correlated features while
retaining the computational efficiency of the RVFL framework. We emphasize
that the use of Pearson correlation does not imply the absence of nonlinear
dependencies among features; rather, the present formulation focuses on
controlling dominant linear redundancy.}


{
We use the signed Pearson correlation coefficient \(c_{ij}\) defined
in Eq.~\eqref{eq:4} to select features for the direct link. For
\(-1<\mathit{thd}<1\), we examine feature pairs \((i,j)\) with \(i<j\),
ordered first by \(i\) and then by \(j\). When both features are still
retained and \(c_{ij}\geq\mathit{thd}\), we exclude the later feature
\(f_j\) from the direct link. Pairs with undefined correlations are
skipped. Thus, at a positive threshold, only positive correlations
can trigger exclusion.
\par}

{
For the same interior threshold, the rule can also be written as a
column-by-column recurrence. Let \(A_j\) be the set of retained
features after considering columns \(1,\ldots,j\), with
\(A_0=\varnothing\). When considering \(f_j\), let
\(I_j=\{i:f_i\in A_{j-1}\text{ and }c_{ij}\text{ is defined}\}\).
We retain \(f_j\) if its correlation with every feature indexed by
\(I_j\) is strictly below the threshold, or if \(I_j\) is empty.
\[
A_j =
\begin{cases}
A_{j-1}\cup\{f_j\},
  & \text{if } c_{ij}<\mathit{thd}\text{ for every }i\in I_j,\\
A_{j-1}, & \text{otherwise}.
\end{cases}
\]
After all \(N\) columns have been considered, the retained direct-link
feature set is given by}
\begin{equation}
F_{\text{low}} := A_N =
\left\{f_{k_1},f_{k_2},\dots,f_{k_{\bar{N}}}\right\},
\label{eq:24}
\end{equation} where \(\bar{N}\) is the cardinality of \(A_N\) and \(\bar{N}\leq N\).
{
The endpoint settings specify the feature set directly. At
\(\mathit{thd}=1\), \(F_{\text{low}}=\{f_1,\ldots,f_N\}\), so all
input features enter the direct link. At \(\mathit{thd}=-1\),
\(F_{\text{low}}=\varnothing\), so the direct link is omitted.
The hidden layer receives the full input feature matrix in every case.}
Now consider the selected low-correlated feature matrix as \( A_{{F_{low}}} \), such that \( A_{{F_{low}}} \) is the submatrix of \( A \), consisting only of the columns corresponding to the features present in \( F_{{low}} \). The selected low-correlated feature matrix \( A_{F_{{low}}} \) is combined with the hidden layer outputs \( E_1 \) to form the enhanced low-correlated feature matrix:
\begin{equation}
    E_B = [A_{F_{{low}}} \mid E_1].
\end{equation}
The optimization problem for $\mathbf{CoreX}$-RVFL-B is formulated as:
\begin{equation}
{\beta_{B_{min}}} = \underset{\beta_B}{\operatorname{argmin}} \frac{\rho}{2} \|{E}_B \beta_B - {B}\|_2^2 + \frac{1}{2} \|\beta_B\|_2^2.
\end{equation}
The closed-form solution for $\beta_B$ is given by:
\begin{equation}
\beta_{B_{min}} =
\begin{cases} 
\left( E_B^t E_B + \frac{1}{\rho} I \right)^{-1} E_B^t B, & \text{if } (\bar{N} + e) \leq M, \\
E_B^t \left( E_B E_B^t + \frac{1}{\rho} I \right)^{-1} B, & \text{if } M < (\bar{N} + e).
\end{cases}
\label{eq:8}
\end{equation}
The complete procedure is presented in Algorithm \ref{alg:algorithm2}. 
\begin{algorithm}
\caption{Algorithm of the proposed $\mathbf{CoreX}$-RVFL-B.}
\label{alg:algorithm2}
\textbf{Input:} Training dataset $A \in \mathbb{R}^{M \times N}$ and threshold value $thd$.\\
\textbf{Output:} Output weights of $\mathbf{CoreX}$-RVFL-B. \\  
\vspace{-0.5cm}
\begin{algorithmic}[1]
\STATE \label{alg2:step1} Compute $c_{ij}$ using equation \eqref{eq:4}.
\STATE Construct the correlation matrix $C$ using the computed values of $c_{ij}$.

{
\IF{$\mathit{thd}=1$}
    \STATE $F_{\text{low}}\leftarrow\{f_1,\ldots,f_N\}$.
\ELSIF{$\mathit{thd}=-1$}
    \STATE $F_{\text{low}}\leftarrow\varnothing$.
\ELSE
    \STATE Apply the column-wise recurrence preceding Eq.~\eqref{eq:24}
    and set $F_{\text{low}}\leftarrow A_N$.
\ENDIF
}

\STATE \label{alg2:step13}
{Construct $A_{F_{\text{low}}}$ from the columns of $A$
corresponding to the retained features in $F_{\text{low}}$.}

\STATE Find hidden layer feature matrix $E_1$ using equation \eqref{eq:1}.
\STATE $E_B \leftarrow [{A_{F_{\text{low}}}} \mid E_1]$.
\STATE Calculate $\beta_{B_{min}}$ using \eqref{eq:8}.
\end{algorithmic}
\end{algorithm}
\\
\textbf{Complexity of} $\mathbf{CoreX}$-RVFL-B: The time complexity associated with the proposed $\mathbf{CoreX}$-RVFL-B relies primarily on (i) the requirement of matrix inversion in \eqref{eq:8}, (ii) creating a correlation matrix using Pearson correlation, and (iii) selecting low correlated features. Following {\cite{SAJID2025111142}}, time complexity to computing inverse in  ({\ref{eq:8}}) is $\mathcal{O}(M^3)$ if $M \leq (\bar{N} + e)$ or $\mathcal{O}((\bar{N} + e)^3)$ if $(\bar{N} + e) < M$. Furthermore, calculating the Pearson correlation of a pair of features each having $M$ entries requires $\mathcal{O}(M)$; therefore, calculating for $N^2$ pairs takes $\mathcal{O}(N^2M)$. Additionally, selecting low-correlated features by iterating $N-1$ times requires $\mathcal{O}(N^2)$. Thus $\mathbf{CoreX}$-RVFL-B model required time is $\mathcal{O}(M^3)$ + $\mathcal{O}(N^2M)$ + $\mathcal{O}(N^2)$ $\approx$ $\mathcal{O}(M^3)$ + $\mathcal{O}(N^2M)$ if $M \leq (\bar{N} + e)$ or  $\mathcal{O}((\bar{N} + e)^3)$ + $\mathcal{O}(N^2M)$ + $\mathcal{O}(N^2)$ $\approx$ $\mathcal{O}((\bar{N} + e)^3)$ + $\mathcal{O}(N^2M)$ if $(\bar{N} + e) < M$. {
The space complexity of $\mathbf{CoreX}$-RVFL-B is
$\mathcal{O}\!\left(M(\bar{N}+e)+N^{2}
+\min\{M,\bar{N}+e\}^{2}\right)$.
}

\subsection{\texorpdfstring{$\mathbf{CoreX}$-RVFL-G}{CoreX-RVFL-G}}
\label{subsusb:lap}
{To incorporate the underlying correlations among features in the enhanced feature matrix $E_2$ (\ref{eq:concatenated_features}) into the output weight estimation, we propose $\mathbf{CoreX}$-RVFL-G. This approach leverages fundamental concepts from graph theory to enable structure-aware learning, thereby yielding a more informative and representative output weight matrix.} The training process begins with the input feature matrix \(A\), which generates the hidden layer \(E_1\) using a randomly initialized weight matrix \(W_1\). The enhanced feature matrix \(E_2\) is then used to construct an undirected graph and its corresponding graph Laplacian $L$. Finally, the $E_2$ is forwarded to the output layer via the output weight matrix, $\beta \in \mathbb{R}^{(N + e) \times T}$ to generate the final prediction. The output layer's weight matrix ($\beta_{G_{min}}$) is obtained using a closed-form solution.

{The theoretical foundations required for formulating the optimization problem are provided in Supplementary Section~S1.1.} The $\mathbf{CoreX}$-RVFL-G model combines input features ($A$) with outputs from a randomized hidden layer ($E_1$) to learn complex patterns in data. This combination is achieved by concatenating the input feature matrix and the hidden layer outputs, resulting in the enhanced feature matrix $E_2 = [A\mid E_1]$. $\mathbf{CoreX}$-RVFL-G explicitly preserves the relationships among features of the enhanced feature matrix $E_2$ in the output weight matrix using an undirected graph created from feature correlations to ensure cohesive contributions from highly correlated features, reducing overfitting and improving model robustness. An adjacency matrix $Q \in \mathbb{R}^{(N+e) \times (N+e)}$ is constructed to encode relationships between the features of the enhanced feature matrix $E_2$.
For any two columns (features) $h_i$ and $h_j$ of $E_2$, the respective adjacency matrix element is defined as:
\begin{equation}
q_{ij} =
\begin{cases}
1, & \text{if } {\lvert r_{ij}\rvert > \tau}, \\
0, & \text{otherwise},
\end{cases}
\label{eq:9}
\end{equation}
where $q_{ij}$ is the $(i,j)$th element of $Q$,
{$r_{ij}$ is the Pearson correlation between $h_i$ and $h_j$,}
and $\tau$ is a predefined threshold used to induce sparsity in the
adjacency matrix. {If the Pearson correlation is undefined, we set
\(r_{ij}=0\) before applying the graph threshold.} {The $i^{th}$ diagonal entry $d_i$ of
the degree matrix $D$ is the sum of the entries in row $i$ of $Q$:}
\begin{equation}
    d_i = \sum_{j=1}^{N+e} q_{ij}.
\label{eq:10}
\end{equation}
Using these matrices, the Laplacian matrix $L$ is computed as: $L = D - Q.$ {To ensure smoothness in the learned representations, we introduce a regularization term that penalizes large variations between strongly connected nodes. This is achieved through the following formulation:}
\begin{equation}
\frac{1}{2} \sum_{i,j=1}^{N+e} q_{ij} \| \beta_i - \beta_j \|^2\text{,}
\label{eq:simi}
\end{equation}

where {\(\beta_k \in \mathbb{R}^{T}\) is the transpose
of the $k^{th}$ row of the output weight matrix \(\beta\)}.
{In this subsection, \(\|\cdot\|\) denotes the Euclidean
norm for vectors and the Frobenius norm for matrices.} The term in (\ref{eq:simi}) enforces similarity in the behavior of connected features, ensuring that highly correlated features contribute cohesively to the learned representations.

The optimization problem for $\mathbf{CoreX}$-RVFL-G is formulated as:
\begin{align}
\beta_{G_{\min}} = \underset{\beta}{\operatorname{argmin}} \, & \frac{\rho}{2} \| E_2\beta - B \|^2 + \frac{\lambda}{2} \cdot \frac{1}{2} \sum_{i,j=1}^{N+e} {q_{ij}} \| \beta_i - \beta_j \|^2 \nonumber\\
& + \frac{1}{2} \|\beta\|^2\text{,}
\end{align}
where $\rho$ and $\lambda$ are the regularization parameters. Now to demonstrate the relationship between the term \(\sum_{i,j}^{N+e} {q_{ij}} \| \beta_i - \beta_j \|^2\) and the Laplacian matrix \(L\), we begin by expanding the squared difference \(\|\beta_i - \beta_j\|^2\):
\[
\|\beta_i - \beta_j\|^2 = (\beta_i - \beta_j)^\top (\beta_i - \beta_j) = \|\beta_i\|^2 + \|\beta_j\|^2 - 2\beta_i^\top \beta_j.
\]
Substituting this expansion into the summation yields:
\begin{equation}
\begin{aligned}[b]
\sum_{i,j}^{N+e} {q_{ij}}\|\beta_i-\beta_j\|^2
&= \sum_{i,j}^{N+e} {q_{ij}}\|\beta_i\|^2
 + \sum_{i,j}^{N+e} {q_{ij}}\|\beta_j\|^2 \\
&\quad - 2\sum_{i,j}^{N+e} {q_{ij}}\beta_i^\top\beta_j \\
&= \sum_i^{N+e}\|\beta_i\|^2\sum_j^{N+e}{q_{ij}}
 + \sum_j^{N+e}\|\beta_j\|^2\sum_i^{N+e}{q_{ij}} \\
&\quad - 2\sum_{i,j}^{N+e} {q_{ij}}\beta_i^\top\beta_j \\
&= \sum_i^{N+e} d_i\|\beta_i\|^2
 + \sum_j^{N+e} d_j\|\beta_j\|^2 \\
&\quad - 2\sum_{i,j}^{N+e} {q_{ij}}\beta_i^\top\beta_j \\
&= 2\sum_i^{N+e} d_i\|\beta_i\|^2
 - 2\sum_{i,j}^{N+e} {q_{ij}}\beta_i^\top\beta_j.
\end{aligned}
\label{eq:l1}
\end{equation}
Substituting \(L=D-Q\) and applying the linearity of the trace gives
\begin{equation}
\begin{aligned}[b]
\operatorname{Tr}(\beta^\top L\beta)
&= \operatorname{Tr}\!\left(\beta^\top(D-Q)\beta\right) \\
&= \operatorname{Tr}(\beta^\top D\beta)
 - \operatorname{Tr}(\beta^\top Q\beta).
\end{aligned}
\label{eq:tr}
\end{equation}
{By applying Supplementary Lemmas~S1.1 and~S1.2 to (\ref{eq:tr}), we obtain:}
\begin{equation}
\text{Tr}(\beta^\top L \beta) = \sum_{i} d_i \beta_i^\top \beta_i - \sum_{i,j} {q_{ij}} \beta_i^\top \beta_j.
\label{eq:l2}
\end{equation}
From (\ref{eq:l1}) and (\ref{eq:l2}) we can write:
\begin{equation}
\sum_{i,j} {q_{ij}} \|\beta_i - \beta_j\|^2 = 2 \cdot \text{Tr}(\beta^\top L \beta).
\label{nn}
\end{equation}
Using equation \ref{nn}, the optimization problem for $\mathbf{CoreX}$-RVFL-G can be written as:
\begin{equation}
{\beta_{G_{min}}} = \underset{\beta}{\operatorname{argmin}} \frac{\rho}{2} \| E_2\beta - B \|^2 + \frac{\lambda}{2} \text{Tr}(\beta^\top L \beta) + \frac{1}{2} \|\beta\|^2.
\end{equation}

To solve this optimization problem, we define the Lagrangian as:
\begin{equation}
L_g(\beta,\xi,\omega)
= \frac{\rho}{2}\|\xi\|^2
+ \frac{\lambda}{2}\text{Tr}(\beta^\top L\beta)
+ \frac{1}{2}\|\beta\|^2
- {\operatorname{Tr}\!\left[
    \omega^\top(E_2\beta-B-\xi)
  \right]}\text{,}
\end{equation}
where \(\xi=E_2\beta-B\) is the slack variable and \(\omega\) is the
Lagrange multiplier. Setting the partial derivatives of \(L_g\) with
respect to \(\beta\), \(\xi\), and \(\omega\) to zero gives the
following stationarity conditions.
\begin{alignat}{2}
\frac{\partial L_g}{\partial \beta} &= 0
    \qquad &&\Rightarrow\quad \beta + \lambda L\beta = E_2^\top\omega,
    \label{eq:lap1}\\
\frac{\partial L_g}{\partial \xi} &= 0
    \qquad &&\Rightarrow\quad \omega = -\rho\xi,
    \label{eq:lap2}\\
\frac{\partial L_g}{\partial \omega} &= 0
    \qquad &&\Rightarrow\quad E_2\beta - B - \xi = 0.
    \label{eq:lap3}
\end{alignat}

Substituting \eqref{eq:lap3} into \eqref{eq:lap2} gives
\begin{equation}
\omega = -\rho(E_2\beta - B).
\end{equation}
Substituting this expression into \eqref{eq:lap1} and collecting
the terms in \(\beta\) gives
\[
\begin{aligned}
&\beta + \lambda L\beta = -\rho E_2^\top(E_2\beta - B)\\
&\Longrightarrow\quad
\left(I + \lambda L + \rho E_2^\top E_2\right)\beta
= \rho E_2^\top B.
\end{aligned}
\]
Thus, we get the following closed-form solution:
\begin{equation}
\beta_{G_{min}}  = \left(E_2^\top E_2 + \frac{\lambda}{\rho} L + \frac{1}{\rho} I \right)^{-1} E_2^\top B.
\label{eq:12}
\end{equation}
The complete procedure is presented in Algorithm \ref{alg:algorithm3}. 
\begin{algorithm}
\caption{Algorithm of the proposed $\mathbf{CoreX}$-RVFL-G model.}
\label{alg:algorithm3} 
\textbf{Input:} Training dataset $A \in \mathbb{R}^{M \times N}$ and graph threshold $\tau$.\\
\textbf{Output:} Output weights of $\mathbf{CoreX}$-RVFL-G. \\  
\vspace{-0.5cm}
\begin{algorithmic}[1]
\STATE Find the hidden layer feature matrix $E_1$ using \eqref{eq:1}.
\STATE \label{alg3:step2} $E_{2} \leftarrow [A \; | \; E_1]$.
\STATE Calculate $q_{ij}$ using \eqref{eq:9} for enhanced feature matrix $E_2$.
\STATE Construct adjacency matrix $Q$ using values of $q_{ij}$.
\STATE Calculate $d_{i}$ using \eqref{eq:10}.
\STATE Construct degree matrix $D$ using values of $d_{i}$.
\STATE \label{alg3:step7}$L \leftarrow D - Q$. 
\STATE  Calculate $\beta_{G_{min}} $using equations \eqref{eq:12}.
\end{algorithmic}
\end{algorithm}
\textbf{Complexity of} $\mathbf{CoreX}$-RVFL-G: The time complexity of the $\mathbf{CoreX}$-RVFL-G model is primarily influenced by (i) the matrix inversion required in \eqref{eq:12}, (ii) creating a correlation matrix using Pearson correlation, (iii) making similarity pair using a graph threshold, and (iv) computing the Laplacian matrix. By following the above proposed model, the time complexities of the matrix inversion in \eqref{eq:12} take $\mathcal{O}((N+e)^3)$, and calculating the Pearson correlation matrix takes $\mathcal{O}((N+e)^2M)$. Additionally, making a similarity pair using equation (\ref{eq:9}) by checking $(N+e)^2$ pairs takes $\mathcal{O}(N+e)^2$. Furthermore computing graph Laplacian matrix takes $\mathcal{O}((N+e)^2)$. Thus the total time complexity of the $\mathbf{CoreX}$-RVFL-G becomes $\mathcal{O}((N+e)^3) + \mathcal{O}((N+e)^2M) + {O}(N^2) + \mathcal{O}((N+e)^2) \approx \mathcal{O} ((N+e)^3) + \mathcal{O}((N+e)^2M)$. {
The space complexity of $\mathbf{CoreX}$-RVFL-G is
$\mathcal{O}\!\left(M(N+e)+(N+e)^{2}\right)$.
}

\subsection{\texorpdfstring{$\mathbf{CoreX}$-RVFL: The Unified Framework}{CoreX-RVFL: The Unified Framework}}
{
$\mathbf{CoreX}$-RVFL integrates the three complementary modules into a unified framework. $\mathbf{CoreX}$-RVFL-S stabilizes the randomized hidden representation, $\mathbf{CoreX}$-RVFL-B regulates redundant feature propagation through direct links, and $\mathbf{CoreX}$-RVFL-G preserves inter-feature relationships during output-weight estimation. Their integration therefore enables simultaneous stabilization, balanced feature contribution, and structure-aware learning.
}

\begin{figure}[t]
    \centering
    \includegraphics[width=1\linewidth]{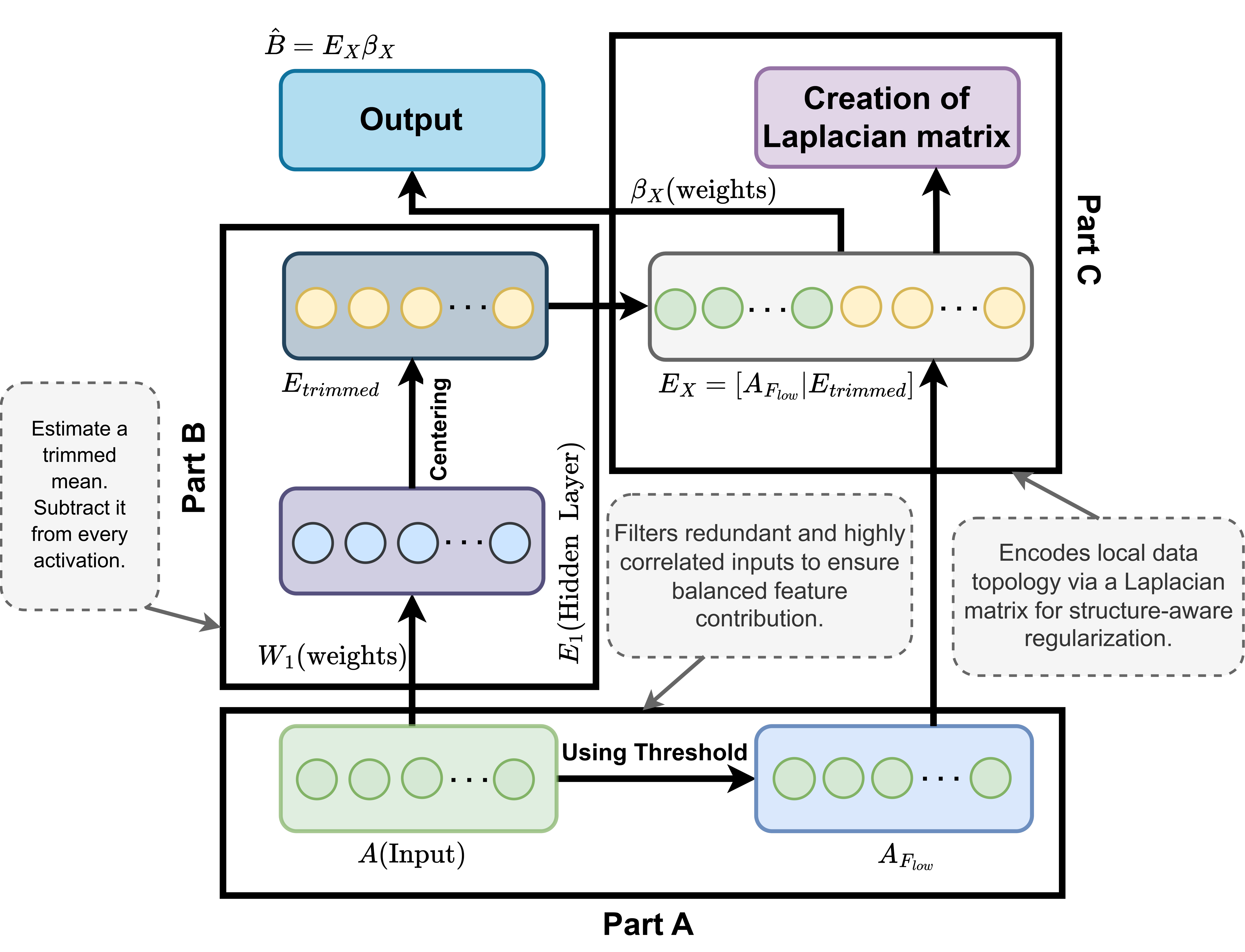}
    \caption{ {Architecture of $\mathbf{CoreX}$-RVFL. The proposed framework integrates three complementary modules to address key limitations of standard RVFL models: (1) Part A performs correlation-based thresholding to filter redundant and highly correlated input features, ensuring balanced feature contribution; (2) {Part B estimates a trimmed mean for each hidden feature and
subtracts it from every activation of that feature}; and (3) Part C incorporates graph Laplacian-based regularization to preserve intrinsic data topology and enable structure-aware learning in the output layer.}}
    \label{fig:ttl}
\end{figure}

{The framework of $\mathbf{CoreX}$-RVFL is illustrated in Figure~\ref{fig:ttl}, and its complete step-by-step workflow is provided in Section \ref{subsec:corex_workflow} and Figure \ref{fig:corex_flowchart}. The training process starts with the input feature matrix \(A\), which generates the hidden layer \(E_1\) using a randomly initialized weight matrix \(W_1\). A trimmed version of the hidden layer, \(E_{{trimmed}}\), is computed. Simultaneously, a low-correlated feature matrix \(A_{F_{{low}}}\) is selected based on correlation thresholding.  \(A_{F_{{low}}}\) and \(E_{{trimmed}}\)  are concatenated to form the enhanced core feature matrix \(E_X\), which is used to construct an undirected graph and its corresponding graph Laplacian $L_X$.  Finally, \(E_X\) is forwarded to the output layer via the output weight matrix \(\beta_X \in \mathbb{R}^{(\bar{N} + e) \times T}\) to generate the final prediction. The output layer’s weight matrix ($\beta_{X_{min}}$ ) is obtained using a closed-form solution.}

{The matrices \(E_{{trimmed}}\) and \(A_{F_{{low}}}\) are obtained as described in Subsections \ref{subsec:corex_rvfls} and \ref{subsec:corex_rvflb}, respectively. These are then concatenated to form the enhanced core feature matrix:} $E_X = [A_{F_{\text{low}}} \mid E_{{trimmed}}],$ which integrates the filtered low-correlated features with the trimmed hidden representations. Subsequently, the graph Laplacian matrix \(L_X\) is constructed from the enhanced core feature matrix \(E_X\), as outlined in Subsubsection~\ref{subsusb:lap}.
The optimization problem for $\mathbf{CoreX}$-RVFL is formulated as:
\begin{equation}
{\beta_{X_{min}}} = \underset{\beta_X}{\operatorname{argmin}} \frac{\rho}{2} \|{E}_X \beta_X - {B}\|_2^2 + \
 \frac{\lambda}{2} \text{Tr}(\beta_X^\top L_X \beta_X)+ \frac{1}{2} \|\beta_X\|_2^2.
\end{equation}
Thus, we get the following closed-form solution:
\begin{equation}
\beta_{X_{min}} = \left( E_{X}^\top E_{X} + \frac{\lambda}{\rho} L_{X} + \frac{1}{\rho} I \right)^{-1} E_{X}^\top B.
\label{eq:cls_x}
\end{equation}
The complete procedure is presented in Algorithm \ref{ag:ttl}. 
\begin{algorithm}
\caption{Algorithm of the proposed $\mathbf{CoreX}$-RVFL model.}
\label{ag:ttl}
\textbf{Input:}Training dataset $A \in \mathbb{R}^{M \times N}$, trimming constant $\alpha$, threshold value $thd$ and graph threshold $\tau$.\\
\textbf{Output:} Output weights of $\mathbf{CoreX}$-RVFL. \\  
\vspace{-0.5cm}
\begin{algorithmic}[1]
\STATE Find the hidden layer feature matrix $E_1$ using \eqref{eq:1}.
\STATE Construct $E_{{trimmed}}$ and $\mathcal{L}$ using Algorithm \ref{alg:algorithm1}.
\STATE Construct $A_{{F_{low}}}$ using Algorithm \ref{alg:algorithm2}.
\STATE $E_{X} \leftarrow [A_{F_
{low}} \mid  E_{{trimmed}}]$.
\STATE Construct Laplacian matrix $L_X$ using Algorithm \ref{alg:algorithm3} for enhanced core feature matrix $E_X$.
\STATE  Calculate $\beta_{X_{min}}$ using \eqref{eq:cls_x}.
\end{algorithmic}
\end{algorithm}

\textbf{Complexity of} $\mathbf{CoreX}$-RVFL: The time complexity of the proposed $\mathbf{CoreX}$-RVFL model can be derived from the individual modules of $\mathbf{CoreX}$-RVFL-S, $\mathbf{CoreX}$-RVFL-B, and $\mathbf{CoreX}$-RVFL-G, as it is a unified model of all three. 
(i) \textit{Trimming process:} Sorting a column of size $M$ using a time sort algorithm takes $\mathcal{O}(M \log M)$ time. For $e$ columns, this becomes $\mathcal{O}(e M \log M)$. Computing the mean and subtracting it from each column both take $\mathcal{O}(eM)$ time.
(ii) \textit{Low-correlation feature selection:} Computing the Pearson correlation between $N^2$ feature pairs, each of length $M$, requires $\mathcal{O}(N^2 M)$ time. Additionally, selecting the least correlated features through iteration contributes $\mathcal{O}(N^2)$ complexity.
(iii) \textit{Graph construction:} Computing the Pearson correlation matrix for $(\bar{N}+e)$ features takes $\mathcal{O}((\bar{N}+e)^2 M)$. Forming similarity pairs using equation~\eqref{eq:9} and computing the graph Laplacian both require $\mathcal{O}((\bar{N}+e)^2)$ time.
(iv) \textit{Matrix inversion:} Solving the matrix inversion in equation~\eqref{eq:12} takes $\mathcal{O}((\bar{N}+e)^3)$ time.
Thus, the total time complexity of $\mathbf{CoreX}$-RVFL is
$
\mathcal{O}(eM \log M) + \mathcal{O}(N^2 M) + \mathcal{O}((\bar{N}+e)^2 M) + \mathcal{O}((\bar{N}+e)^3)
$. {
The space complexity of $\mathbf{CoreX}$-RVFL is
$\mathcal{O}\!\left(M(\bar{N}+e)+N^{2}+(\bar{N}+e)^{2}\right)$.
}

\subsection{Overall Flowchart of the Proposed \textbf{CoreX}-RVFL Framework}
\label{subsec:corex_workflow}

\begin{figure}[ht!]
    \centering
    \includegraphics[width=\textwidth]{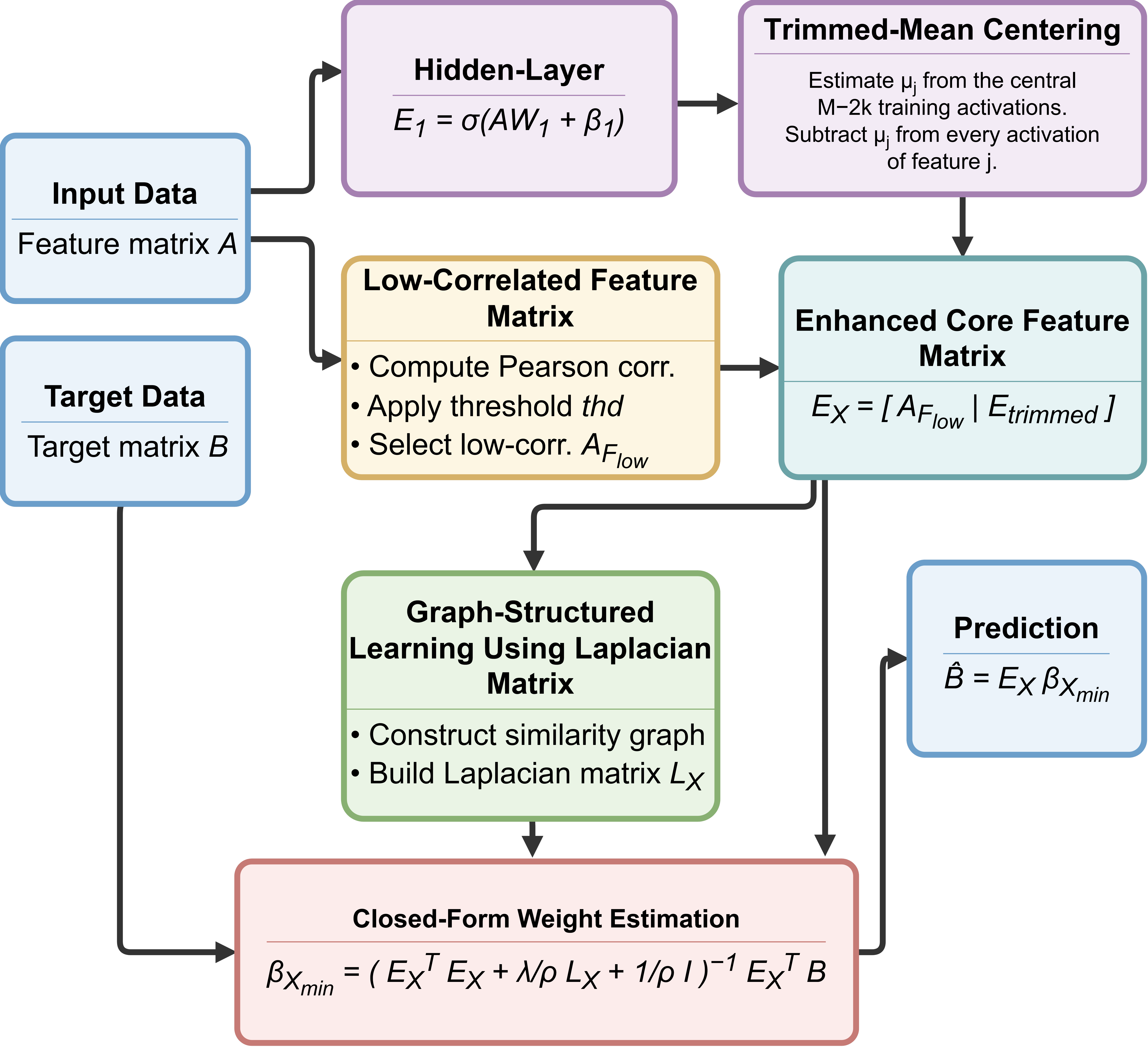}
    \caption{{
    Overall flowchart of the proposed $\mathbf{CoreX}$-RVFL framework.{The hidden feature branch estimates a trimmed mean for each hidden feature and subtracts it from every activation, while the direct-link branch selects input features by correlation thresholding}. These two components are combined to form the enhanced core feature matrix $E_X$, which is further regularized through graph-structured learning using the Laplacian matrix. The final output weights are then
    obtained by a closed-form solution to produce the prediction.
    }}
    \label{fig:corex_flowchart}
\end{figure}

{
Figure~\ref{fig:corex_flowchart} illustrates the overall learning procedure of
the proposed $\mathbf{CoreX}$-RVFL framework. Given the input feature matrix
$A$ and target matrix $B$, the randomized hidden-layer representation
$E_1 = g(AW_1 + \beta_1)$ is first generated.


{For each hidden feature \(j\), the stabilization module estimates
\(\mu_j\) from the central \(M-2k\) training activations in the sorted
column. It then subtracts \(\mu_j\) from every activation in the
original column of \(E_1\), yielding \(E_{\mathrm{trimmed}}\) with all
\(M\) observations in their original order.}

In parallel, the original input features are
passed through the correlation-based balancing module, where Pearson
correlation is computed, a threshold $thd$ is applied, and the
low-correlated direct-link feature matrix $A_{\text{flow}}$ is selected.
Thereafter, $A_{\text{flow}}$ and $E_{\text{trimmed}}$ are concatenated to form
the enhanced core feature matrix
$E_X = [A_{\text{flow}} \mid E_{\text{trimmed}}]$. Based on this enhanced
representation, the graph-structured learning module constructs the similarity
graph and the corresponding Laplacian matrix $L_X$ to preserve feature
relationships. Finally, the output weights are estimated through the
closed-form solution, and the prediction is obtained as
$\hat{\textbf{B}} = E_X \beta_{X_{\min}}$.
}

\begin{figure*}
    \centering
    \includegraphics[width=1\linewidth]{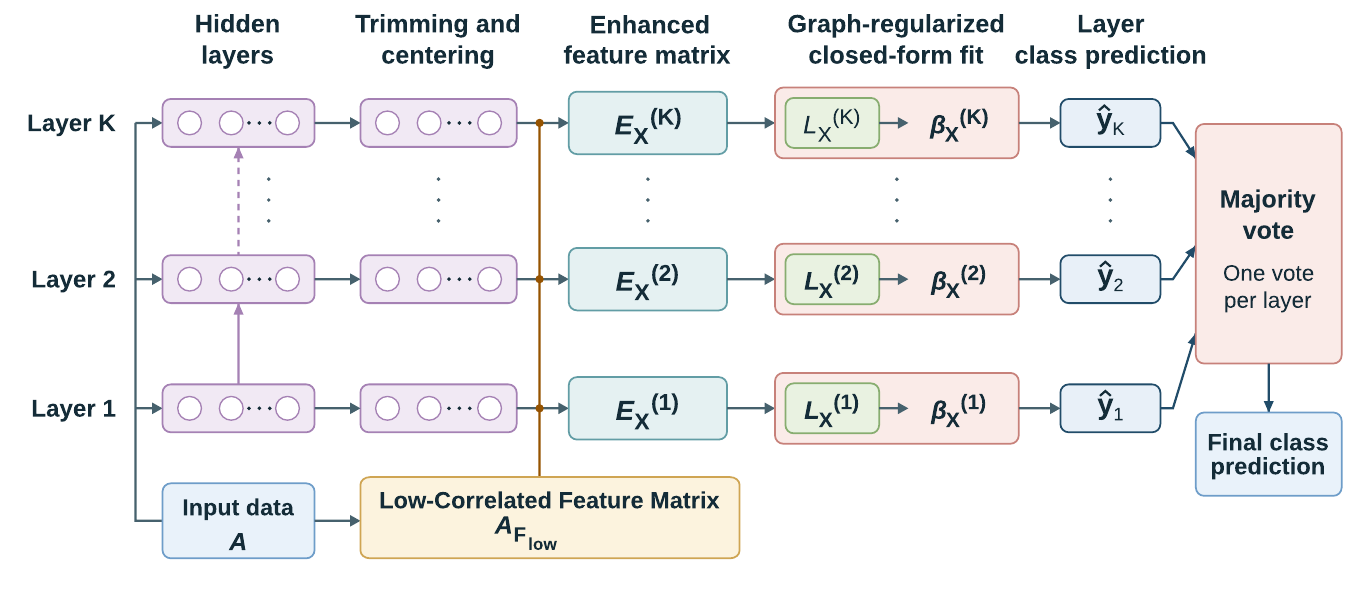}
\caption{{Architecture of $\mathbf{CoreX}$-edRVFL,
which extends the shallow workflow in Figure~\ref{fig:corex_flowchart}
to \(K\) hidden layers. The input matrix \(A\) feeds the hidden layers
and is screened to form the direct-link feature matrix
\(A_{F_{\mathrm{low}}}\). At layer \(k\), the centered hidden features,
the screened inputs, and a bias term form \(E_X^{(k)}\). The graph
Laplacian \(L_X^{(k)}\), constructed from \(E_X^{(k)}\), regularizes the
closed-form estimation of the output weights \(\beta_X^{(k)}\).
Each layer casts one vote for its predicted class \(\hat{y}_k\).
The class with the most votes is the final ensemble prediction.}}
    \label{fig:new_edrvfl}
\end{figure*}


\subsection{\texorpdfstring{$\mathbf{CoreX}$-edRVFL}{CoreX-edRVFL}}\label{edRVFL}
{Building upon the strong performance of $\mathbf{CoreX}$-RVFL, we propose $\mathbf{CoreX}$-edRVFL, a unified extension of the ensemble deep RVFL (edRVFL) that integrates all three $\mathbf{CoreX}$ modules. Specifically, $\mathbf{CoreX}$-edRVFL incorporates the stabilization module ($\mathbf{CoreX}$-S), the balancing module ($\mathbf{CoreX}$-B), and the graph structuring module ($\mathbf{CoreX}$-G) within the edRVFL architecture. The overall framework is illustrated in Figure \ref{fig:new_edrvfl}.} At each layer, hidden activations are centered using a trimmed mean to suppress instability introduced by random projections. A subset of low-correlated input features is then selected via threshold-based filtering to mitigate redundancy and promote balanced feature contributions. These processed components, along with a bias term, form an enhanced feature matrix from which a graph Laplacian is constructed. The Laplacian captures inter-feature relationships and is embedded into the closed-form ridge regression for computing output weights. Each layer generates its own class predictions, and the final decision is derived by majority voting across all layers. {By jointly enforcing stability in hidden representations, balanced feature propagation, and structural awareness of feature dependencies, $\mathbf{CoreX}$-edRVFL achieves improved performance and generalization while retaining the computational efficiency of closed-form training and the diversity benefits of ensemble learning inherent in edRVFL.}

\section{Experimental Results, and Discussion}\label{Sec:Experiments_Results}
{We compare the proposed shallow models with baselines
on multiclass and binary classification tasks and examine how their
accuracy changes under Gaussian noise. We then evaluate
$\mathbf{CoreX}$-edRVFL against competing methods on two UCI benchmark
groups.} The experimental protocols, datasets, and benchmark models
are described in Supplementary Section~S2, while the hyperparameter
sensitivity analysis is provided in Supplementary Section~S5.

\subsection{Experimental Results and Discussion for Shallow Model}
{This subsection provides a detailed analysis of the experimental results, including a comprehensive statistical evaluation of the proposed shallow model in comparison with baseline methods.}


\begin{table*}[!htbp]
\centering

\caption{{
Classification accuracies along with average accuracy, rank, and standard deviation
(Std. Dev.) of the proposed $\mathbf{CoreX}$-RVFL-S,
$\mathbf{CoreX}$-RVFL-B, $\mathbf{CoreX}$-RVFL-G, and
$\mathbf{CoreX}$-RVFL models evaluated against baseline models on 39 MD category datasets.
}}
\label{tab:multi_small}

\renewcommand{\arraystretch}{1.3}

{\setlength{\tabcolsep}{1.5pt}

\resizebox{\textwidth}{!}{%

\begin{tabular}{@{}l*{11}{c}@{}}

\hline
\shortstack{\textbf{Model} $\rightarrow$\\\textbf{Dataset} $\downarrow$}
&
\shortstack{\textbf{RVFL}\\\cite{pao1994learning}}
&
\shortstack{\textbf{RVFL}\\\textbf{woDL}\cite{HUANG2006489}}
&
\shortstack{\textbf{MCV}\\\textbf{ELM}\cite{iosifidis2013minimum}}
&
\shortstack{\textbf{Total-var}\\\textbf{RVFL}\cite{10.1007/978-3-030-63823-8_48}}
&
\shortstack{\textbf{NF-RVFL}\\\textbf{-R}\cite{10416391}}
&
\shortstack{\textbf{NF-RVFL}\\\textbf{-K}\cite{10416391}}
&
\shortstack{\textbf{NF-RVFL}\\\textbf{-C}\cite{10416391}}
&
\shortstack{\textbf{$\mathbf{CoreX}$}\\\textbf{-RVFL-S}$^{\dagger}$}
&
\shortstack{\textbf{$\mathbf{CoreX}$}\\\textbf{-RVFL-B}$^{\dagger}$}
&
\shortstack{\textbf{$\mathbf{CoreX}$}\\\textbf{-RVFL-G}$^{\dagger}$}
&
\shortstack{\textbf{$\mathbf{CoreX}$}\\\textbf{-RVFL}$^{\dagger}$}
\\

\hline

abalone
& 63.47 & 63.44 & 63.66 & 63.75 & 63.83 & 64.14 & 64.09
& 66.32 & 66.16 & 66.11 & \textbf{66.71} \\

audiology\_std
& 69.32 & 65.76 & 51.88 & 50.37 & 71.38 & 70.37 & 67.81
& \textbf{73.85} & 72.82 & 73.33 & 73.33 \\

car
& 72.63 & 72.11 & 72.28 & 72.62 & 70.01 & 70.83 & 71.06
& 92.06 & \textbf{92.41} & 92.29 & 91.94 \\

\shortstack[l]{cardiotocography\\\_10clases}
& 65.99 & 65.29 & 66.23 & 66.14 & 62.99 & 62.84 & 69.24
& 71.72 & 71.34 & 70.82 & \textbf{72.05} \\

\shortstack[l]{cardiotocography\\\_3clases}
& 86.17 & 85.56 & 85.94 & 86.08 & 84.62 & 84.20 & 85.47
& 87.62 & 87.53 & 87.67 & \textbf{88.09} \\

contract
& 40.46 & 40.12 & 41.07 & 41.34 & 41.49 & 42.37 & 41.54
& 44.56 & 40.82 & 44.22 & \textbf{52.24} \\

ecoli
& 60.92 & 61.21 & 51.07 & 51.07 & 60.62 & 60.63 & 61.51
& 63.88 & 64.18 & 63.58 & \textbf{67.76} \\

energy\_y1
& 88.67 & 88.28 & 89.06 & 89.71 & 87.89 & 88.54 & 89.06
& 89.93 & 89.93 & 89.80 & \textbf{90.20} \\

flags
& 53.63 & 51.58 & 54.20 & 53.12 & 55.17 & 55.20 & 55.21
& 54.74 & 55.79 & 56.32 & \textbf{56.84} \\

glass
& 37.69 & 39.08 & 37.69 & 34.43 & 42.35 & 42.82 & 40.49
& 45.24 & 45.71 & 46.67 & \textbf{54.76} \\

hayes\_roth
& 61.88 & 60.63 & 61.88 & 62.50 & 61.88 & 61.88 & 65.00
& \textbf{87.50} & \textbf{87.50} & 86.25 & \textbf{87.50} \\

heart\_cleveland
& 59.73 & 59.38 & 59.36 & 61.03 & 61.04 & 61.34 & 60.04
& 62.00 & \textbf{62.33} & 61.33 & \textbf{62.33} \\

heart\_va
& 40.00 & 40.00 & 40.00 & 40.50 & 41.00 & 42.50 & 41.50
& 42.00 & 42.00 & 42.50 & \textbf{43.50} \\

led\_display
& 72.60 & 72.50 & 72.80 & 73.50 & 72.70 & 72.20 & 73.40
& 73.90 & 73.50 & 73.90 & \textbf{74.10} \\

letter
& 80.51 & 79.70 & 79.86 & 80.67 & 61.14 & 63.21 & 81.61
& 82.21 & 82.24 & 81.93 & \textbf{82.32} \\

low\_res\_spect
& 87.76 & 86.63 & 74.17 & 73.99 & 87.38 & 87.57 & 87.76
& 89.06 & 88.87 & \textbf{89.25} & \textbf{89.25} \\

\shortstack[l]{molec\_biol\\\_splice}
& 52.70 & 51.88 & 51.88 & 54.26 & 69.22 & 68.65 & 68.31
& 62.88 & 53.67 & 69.03 & \textbf{69.72} \\

nursery
& 70.39 & 70.18 & 62.86 & 63.01 & 66.78 & 66.39 & 71.94
& 89.46 & 89.62 & 89.48 & \textbf{89.85} \\

\shortstack[l]{oocytes\_merluccius\\\_states\_2f}
& 91.28 & 90.89 & 91.48 & 91.87 & 91.38 & 91.19 & 92.07
& \textbf{92.75} & 92.65 & 92.16 & 92.55 \\

optical
& 95.46 & 94.36 & 94.88 & 95.46 & 93.38 & 94.02 & 97.01
& \textbf{97.44} & 97.28 & 97.40 & 97.33 \\

page\_blocks
& 95.41 & 95.41 & 95.40 & 95.41 & 94.66 & 94.70 & 94.76
& \textbf{96.09} & 95.96 & 95.90 & 96.01 \\

pendigits
& 98.54 & 98.47 & 98.53 & 98.64 & 92.74 & 94.62 & 97.53
& \textbf{98.68} & 98.64 & 98.61 & 98.62 \\

\shortstack[l]{pittsburg\_bridges\\\_MATERIAL}
& 75.19 & 77.01 & 80.61 & 80.65 & 77.66 & 75.93 & 76.97
& 86.67 & 86.67 & 86.67 & \textbf{87.62} \\

\shortstack[l]{pittsburg\_bridges\\\_REL\_L}
& 62.14 & 63.14 & 67.10 & 64.14 & 67.24 & 69.05 & 62.19
& 71.00 & 73.00 & 72.00 & \textbf{75.00} \\

seeds
& 89.05 & 87.14 & 89.05 & 90.00 & 90.48 & 90.00 & 90.48
& 94.76 & 94.76 & 95.71 & \textbf{97.62} \\

semeion
& 87.07 & 82.42 & 83.05 & 87.26 & 88.07 & 88.57 & 87.32
& 90.06 & 89.12 & 88.93 & \textbf{90.25} \\

soybean
& 87.70 & 86.96 & 88.28 & 88.43 & 87.40 & 88.14 & 90.47
& \textbf{92.06} & 90.44 & 90.59 & 91.76 \\

statlog\_landsat
& 82.05 & 81.41 & 81.72 & 82.30 & 80.42 & 81.32 & 81.29
& \textbf{88.16} & 87.94 & \textbf{88.16} & 88.14 \\

statlog\_shuttle
& 98.65 & 98.62 & 98.68 & 98.68 & 98.63 & 98.66 & 98.67
& \textbf{99.79} & 99.79 & 99.77 & 99.77 \\

statlog\_vehicle
& 82.03 & 81.56 & 81.32 & 82.03 & 79.20 & 79.55 & 82.27
& 84.14 & 83.67 & 82.37 & \textbf{84.50} \\

synthetic\_control
& 42.17 & 42.50 & 55.17 & 57.83 & 51.17 & 54.83 & 55.50
& 63.00 & 62.50 & 61.67 & \textbf{76.33} \\

\shortstack[l]{vertebral\_column\\\_3clases}
& 65.16 & 65.16 & \textbf{84.19} & \textbf{84.19}
& 67.42 & 69.03 & 65.48
& 67.42 & 68.06 & 74.19 & 72.58 \\

wall\_following
& 75.61 & 75.24 & 75.18 & 75.73 & 71.52 & 72.12 & 79.58
& \textbf{79.69} & 78.96 & 78.28 & 78.72 \\

waveform
& 86.54 & 85.98 & 86.26 & 86.56 & 86.88 & 86.68 & 87.22
& 86.88 & 87.02 & 86.88 & \textbf{87.28} \\

waveform\_noise
& 86.28 & 85.02 & 85.42 & 86.42 & 86.28 & 86.30 & 86.58
& 86.54 & 86.50 & \textbf{86.62} & 86.40 \\

wine
& 97.21 & 96.10 & 96.10 & 96.65 & 97.21 & 97.21 & 97.21
& 98.29 & 98.29 & 97.71 & \textbf{99.43} \\

wine\_quality\_white
& 52.37 & 52.53 & 52.41 & 52.47 & 52.41 & 52.63 & 53.49
& 54.16 & 54.20 & 54.20 & \textbf{54.46} \\

yeast
& 57.01 & 57.41 & 57.14 & 57.41 & 55.66 & 56.00 & 56.81
& 58.38 & 58.78 & 58.72 & \textbf{58.92} \\

zoo
& 95.00 & 96.00 & 96.00 & 97.00 & 97.00 & 95.00 & 97.00
& 97.00 & \textbf{98.00} & 97.00 & \textbf{98.00} \\

\hline

\textbf{Average accuracy}
& 73.50 & 72.99 & 73.18 & 73.52 & 73.55 & 73.88 & 75.00
& 78.51 & 78.17 & 78.67 & \textbf{80.10} \\

\hline

\textbf{Average rank}
& {8.28} & 9.24 & {8.24}
& {6.83} & {8.21} & 7.76
& {6.21} & {2.92} & 3.26
& {3.24} & \textbf{{1.81}} \\

\hline

\textbf{Average Std. Dev.}
& 8.50 & 9.35 & 10.74 & 9.41 & 7.46 & 7.60 & 8.20
& 6.90 & 6.87 & 6.15 & \textbf{5.99} \\

\hline

\multicolumn{12}{l}{
$^{\dagger}$ represents the proposed models.
The boldface indicates the best in terms of accuracy.
}
\\

\end{tabular}%
}
}

\end{table*}

\begin{table*}[!htbp]
\centering

\caption{{
Pairwise win--tie--loss (W--T--L) comparison of the proposed models
and baseline models on the 39 MD category UCI datasets.
}}
\label{tab:wtl_md}

\small
\renewcommand{\arraystretch}{1.20}
\setlength{\tabcolsep}{3pt}

\begin{tabular*}{\textwidth}{
@{\extracolsep{\fill}}
lccccc
@{}
}

\toprule

\textbf{Model} $\downarrow$
&
\makecell[c]{\textbf{RVFL}\textbf{woDL}\cite{HUANG2006489}}
&
\makecell[c]{\textbf{RVFL}\cite{pao1994learning}}
&
\makecell[c]{\textbf{NF-RVFL}\textbf{-R}\cite{10416391}}
&
\makecell[c]{\textbf{NF-RVFL}\textbf{-K}\cite{10416391}}
&
\makecell[c]{\textbf{NF-RVFL}\textbf{-C}\cite{10416391}}
\\

\midrule

RVFL
& [28,3,8]
& --
& --
& --
& -- \\

NF-RVFL-R
& [24,0,15]
& [19,3,17]
& --
& --
& -- \\

NF-RVFL-K
& [23,0,16]
& [19,3,17]
& [26,2,11]
& --
& -- \\

NF-RVFL-C
& [31,0,8]
& [30,2,7]
& [28,3,8]
& [27,1,11]
& -- \\

MCVELM
& [24,4,11]
& [16,4,19]
& {[19,2,18]}
& [20,1,18]
& {[10,1,28]} \\

Total-Var-RVFL
& {[31,2,6]}
& {[27,3,9]}
& {[22,1,16]}
& {[22,1,16]}
& {[14,1,24]} \\


\textbf{$\mathbf{CoreX}$-RVFL-S$^{\dagger}$}
& [39,0,0]
& [39,0,0]
& [34,3,2]
& [35,0,4]
& [34,1,4] \\

\textbf{$\mathbf{CoreX}$-RVFL-B$^{\dagger}$}
& [39,0,0]
& [39,0,0]
& [37,0,2]
& [35,0,4]
& {[33,0,6]} \\

\textbf{$\mathbf{CoreX}$-RVFL-G$^{\dagger}$}
& [39,0,0]
& [39,0,0]
& [36,2,1]
& [37,1,1]
& [36,1,2] \\

\textbf{$\mathbf{CoreX}$-RVFL$^{\dagger}$}
& [39,0,0]
& [39,0,0]
& [39,0,0]
& [39,0,0]
& [37,0,2] \\

\bottomrule

\end{tabular*}

\vspace{0.7em}

\begin{tabular*}{\textwidth}{
@{\extracolsep{\fill}}
lccccc
@{}
}

&
\makecell[c]{\textbf{MCVELM}\cite{iosifidis2013minimum}}
&
\makecell[c]{\textbf{Total-Var}\textbf{-RVFL}\cite{10.1007/978-3-030-63823-8_48}}
&
\makecell[c]{$\mathbf{CoreX}$-RVFL-S$^{\dagger}$}
&
\makecell[c]{$\mathbf{CoreX}$-RVFL-B$^{\dagger}$}
&
\makecell[c]{$\mathbf{CoreX}$-RVFL-G$^{\dagger}$}
\\

\midrule

Total-Var-RVFL
& {[30,3,6]}
& --
& --
& --
& -- \\

\textbf{$\mathbf{CoreX}$-RVFL-S$^{\dagger}$}
& [38,0,1]
& [37,1,1]
& --
& --
& -- \\

\textbf{$\mathbf{CoreX}$-RVFL-B$^{\dagger}$}
& [37,0,2]
& {[34,2,3]}
& {[13,7,19]}
& --
& -- \\

\textbf{$\mathbf{CoreX}$-RVFL-G$^{\dagger}$}
& [38,0,1]
& [36,1,2]
& [14,5,20]
& {[15,2,22]}
& -- \\

\textbf{$\mathbf{CoreX}$-RVFL$^{\dagger}$}
& [38,0,1]
& [36,0,3]
& [27,1,11]
& [30,3,6]
& {[31,3,5]} \\

\bottomrule

\end{tabular*}

\vspace{0.4em}

\begin{minipage}{\textwidth}
\footnotesize
{
Each entry denotes [Win, Tie, Loss] for the row model against the
corresponding column model. $^{\dagger}$ denotes the proposed models.
}
\end{minipage}

\end{table*}

\subsubsection{Evaluation on  MD Category Dataset}
{
Table \ref{tab:multi_small} presents the results on 39 MD category datasets in terms of average accuracy, rank, and standard deviation, while Supplementary Table~S2 reports the corresponding standard deviations and best hyperparameters. Among all models, $\mathbf{CoreX}$-RVFL achieves the highest average accuracy of 80.10\%, followed by $\mathbf{CoreX}$-RVFL-G, $\mathbf{CoreX}$-RVFL-S, and $\mathbf{CoreX}$-RVFL-B with 78.67\%, 78.51\%, and 78.17\%, respectively. The corresponding average accuracies of RVFL, RVFLwoDL, MCVELM, Total-var-RVFL, NF-RVFL-R, NF-RVFL-K, and NF-RVFL-C are 73.50\%, 72.99\%, 73.18\%, 73.52\%, 73.55\%, 73.88\%, and 75.00\%, respectively.
}

\noindent
{
\textbf{Statistical rank:} Average accuracy may be influenced by
exceptional performance on individual datasets and may not fully
reflect overall model effectiveness. Therefore, we adopt a
ranking-based evaluation \cite{demvsar2006statistical}, where models
are ranked separately on each dataset. {Models with
the same displayed accuracy receive the average of the ranks they
occupy.} Let \(R_r^s\) denote the rank of the \(r^{th}\) model on the
\(s^{th}\) dataset among \(u\) models and \(v\) datasets. The average
rank is computed as \(R_r=\frac{1}{v}\sum_{s=1}^{v}R_r^s\).
The average ranks of $\mathbf{CoreX}$-RVFL-S, $\mathbf{CoreX}$-RVFL-G,
$\mathbf{CoreX}$-RVFL-B, and $\mathbf{CoreX}$-RVFL are
{2.92}, {3.24}, 3.26, and
{1.81}, respectively. $\mathbf{CoreX}$-RVFL achieves
the lowest average rank and ranks first among all competing models,
followed by $\mathbf{CoreX}$-RVFL-S.
}

\noindent
\textbf{Friedman test:} The Friedman test \cite{friedman1940comparison}
is used to determine whether statistically significant differences
exist among the compared models. Under the null hypothesis, all models
are assumed to have equal average ranks. The test statistic is computed as
\(\chi^2_F = \frac{12v}{u(u+1){C}}
\left(\sum_{i=1}^{u} R_i^2 - \frac{u(u+1)^2}{4}\right)\),
{where
\(C=1-\frac{\sum_{s=1}^{v}\sum_g(t_{sg}^3-t_{sg})}{v(u^3-u)}\)
is the tie-correction factor and \(t_{sg}\) is the number of models
in tie group \(g\) on dataset \(s\).}
The corresponding \(F\)-statistic is
\(F_F = \left(\frac{v-1}{v(u-1)-\chi^2_F}\right)\chi^2_F\).
For 11 models evaluated on 39 datasets, we obtain
\(\chi^2_F = 256.78\) and \(F_F = 73.24\). At the 5\% significance
level, the critical value for \((10,380)\) degrees of freedom is
\(1.86\). Since \(73.24 > 1.86\), the null hypothesis is rejected,
confirming statistically significant differences among the
compared models.

\begin{table*}[ht!]
\centering

\caption{{
Classification accuracies along with average accuracy, rank, and standard deviation
(Std. Dev.) of the proposed $\mathbf{CoreX}$-RVFL-S,
$\mathbf{CoreX}$-RVFL-B, $\mathbf{CoreX}$-RVFL-G, and
$\mathbf{CoreX}$-RVFL models evaluated against baseline models on 34 BD category datasets.
}}
\label{tab:binary_small}

\renewcommand{\arraystretch}{1.3}

{\setlength{\tabcolsep}{1.5pt}

\resizebox{\textwidth}{!}{%

\begin{tabular}{@{}l*{14}{c}@{}}

\hline

\shortstack{\textbf{Model} $\rightarrow$\\\textbf{Dataset} $\downarrow$}
&
\shortstack{\textbf{RVFL}\\\cite{pao1994learning}}
&
\shortstack{\textbf{RVFL}\\\textbf{woDL}\cite{HUANG2006489}}
&
\shortstack{\textbf{MCV}\\\textbf{ELM}\cite{iosifidis2013minimum}}
&
\shortstack{\textbf{Total-Var}\\\textbf{RVFL}\cite{10.1007/978-3-030-63823-8_48}}
&
\shortstack{\textbf{NF-RVFL}\\\textbf{-R}\cite{10416391}}
&
\shortstack{\textbf{NF-RVFL}\\\textbf{-K}\cite{10416391}}
&
\shortstack{\textbf{NF-RVFL}\\\textbf{-C}\cite{10416391}}
&
\shortstack{\textbf{IFRVFL}\\\cite{9715258}}
&
\shortstack{\textbf{GEELM}\\\textbf{-LFDA}\cite{iosifidis2015graph}}
&
\shortstack{\textbf{GEELM}\\\textbf{-LDA}\cite{iosifidis2015graph}}
&
\shortstack{\textbf{$\mathbf{CoreX}$}\\\textbf{-RVFL-S}$^{\dagger}$}
&
\shortstack{\textbf{$\mathbf{CoreX}$}\\\textbf{-RVFL-B}$^{\dagger}$}
&
\shortstack{\textbf{$\mathbf{CoreX}$}\\\textbf{-RVFL-G}$^{\dagger}$}
&
\shortstack{\textbf{$\mathbf{CoreX}$}\\\textbf{-RVFL}$^{\dagger}$}
\\

\hline

acute\_inflammation
& \textbf{100.00} & \textbf{100.00} & \textbf{100.00} & \textbf{100.00}
& \textbf{100.00} & \textbf{100.00} & \textbf{100.00} & \textbf{100.00}
& \textbf{100.00} & \textbf{100.00}
& \textbf{100.00} & \textbf{100.00} & \textbf{100.00} & \textbf{100.00} \\

acute\_nephritis
& \textbf{100.00} & \textbf{100.00} & \textbf{100.00} & \textbf{100.00}
& \textbf{100.00} & \textbf{100.00} & \textbf{100.00} & \textbf{100.00}
& 95.83 & 95.83
& \textbf{100.00} & \textbf{100.00} & \textbf{100.00} & \textbf{100.00} \\

bank
& 89.41 & 89.49 & 89.67 & 89.67
& 89.43 & 89.45 & 89.91 & 89.12
& 89.60 & 46.50
& \textbf{89.93} & 89.89 & 89.85 & 89.91 \\

blood
& 76.51 & 76.91 & 77.31 & 76.91
& 77.84 & 77.84 & 77.44 & 77.44
& 67.17 & 76.24
& 81.34 & 81.21 & 81.48 & \textbf{81.61} \\

breast\_cancer
& 70.18 & 70.18 & 70.53 & 70.18
& 72.34 & 72.69 & 70.90 & 71.93
& \textbf{89.82} & 84.58
& 69.12 & 71.93 & 75.09 & 75.79 \\

\shortstack[l]{breast\_cancer\\\_wisc}
& 88.57 & 87.99 & 88.84 & 88.70
& 88.28 & 88.42 & 87.71 & 89.85
& 86.56 & 84.27
& \textbf{97.70} & 97.55 & 97.55 & 84.10 \\

\shortstack[l]{breast\_cancer\\\_wisc\_diag}
& 93.85 & 92.27 & 93.50 & 94.20
& 94.38 & 94.38 & 95.61 & 89.27
& 93.15 & 86.99
& 98.23 & 98.23 & \textbf{98.41} & 98.05 \\

\shortstack[l]{breast\_cancer\\\_wisc\_prog}
& 81.36 & 80.38 & 81.87 & 82.36
& 83.36 & 81.88 & 80.91 & 78.36
& 62.09 & 62.85
& \textbf{83.59} & 82.05 & 82.05 & 83.08 \\

chess\_krvkp
& 72.03 & 71.94 & 73.78 & 73.78
& 82.60 & 81.79 & 85.23 & 72.63
& 76.78 & 69.24
& 82.88 & 82.97 & 85.48 & \textbf{85.85} \\

\shortstack[l]{conn\_bench\_sonar\\\_mines\_rocks}
& 62.08 & 60.52 & 64.43 & 64.43
& 65.89 & 66.26 & 63.46 & 54.83
& \textbf{80.53} & 73.66
& 71.71 & 67.80 & 71.22 & 78.54 \\

connect\_4
& 75.45 & 75.41 & 75.45 & 75.50
& 75.48 & 75.50 & 76.22 & 75.34
& \textbf{76.73} & 75.43
& 75.47 & 75.51 & 75.49 & 75.45 \\

credit\_approval
& 85.22 & 85.36 & 85.51 & 85.51
& 85.94 & 85.94 & 85.80 & 86.52
& 85.51 & 85.65
& 86.52 & 86.23 & 86.96 & \textbf{88.12} \\

fertility
& 91.00 & 91.00 & 91.00 & \textbf{92.00}
& 91.00 & \textbf{92.00} & 91.00 & \textbf{92.00}
& 69.00 & 68.00
& 91.00 & 90.00 & 90.00 & \textbf{92.00} \\

haberman\_survival
& 73.49 & 73.82 & 73.49 & 74.47
& 75.13 & 75.13 & 75.46 & 75.13
& 55.56 & 52.29
& 77.05 & 77.38 & 77.05 & \textbf{78.03} \\

heart\_hungarian
& 73.82 & 74.49 & 74.16 & 75.87
& 76.90 & 76.56 & 78.25 & 76.88
& 83.73 & 85.08
& 84.48 & 83.10 & 83.45 & \textbf{87.24} \\

hepatitis
& 85.16 & 82.58 & 85.16 & 85.81
& 85.81 & 87.10 & 85.81 & 85.81
& 85.16 & 85.81
& 87.10 & 87.10 & 87.10 & \textbf{88.39} \\

horse\_colic
& 85.88 & 85.32 & 86.15 & 86.41
& 86.69 & 86.43 & 86.69 & 85.60
& 75.81 & 74.75
& 86.30 & 86.30 & 86.30 & \textbf{87.12} \\

ilpd\_indian\_liver
& 71.53 & 72.21 & 72.55 & 72.56
& 72.39 & 72.39 & 72.22 & 72.73
& 61.75 & 61.44
& 73.79 & 73.62 & \textbf{73.97} & 73.45 \\

ionosphere
& 88.64 & 86.92 & 88.33 & 89.48
& 88.35 & 89.76 & 88.91 & 84.36
& 83.23 & 82.66
& 94.29 & 92.29 & 91.71 & \textbf{95.43} \\

magic
& 78.75 & 78.53 & 78.76 & 78.72
& 76.34 & 76.33 & 78.40 & 77.53
& 77.43 & 78.36
& 80.44 & 80.36 & 80.38 & \textbf{85.94} \\

mammographic
& 79.92 & 79.30 & 80.23 & 80.02
& 79.30 & 79.50 & 79.19 & 79.71
& 75.76 & 73.79
& 83.33 & 83.02 & 83.54 & \textbf{83.96} \\

\shortstack[l]{molec\_biol\\\_promoter}
& 72.77 & 74.63 & 72.68 & 78.27
& 82.03 & 82.08 & 82.03 & 78.40
& 71.82 & 77.49
& 77.14 & 81.90 & 80.95 & \textbf{93.33} \\

\shortstack[l]{oocytes\_merluccius\\\_nucleus\_4d}
& 82.29 & 81.50 & 82.19 & 82.39
& 81.60 & 81.70 & 82.19 & 79.16
& 82.00 & 82.73
& 82.94 & \textbf{84.02} & 83.73 & \textbf{84.02} \\

parkinsons
& 80.51 & 80.51 & 83.59 & 82.05
& 83.08 & 83.08 & 84.10 & 78.46
& 84.10 & 83.59
& 84.10 & 84.62 & \textbf{90.77} & 85.64 \\

pima
& 72.01 & 72.27 & 72.92 & 72.92
& 73.70 & 72.92 & 72.66 & 73.83
& 66.40 & 54.06
& 78.82 & 78.82 & 78.95 & \textbf{79.22} \\

\shortstack[l]{pittsburg\_bridges\\\_T\_OR\_D}
& 87.19 & 87.19 & 90.14 & 89.14
& 90.19 & 88.24 & 90.19 & 89.19
& 82.14 & 80.19
& \textbf{94.00} & \textbf{94.00} & 93.00 & \textbf{94.00} \\

spambase
& 88.55 & 87.05 & 87.44 & 88.61
& 88.96 & 88.96 & 89.39 & 85.09
& 88.96 & 88.55
& 91.43 & 87.76 & 88.76 & \textbf{92.89} \\
spect
& 68.30 & 66.79 & 67.92 & 69.06
& 69.06 & 69.43 & 68.68 & 68.30
& 63.40 & 62.64
& 72.45 & 72.45 & 72.83 & \textbf{73.96} \\
spectf
& 79.34 & 79.72 & 79.72 & 79.71
& 79.72 & 79.72 & 79.72 & 79.34
& 80.10 & 80.85
& 81.89 & 82.64 & 82.64 & \textbf{83.77} \\
\shortstack[l]{statlog\_australian\\\_credit}
& 68.26 & 68.41 & 68.55 & 68.70
& \textbf{69.28} & 68.84 & 68.84 & 68.99
& 68.84 & 68.99
& 68.55 & \textbf{69.28} & 68.70 & 68.99 \\
\shortstack[l]{statlog\_german\\\_credit}
& 76.90 & 75.70 & 76.40 & 77.00
& 77.10 & 77.70 & 77.70 & 76.70
& 66.70 & 53.90
& 78.10 & 77.70 & 78.10 & \textbf{78.40} \\
statlog\_heart
& 80.37 & 80.00 & 82.59 & 81.48
& 81.48 & 82.22 & 81.85 & 81.85
& 73.70 & 74.81
& 86.30 & 86.30 & \textbf{86.67} & \textbf{86.67} \\
titanic
& 77.92 & 77.92 & 79.05 & 78.69
& 78.46 & 79.05 & 79.05 & 79.05
& 58.01 & 61.02
& 78.50 & 79.09 & 78.36 & \textbf{79.27} \\
\shortstack[l]{vertebral\_column\\\_2clases}
& 71.29 & 70.65 & 74.52 & 72.58
& 79.03 & 81.61 & 80.32 & 85.48
& \textbf{94.84} & 92.26
& 77.10 & 80.32 & 81.61 & 88.39 \\
\hline
\textbf{Average accuracy}
& 80.25 & 79.91 & 80.84 & 81.09
& 81.80 & 81.91 & 81.94 & 80.56
& 78.01 & 75.43
& 83.69 & 83.69 & 84.18 & \textbf{85.31} \\
\hline
\textbf{Average rank}
& {10.50} & 11.24 & {8.87}
& {7.96} & {7.31}
& {6.82} & {6.91}
& {8.88} & {9.88} & 10.47
& 4.71 & 4.51 & 4.29 & \textbf{{2.65}} \\
\hline
\textbf{Average Std. Dev.}
& 8.87 & 9.08 & 8.12 & 8.45
& 7.31 & 6.88 & 7.40 & 7.65
& 10.94 & 12.66
& 7.85 & 6.29 & 6.39 & \textbf{5.63} \\

\hline

\multicolumn{15}{l}{
$^{\dagger}$ represents the proposed models.
The boldface indicates the best in terms of accuracy.
}
\end{tabular}%
}
}
\end{table*}

\begin{table*}[ht!]
\centering

\caption{{
Pairwise win--tie--loss (W--T--L) comparison of the proposed models
and baseline models on the 34 BD category UCI datasets.
}}
\label{tab:wtl_bd}

\small
\renewcommand{\arraystretch}{1.20}
\setlength{\tabcolsep}{2pt}

\begin{tabular*}{\textwidth}{
@{}l@{\extracolsep{\fill}}cccccc@{}
}

\toprule

\textbf{Model} $\downarrow$
&
\makecell[c]{\textbf{RVFL}\\\textbf{woDL}\cite{HUANG2006489}}
&
\makecell[c]{\textbf{RVFL}\\\cite{pao1994learning}}
&
\makecell[c]{\textbf{NF-RVFL}\\\textbf{-R}\cite{10416391}}
&
\makecell[c]{\textbf{NF-RVFL}\\\textbf{-K}\cite{10416391}}
&
\makecell[c]{\textbf{NF-RVFL}\\\textbf{-C}\cite{10416391}}
&
\makecell[c]{\textbf{MCVELM}\\\cite{iosifidis2013minimum}}
\\

\midrule

RVFL
& [17,7,10]
& --
& --
& --
& --
& -- \\

NF-RVFL-R
& {[27,5,2]}
& [26,3,5]
& --
& --
& --
& -- \\

NF-RVFL-K
& [29,3,2]
& [28,2,4]
& {[16,10,8]}
& --
& --
& -- \\

NF-RVFL-C
& [27,4,3]
& [26,3,5]
& {[15,8,11]}
& [12,6,16]
& --
& -- \\

MCVELM
& [27,4,3]
& {[21,6,7]}
& [9,4,21]
& {[9,5,20]}
& {[8,6,20]}
& -- \\

Total-Var-RVFL
& {[29,4,1]}
& [30,3,1]
& [10,5,19]
& {[8,5,21]}
& [11,3,20]
& {[16,7,11]} \\

IFRVFL
& [21,2,11]
& [17,4,13]
& {[10,4,20]}
& {[10,5,19]}
& [9,6,19]
& [15,3,16] \\

GEELM-LFDA
& {[15,1,18]}
& {[12,2,20]}
& {[10,2,22]}
& {[10,3,21]}
& {[6,3,25]}
& {[10,3,21]} \\

GEELM-LDA
& {[13,1,20]}
& {[11,2,21]}
& {[8,2,24]}
& {[9,1,24]}
& {[7,2,25]}
& {[11,2,21]} \\

\textbf{$\mathbf{CoreX}$-RVFL-S$^{\dagger}$}
& [30,3,1]
& [30,3,1]
& [25,3,6]
& [23,3,8]
& [22,4,8]
& [28,4,2] \\

\textbf{$\mathbf{CoreX}$-RVFL-B$^{\dagger}$}
& [31,2,1]
& [30,2,2]
& [25,3,6]
& [24,4,6]
& [23,4,7]
& [31,2,1] \\

\textbf{$\mathbf{CoreX}$-RVFL-G$^{\dagger}$}
& [31,2,1]
& [31,2,1]
& [25,2,7]
& [23,4,7]
& [24,2,8]
& [30,2,2] \\

\textbf{$\mathbf{CoreX}$-RVFL$^{\dagger}$}
& [31,2,1]
& {[30,3,1]}
& [28,2,4]
& [29,3,2]
& {[29,3,2]}
& {[30,3,1]} \\

\bottomrule

\end{tabular*}

\vspace{0.7em}


\begin{tabular*}{\textwidth}{
@{}l@{\extracolsep{\fill}}ccccccc@{}
}

&
\makecell[c]{\textbf{Total-Var}\\\textbf{-RVFL}\cite{10.1007/978-3-030-63823-8_48}}
&
\makecell[c]{\textbf{IFRVFL}\\\cite{9715258}}
&
\makecell[c]{\textbf{GEELM}\\\textbf{-LFDA}\cite{iosifidis2015graph}}
&
\makecell[c]{\textbf{GEELM}\\\textbf{-LDA}\cite{iosifidis2015graph}}
&
\makecell[c]{$\mathbf{CoreX}$\\-RVFL-S$^{\dagger}$}
&
\makecell[c]{$\mathbf{CoreX}$\\-RVFL-B$^{\dagger}$}
&
\makecell[c]{$\mathbf{CoreX}$\\-RVFL-G$^{\dagger}$}
\\

\midrule

IFRVFL
& [14,4,16]
& --
& --
& --
& --
& --
& -- \\

GEELM-LFDA
& {[10,2,22]}
& {[12,1,21]}
& --
& --
& --
& --
& -- \\

GEELM-LDA
& {[9,2,23]}
& {[10,3,21]}
& {[12,2,20]}
& --
& --
& --
& -- \\

\textbf{$\mathbf{CoreX}$-RVFL-S$^{\dagger}$}
& [25,2,7]
& [25,3,6]
& {[27,2,5]}
& {[27,1,6]}
& --
& --
& -- \\

\textbf{$\mathbf{CoreX}$-RVFL-B$^{\dagger}$}
& [28,2,4]
& [28,3,3]
& {[27,1,6]}
& {[28,1,5]}
& [11,9,14]
& --
& -- \\

\textbf{$\mathbf{CoreX}$-RVFL-G$^{\dagger}$}
& [26,3,5]
& [28,2,4]
& {[26,1,7]}
& {[28,1,5]}
& [17,6,11]
& [17,8,9]
& -- \\

\textbf{$\mathbf{CoreX}$-RVFL$^{\dagger}$}
& [29,3,2]
& [29,4,1]
& {[28,1,5]}
& {[29,2,3]}
& [25,3,6]
& [25,4,5]
& [26,3,5] \\

\bottomrule

\end{tabular*}

\vspace{0.35em}

\begin{minipage}{\textwidth}
\footnotesize
{
Each entry denotes [Win, Tie, Loss] for the row model against the
corresponding column model. $^{\dagger}$ denotes the proposed models.
}
\end{minipage}

\end{table*}

\begin{table*}[!htbp]
\centering

\caption{{
Average classification accuracies and standard deviations of RVFL and the
proposed $\mathbf{CoreX}$-RVFL variants on six UCI datasets under Gaussian
noise levels of 5\%, 10\%, 15\%, 20\%, and 30\%.
}}
\label{tab:noise-datasets}

\small
\renewcommand{\arraystretch}{1.18}
\setlength{\tabcolsep}{1.5pt}

\begin{tabular*}{\textwidth}{
@{\extracolsep{\fill}}
lccccccc
@{}
}

\toprule

\textbf{Model}
&
\makecell[c]{\textbf{audiology}\\\textbf{\_std}}
&
\makecell[c]{\textbf{conn\_bench}\\\textbf{\_sonar\_mines}\\\textbf{\_rocks}}
&
\textbf{parkinsons}
&
\makecell[c]{\textbf{statlog}\\\textbf{\_australian}\\\textbf{\_credit}}
&
\makecell[c]{\textbf{statlog}\\\textbf{\_vehicle}}
&
\makecell[c]{\textbf{vertebral}\\\textbf{\_column}\\\textbf{\_3clases}}
&
\makecell[c]{\textbf{Overall}\\\textbf{Avg.}}
\\

\midrule

RVFL \cite{pao1994learning}
&
(69.74, 1.52)
&
(66.83, 1.54)
&
(83.69, 0.38)
&
(68.20, 0.15)
&
(78.37, 3.46)
&
(64.52, 2.64)
&
(71.89, 1.61)
\\

$\mathbf{CoreX}$-RVFL-S$^{\dagger}$
&
(71.18, 1.57)
&
(70.83, 1.49)
&
(83.79, 0.84)
&
(68.72, 0.34)
&
(78.44, 4.10)
&
(64.84, 2.67)
&
(72.97, 1.83)
\\

$\mathbf{CoreX}$-RVFL-B$^{\dagger}$
&
(70.97, 1.82)
&
(67.80, 2.02)
&
(84.31, 0.77)
&
(68.90, 0.15)
&
(78.65, 3.28)
&
(64.13, 3.26)
&
(72.46, 1.88)
\\

$\mathbf{CoreX}$-RVFL-G$^{\dagger}$
&
(70.05, 2.31)
&
(71.51, 0.79)
&
\textbf{(86.15,0.56)}
&
(68.78, 0.12)
&
(78.11, 3.89)
&
(69.29, 3.58)
&
(73.98, 1.87)
\\

\textbf{$\mathbf{CoreX}$-RVFL$^{\dagger}$}
&
\textbf{(71.90, 1.39)}
&
\textbf{(77.85, 1.59)}
&
(85.74, 1.36)
&
\textbf{(69.07, 0.12)}
&
\textbf{(79.48, 3.50)}
&
\textbf{(72.65, 1.97)}
&
\textbf{(76.12, 1.65)}
\\

\bottomrule

\end{tabular*}

\vspace{0.3em}

\begin{minipage}{\textwidth}
\footnotesize
{
Each entry is reported as (Avg. Acc., Std. Dev.), where Std. Dev. denotes
the variation in accuracy across the five Gaussian-noise levels.
Boldface indicates the highest Avg. Acc. for each dataset.
$^{\dagger}$ denotes the proposed models.
}
\end{minipage}

\end{table*}


\noindent
{
\textbf{Nemenyi post hoc test:} The Nemenyi post hoc test
\cite{demvsar2006statistical} evaluates pairwise differences between
models using the critical difference
\(\text{C.D.}=q_{\alpha}\sqrt{\frac{u(u+1)}{6v}}\).
At the 5\% significance level,
\(q_{\alpha}={3.219}\), yielding
\(\text{C.D.}={2.42}\).
The average-rank differences of $\mathbf{CoreX}$-RVFL and
$\mathbf{CoreX}$-RVFL-S from RVFL, RVFLwoDL, NF-RVFL-R, NF-RVFL-K,
NF-RVFL-C, MCVELM, and Total-var-RVFL are
{(6.47, 5.36)}, {(7.44, 6.32)},
(6.40, 5.28), {(5.95, 4.83)},
{(4.40, 3.28)}, {(6.44, 5.32)},
and {(5.03, 3.91)}, respectively.
{Thus, $\mathbf{CoreX}$-RVFL and $\mathbf{CoreX}$-RVFL-S
have significantly lower average ranks than all seven baselines.
$\mathbf{CoreX}$-RVFL-B and $\mathbf{CoreX}$-RVFL-G also exceed the
critical difference against all seven baselines.}
}

\noindent
{
\textbf{Win-tie-loss test:} For further analysis, we employ the
win-tie-loss sign test \cite{demvsar2006statistical}.
Table~\ref{tab:wtl_md} reports pairwise comparisons between the proposed
and baseline models, where each entry $[x,y,z]$ denotes the numbers of
wins, ties, and losses, respectively, of the row model against the
column model. Under the null hypothesis, both models are assumed to
perform equally well. {Each tie counts as half a win
for each model, giving the row model a tie-adjusted win score of
\(x+y/2\). Using the normal approximation, the cutoff at the
unadjusted two-sided 5\% level is \(v/2+1.96(\sqrt{v}/2)\), where
\(v\) is the total number of datasets. For \(v=39\), the cutoff is
approximately \(25.62\), so at least 26 wins are required when
there are no ties.}
$\mathbf{CoreX}$-RVFL achieves at least 36 wins against every baseline
model, while $\mathbf{CoreX}$-RVFL-S, $\mathbf{CoreX}$-RVFL-B, and
$\mathbf{CoreX}$-RVFL-G also exceed the significance threshold against
all considered baselines. These results further support the statistical
superiority of the proposed models.
}

\noindent
\textbf{Absolute, normalized performance, and effect size analysis:}
{In addition to ranking-based evaluation, we further assess the practical significance of the improvements using absolute and normalized performance differences, along with effect size measures.

The proposed $\mathbf{CoreX}$-RVFL achieves an absolute gain of {5.10 percentage points} and a normalized performance improvement of approximately 6.8\% over the best competing baseline model (NF-RVFL-C), with a corresponding Cohen’s {$d_z$} \cite{cohen1988statistical} effect size of {0.79}, indicating a moderate to large practical improvement. Moreover, when compared with the conventional RVFL baseline, the proposed method yields an absolute average performance gain of {6.60 percentage points} across the 39 datasets, corresponding to a normalized (relative) improvement of 8.98\%. The resulting Cohen’s {$d_z$} effect size of {0.85} indicates a large effect, confirming that the proposed framework delivers substantial and practically meaningful performance gains beyond ranking-based comparisons.}

\subsubsection{{Evaluation on BD Category Dataset}}

{
{Table \ref{tab:binary_small} summarizes the experimental results on 34 BD category datasets, reporting the average accuracy, rank, and standard deviation across different models. Supplementary Table~S3 provides the corresponding standard deviations and best hyperparameter settings for each proposed model across all datasets.} Among all, the proposed $\mathbf{CoreX}$-RVFL emerges as the best-performing model, achieving the highest average accuracy of 85.31\%, {which is 3.37 percentage points higher than
the 81.94\% achieved by NF-RVFL-C, the strongest baseline}. This is followed by $\mathbf{CoreX}$-RVFL-G (84.18\%), $\mathbf{CoreX}$-RVFL-S (83.69\%), and $\mathbf{CoreX}$-RVFL-B (83.69\%), all outperforming baseline models. Moreover, $\mathbf{CoreX}$-RVFL, $\mathbf{CoreX}$-RVFL-G, and $\mathbf{CoreX}$-RVFL-B demonstrate the lowest standard deviations (5.63, 6.39, and 6.29, respectively), highlighting the remarkable stability and reliability of their predictions. $\mathbf{CoreX}$-RVFL-S shows an average standard deviation of 7.85, lower than most of the baseline model's average standard deviation.

\noindent
\textbf{Statistical rank:} The average ranks of the proposed $\mathbf{CoreX}$-RVFL-S, $\mathbf{CoreX}$-RVFL-B, $\mathbf{CoreX}$-RVFL-G, and $\mathbf{CoreX}$-RVFL are 4.71, 4.51, 4.29, and 2.65, respectively, with $\mathbf{CoreX}$-RVFL achieving the lowest rank. {The three single-module variants also achieve lower
average ranks than NF-RVFL-K, the highest-ranked baseline, whose
average rank is 6.82.}

\noindent
\textbf{Friedman test:} For this test we get the results \(\chi^2_F = 192.10\), \(F_F = 25.37\) and the critical value from the statistical F-distribution table for (13, 429) degrees of freedom is $1.74$ at 5\% significance level. As $25.37>1.74$, the
null hypothesis is rejected, confirming that the models' performances are significantly different.

\noindent
\textbf{Nemenyi post hoc test:} At a 5\% significance level,
\(q_{\alpha}={3.354}\), yielding a C.D. value of
\({3.40}\).
{$\mathbf{CoreX}$-RVFL has a significantly lower
average rank than each of the ten external baselines.}
Further, $\mathbf{CoreX}$-RVFL-S, $\mathbf{CoreX}$-RVFL-B, and
$\mathbf{CoreX}$-RVFL-G {have significantly lower
average ranks than} RVFL, RVFLwoDL, {MCVELM, IFRVFL,}
GEELM-LDA, and GEELM-LFDA.
{$\mathbf{CoreX}$-RVFL-B and $\mathbf{CoreX}$-RVFL-G
also have significantly lower average ranks than Total-Var-RVFL.}

\noindent
\textbf{Win-tie-loss test:} Table~\ref{tab:wtl_bd} further validates the statistical findings using the win-tie-loss (W-T-L) sign test.
{Using the same normal approximation as in
Section~5.1.1, each tie contributes half a win to each model.
For \(v=34\), the cutoff at the unadjusted two-sided 5\% level is
\(34/2+1.96(\sqrt{34}/2)\approx22.71\). This corresponds to at
least 23 wins when there are no ties.}
The proposed $\mathbf{CoreX}$-RVFL model achieves
{28--31 wins against each baseline models.} {Against NF-RVFL-R, $\mathbf{CoreX}$-RVFL records
28 wins, two ties, and four losses, giving a tie-adjusted win
score of \(28+2/2=29\).} Additionally, $\mathbf{CoreX}$-RVFL-S, $\mathbf{CoreX}$-RVFL-B,
and $\mathbf{CoreX}$-RVFL-G each secure more than 25 wins against
RVFL, RVFLwoDL, MCVELM, GEELM-LDA, and GEELM-LFDA.
Furthermore, $\mathbf{CoreX}$-RVFL-B and $\mathbf{CoreX}$-RVFL-G
achieve {28 and 26 wins, respectively,} against
Total-Var-RVFL and {28 wins each against} IF-RVFL.
Although $\mathbf{CoreX}$-RVFL-S, $\mathbf{CoreX}$-RVFL-B, and
$\mathbf{CoreX}$-RVFL-G {do not exceed the Nemenyi
critical difference against all baselines}, their consistently
higher win rates indicate strong competitiveness. Overall, these
results demonstrate the effectiveness of the proposed models over
existing methods.

\noindent
\textbf{Absolute, Normalized Performance, and Effect Size Analysis:}
{Consistent with our evaluation in the previous section, we further
contextualized these results by calculating effect sizes and absolute
performance gaps to ensure the practical significance of our
improvements is not masked by ranking statistics alone. When comparing
the primary $\mathbf{CoreX}$-RVFL framework against the standard RVFL
baseline, our proposed method achieves an absolute average performance
gain of 5.06 percentage points across the 34 datasets, which corresponds
to a normalized relative improvement of 6.31\%. Furthermore,
{dividing the mean of the paired accuracy differences
in Table~\ref{tab:binary_small} by their sample standard deviation
yields Cohen's $d_z \approx 0.93$ \cite{cohen1988statistical}.}}


\subsubsection{Evaluation on UCI Datasets with Gaussian Noise}

{
To assess the robustness of the proposed $\mathbf{CoreX}$-RVFL model, we consider a diverse set of six datasets with varying characteristics. The selection criteria and level-wise results are provided in Supplementary Section~S3.3, while the optimal hyperparameter settings are reported in Supplementary Table~S6.
}

{
To provide a thorough assessment of model performance under different scenarios, Gaussian noise levels of 5\%, 10\%, 15\%, 20\%, and 30\% are introduced to evaluate the robustness of the proposed $\mathbf{CoreX}$-RVFL-S, $\mathbf{CoreX}$-RVFL-B, $\mathbf{CoreX}$-RVFL-G, and $\mathbf{CoreX}$-RVFL models against noise. Table~\ref{tab:noise-datasets}, together with the level-wise results in
Supplementary Table~S4, the requested average-accuracy and
standard-deviation summary in Supplementary Table~S5, and the trends in
Supplementary Figure~{S1}, summarizes the outcomes
across Gaussian-noise levels.
}{
The proposed models generally demonstrate better performance than the baseline RVFL model under noisy conditions. Across all considered noise levels, $\mathbf{CoreX}$-RVFL-S, $\mathbf{CoreX}$-RVFL-B, $\mathbf{CoreX}$-RVFL-G, and $\mathbf{CoreX}$-RVFL achieve overall average accuracies of 72.97\%, 72.46\%, 73.98\%, and 76.12\%, respectively. In particular, $\mathbf{CoreX}$-RVFL consistently achieves the best performance on the \nolinkurl{conn_bench_sonar_mines_rocks} dataset across all considered noise levels, although it does not provide the best performance at 0\% noise. Notably, at 20\% Gaussian noise, $\mathbf{CoreX}$-RVFL achieves an accuracy of 80.98\%, compared with 64.88\% for the standard RVFL model, corresponding to an improvement of approximately 16 percentage points.
} {Across the six datasets and five noise levels in
Table~5, $\mathbf{CoreX}$-RVFL achieves a mean accuracy of 76.12\%,
compared with 71.89\% for standard RVFL, a gain of 4.23 percentage
points. On the \texttt{parkinsons} dataset, however,
$\mathbf{CoreX}$-RVFL-G achieves 86.15\%, compared with 85.74\% for
$\mathbf{CoreX}$-RVFL.} {To further examine robustness beyond Gaussian perturbations, additional experiments under feature missingness and label noise are provided in Supplementary Section~S10.4 and Supplementary Table~S21.
}


\begin{table*}[!htbp]
\centering

\caption{{
Classification accuracies, average accuracies, and average ranks of
$\mathbf{CoreX}$-edRVFL and baseline models on twelve C-1 category datasets.
}}
\label{tab:deepc1}

\footnotesize
\renewcommand{\arraystretch}{1.20}
\setlength{\tabcolsep}{1.0pt}

\begin{tabular*}{\textwidth}{
@{\extracolsep{\fill}}
lcccccccccc
@{}
}

\toprule

\textbf{Dataset}
&
\makecell[c]{\textbf{BLS}\\\cite{7987745}}
&
\makecell[c]{\textbf{H-ELM}\\\cite{7103337}}
&
\makecell[c]{\textbf{dRVFL}\\\cite{shi2021random}}
&
\makecell[c]{\textbf{edRVFL}\\\cite{shi2021random}}
&
\makecell[c]{\textbf{Fuzzy}\\\textbf{BLS}\\\cite{8432091}}
&
\makecell[c]{\textbf{edEGE}\\\textbf{RVFL}\\\cite{9893913}}
&
\makecell[c]{\textbf{edRVFL}\\\textbf{-FIS-R}\\\cite{10552388}}
&
\makecell[c]{\textbf{edRVFL}\\\textbf{-FIS-K}\\\cite{10552388}}
&
\makecell[c]{\textbf{edRVFL}\\\textbf{-FIS-C}\\\cite{10552388}}
&
\makecell[c]{\textbf{$\mathbf{CoreX}$}\\\textbf{-edRVFL}$^{\dagger}$}
\\

\midrule

breast-cancer-wisc
& 96.59 & 95.96 & 95.67 & 97.14 & 97.00 & 97.00
& 96.57 & 97.29 & \textbf{97.43} & \textbf{97.43} \\

echocardiogram
& 84.16 & 83.97 & 84.29 & 84.09 & 83.86 & 84.85
& 84.84 & 84.82 & \textbf{85.61} & \textbf{85.61} \\

ecoli
& 87.50 & 87.50 & 87.57 & 87.50 & 87.50 & 87.50
& 87.75 & \textbf{87.91} & 87.75 & 87.80 \\

energy-y1
& 93.77 & 93.77 & 92.86 & 93.10 & 93.86 & 94.33
& 94.33 & 94.25 & 94.10 & \textbf{98.56} \\

flags
& 48.58 & 47.64 & 43.00 & 48.58 & 53.85 & 48.58
& 49.36 & 54.15 & \textbf{54.87} & 50.00 \\

iris
& 97.36 & 97.32 & 95.95 & 96.62 & 95.44 & 97.49
& 96.62 & 97.30 & 97.49 & \textbf{98.86} \\

led-display
& 73.10 & 73.10 & 72.60 & 73.60 & 73.10 & 73.60
& 73.60 & 73.60 & 73.60 & \textbf{73.90} \\

mammographic
& 79.00 & 79.00 & 79.09 & 79.09 & 79.00 & 79.00
& 82.25 & 82.25 & 82.25 & \textbf{85.87} \\

\makecell[l]{pittsburg-bridges\\-REL-L}
& 65.47 & 65.47 & 65.57 & 65.48 & 65.33 & 65.53
& 65.64 & 65.87 & 65.87 & \textbf{67.86} \\

\makecell[l]{pittsburg-bridges\\-T-OR-D}
& 86.56 & 86.36 & 85.76 & 86.76 & 84.12 & 85.71
& 85.71 & 88.05 & 88.05 & \textbf{89.78} \\

statlog-heart
& 85.86 & 85.86 & 87.34 & 87.40 & 85.67 & 87.62
& 87.94 & 87.67 & 87.67 & \textbf{88.06} \\

statlog-vehicle
& 82.75 & 82.75 & 82.86 & 82.97 & 82.97 & 84.03
& 82.92 & 84.03 & 84.03 & \textbf{87.61} \\

\midrule

\textbf{Avg. Acc.}
& 81.73 & 81.56 & 81.05 & 81.86 & 81.81
& 82.10 & 82.29 & 83.10 & 83.23 & \textbf{84.28} \\

\textbf{Avg. Rank}
& 7.38 & 8.04 & 7.71 & 6.29 & 7.88
& 5.29 & 4.92 & 3.29 & 2.79 & \textbf{1.42} \\

\bottomrule

\end{tabular*}

\vspace{0.3em}

\begin{minipage}{\textwidth}
\footnotesize
{
Boldface indicates the highest classification accuracy for each dataset
and the best summary statistic. $^{\dagger}$ denotes the proposed model.
}
\end{minipage}

\end{table*}

\begin{table*}[ht!]
\centering

\caption{{
Classification accuracies, average accuracies, and average ranks of
$\mathbf{CoreX}$-edRVFL and baseline models on eight C-2 category datasets.
}}
\label{tab:deepc2}
\footnotesize
\renewcommand{\arraystretch}{1.20}
\setlength{\tabcolsep}{1.0pt}

\begin{tabular*}{\textwidth}{
@{\extracolsep{\fill}}
lcccccccccc
@{}
}

\toprule

\textbf{Dataset}
&
\makecell[c]{\textbf{BLS}\\\cite{7987745}}
&
\makecell[c]{\textbf{H-ELM}\\\cite{7103337}}
&
\makecell[c]{\textbf{dRVFL}\\\cite{shi2021random}}
&
\makecell[c]{\textbf{edRVFL}\\\cite{shi2021random}}
&
\makecell[c]{\textbf{Fuzzy}\\\textbf{BLS}\\\cite{8432091}}
&
\makecell[c]{\textbf{edEGE}\\\textbf{RVFL}\\\cite{9893913}}
&
\makecell[c]{\textbf{edRVFL}\\\textbf{-FIS-R}\\\cite{10552388}}
&
\makecell[c]{\textbf{edRVFL}\\\textbf{-FIS-K}\\\cite{10552388}}
&
\makecell[c]{\textbf{edRVFL}\\\textbf{-FIS-C}\\\cite{10552388}}
&
\makecell[c]{\textbf{$\mathbf{CoreX}$}\\\textbf{-edRVFL}$^{\dagger}$}
\\

\midrule

car
& 96.64
& 95.53
& 97.80
& 98.03
& 96.64
& 97.80
& 98.09
& 97.69
& \textbf{98.32}
& 97.86
\\

\makecell[l]{cardiotocography\\-10clases}
& 82.36
& 82.77
& 82.30
& 82.77
& 82.77
& 82.86
& 82.91
& 82.93
& 83.24
& \textbf{83.90}
\\

\makecell[l]{cardiotocography\\-3clases}
& 91.78
& 91.89
& 91.67
& 92.56
& 91.79
& 92.23
& 92.18
& 92.74
& 92.66
& \textbf{93.46}
\\

chess-krvkp
& 98.39
& 98.39
& 98.40
& 98.69
& 98.42
& 98.87
& 98.68
& 98.68
& 98.68
& \textbf{98.89}
\\

contrac
& 52.11
& 52.35
& 52.73
& 52.63
& 52.47
& 51.77
& 52.49
& 52.92
& 52.77
& \textbf{53.06}
\\

titanic
& 79.56
& 78.35
& 78.95
& 78.59
& 78.69
& 81.23
& 78.95
& 80.02
& 80.58
& \textbf{82.55}
\\

wine-quality-red
& 65.35
& 65.78
& 64.30
& 67.11
& 65.02
& 65.69
& 67.78
& 66.65
& 67.78
& \textbf{69.69}
\\

yeast
& 59.57
& 59.78
& 60.27
& 59.01
& 59.57
& 58.92
& 60.02
& 60.26
& 60.57
& \textbf{62.37}
\\

\midrule

\textbf{Avg. Acc.}
& 78.22
& 78.11
& 78.30
& 78.67
& 78.17
& 78.67
& 78.89
& 78.99
& 79.33
& \textbf{80.22}
\\

\textbf{Avg. Rank}
& 8.19
& 7.94
& 7.13
& 5.50
& 7.75
& 5.81
& 4.63
& 4.00
& 2.69
& \textbf{1.38}
\\

\bottomrule

\end{tabular*}

\vspace{0.3em}

\begin{minipage}{\textwidth}
\footnotesize
{
Boldface indicates the highest classification accuracy for each dataset
and the best summary statistic. $^{\dagger}$ denotes the proposed model.
}
\end{minipage}

\end{table*}

\subsection{Experimental Evaluation of CoreX-edRVFL}
\label{sec:corex_edrvfl_exp}

{
This subsection evaluates $\mathbf{CoreX}$-edRVFL against established deep and ensemble
RVFL-based methods on the C-1 and C-2 UCI benchmark groups. The extended
large-scale comparison, module-wise ablation, and computational-efficiency
results are reported in Supplementary Sections~S10.1--S10.3.
}

\subsubsection{Experimental Results, Discussions, and Statistical Analysis on C-1 Category UCI Datasets}

{
The proposed $\mathbf{CoreX}$-edRVFL model is benchmarked against nine
baseline models on twelve C-1 datasets. Table~\ref{tab:deepc1} reports
the classification accuracies and summary statistics, while Supplementary
Tables~S7, S8, and S10 provide the win--tie--loss results, complete ranks,
and dataset characteristics, respectively. $\mathbf{CoreX}$-edRVFL
achieves the highest average accuracy of 84.28\%, the best average rank
of 1.42, and the best or tied-best accuracy on ten of the twelve datasets.
The strongest baseline, edRVFL-FIS-C, obtains an average accuracy of
83.23\% and an average rank of 2.79, followed by edRVFL-FIS-K with
83.10\% and rank 3.29.
}

{Across the C-1 datasets, $\mathbf{CoreX}$-edRVFL
leads edRVFL-FIS-C by 1.05 percentage points in average accuracy.}

\noindent
\textbf{{Statistical Rank:}}
{
The ranking analysis further reinforces these findings. $\mathbf{CoreX}$-edRVFL achieves the lowest average rank of 1.42, followed by edRVFL-FIS-C and edRVFL-FIS-K with average ranks of 2.79 and 3.29, respectively. The complete dataset-wise ranks are reported in Supplementary Table~S8.
}

\noindent
\textbf{{Friedman Test:}}
{
The Friedman test further validates the significance of the observed performance differences. For the twelve datasets and ten methods, the test statistics are $\chi^2_F = 65.9636$ and $F_F = 17.2612$. The critical value of the $F$-distribution with $(9,99)$ degrees of freedom is approximately $1.9758$ at the 5\% significance level. Since $17.2612>1.9758$, the null hypothesis is rejected.
}

\noindent
\textbf{{Win--Tie--Loss Analysis:}}
{
The pairwise outcomes in Supplementary Table~S7 show that $\mathbf{CoreX}$-edRVFL wins on all twelve datasets against BLS, H-ELM, dRVFL, edRVFL, edEGERVFL, and edRVFL-FIS-R. It records $11$ wins and $1$ loss against Fuzzy BLS, $10$ wins and $2$ losses against edRVFL-FIS-K, and $9$ wins, $2$ ties, and $1$ loss against edRVFL-FIS-C. These results are consistent with its leading average accuracy and rank.
}

\subsubsection{Experimental Results, Discussions, and Statistical Analysis on C-2 Category UCI Datasets}

{
The proposed $\mathbf{CoreX}$-edRVFL model is evaluated against baseline models on eight C-2 category datasets from the UCI repository. As reported in Table~\ref{tab:deepc2}, $\mathbf{CoreX}$-edRVFL achieves the highest average accuracy of $80.22\%$, outperforming the strongest baseline, edRVFL-FIS-C ($79.33\%$), by $0.89$ percentage points. Among the baselines, the fuzzy clustering-based RVFL variants are the most competitive, with edRVFL-FIS-C, edRVFL-FIS-K, and edRVFL-FIS-R recording average accuracies of $79.33\%$, $78.99\%$, and $78.89\%$, and average ranks of $2.69$, $4.00$, and $4.63$, respectively. Nevertheless, $\mathbf{CoreX}$-edRVFL secures the best overall average rank of $1.38$. Other ensemble models such as edRVFL ($78.67\%$, rank $5.50$) and edEGERVFL ($78.67\%$, rank $5.81$) exhibit competitive performance, whereas BLS ($78.22\%$, rank $8.19$), Fuzzy BLS ($78.17\%$, rank $7.75$), H-ELM ($78.11\%$, rank $7.94$), and dRVFL ($78.30\%$, rank $7.13$) obtain comparatively higher average ranks.
} {
These results confirm that $\mathbf{CoreX}$-edRVFL achieves the best overall performance in terms of both average accuracy and average rank. It obtains the highest classification accuracy on seven of the eight C-2 datasets, with the only exception being the {car} dataset, where edRVFL-FIS-C achieves the best accuracy.
}

\noindent
\textbf{{Statistical Rank:}}
{
The average ranking results further support these findings. $\mathbf{CoreX}$-edRVFL attains the lowest (best) average rank of $1.38$, clearly outperforming all baseline methods. The second-best model, edRVFL-FIS-C, achieves an average rank of $2.69$, followed by edRVFL-FIS-K and edRVFL-FIS-R with average ranks of $4.00$ and $4.63$, respectively. In comparison, BLS and H-ELM obtain average ranks of $8.19$ and $7.94$, respectively.
}

\noindent
\textbf{{Friedman Test:}}
{
The Friedman test confirms that the observed performance differences are statistically significant. The test results are $\chi^2_F = 42.6818$ and $F_F = 10.1907$. The critical value of the $F$-distribution with $(9,63)$ degrees of freedom is approximately $2.0322$ at the $5\%$ significance level. Since $10.1907 > 2.0322$, the null hypothesis is rejected, confirming statistically significant differences among the compared models.
}

\noindent
\textbf{{Win--Tie--Loss Analysis:}}
{
Pairwise win--tie--loss results, reported in Supplementary Table~S13, further corroborate these findings. $\mathbf{CoreX}$-edRVFL wins on all eight datasets against BLS, H-ELM, dRVFL, Fuzzy BLS, edEGERVFL, and edRVFL-FIS-K. Against edRVFL, edRVFL-FIS-R, and edRVFL-FIS-C, $\mathbf{CoreX}$-edRVFL achieves seven wins and only one loss in each pairwise comparison. Overall, the proposed $\mathbf{CoreX}$-edRVFL attains the highest average accuracy, the best average rank, and consistent pairwise superiority across the C-2 datasets. The extended large-scale comparison and component-wise ablation are presented in Supplementary Sections~S10.1 and~S10.2.}

\section{Conclusion and Future Work}
\label{Sec:Conclusion}

{
$\mathbf{CoreX}$-RVFL combines three modules for shallow RVFL
classification. The stabilization module centers hidden features using
trimmed means estimated from training activations. The balancing module
screens correlated inputs in the direct link, and the graph structuring
module uses relationships among features to regularize the output
weights. $\mathbf{CoreX}$-edRVFL extends these modules to a deep
ensemble, with closed-form output-weight estimation at each layer
and majority voting across layer predictions.

On 39 multiclass and 34 binary UCI datasets, $\mathbf{CoreX}$-RVFL
achieves mean accuracies of 80.10\% and 85.31\%, respectively. These
results exceed those of NF-RVFL-C, the strongest baseline in both
groups, by 5.10 and 3.37 percentage points. Across six datasets and
five Gaussian-noise levels, $\mathbf{CoreX}$-RVFL improves mean
accuracy over standard RVFL by 4.23 percentage points. On the C-1
and C-2 benchmarks, $\mathbf{CoreX}$-edRVFL achieves mean accuracies
of 84.28\% and 80.22\%, exceeding the strongest baseline,
edRVFL-FIS-C, by 1.05 and 0.89 percentage points, respectively.
The Supplementary Material reports the additional 23-dataset deep
benchmark and the experiments under feature missingness and label
noise.
\par}

{Several promising directions emerge from this paper. {First, exploring
alternative correlation measures, such as Spearman’s rank correlation,
Kendall’s tau, or mutual information, may provide richer criteria for
feature selection and balancing.} Second, extending the $\mathbf{CoreX}$
framework to other randomized neural architectures could broaden its
applicability. Third, optimizing scalability for large-scale datasets
through approximate solvers, randomized sketching, or distributed
implementations would enhance practicality in real-world big-data
scenarios.}

\section*{Acknowledgment}
The Council of Scientific and Industrial Research (CSIR), New Delhi, provided a fellowship for M. Sajid's research under the grant 09/1022(13847)/2022-EMR-I.
\bibliography{ref.bib}
\bibliographystyle{unsrtnat} 
\end{document}


\begin{frontmatter}

\title{\texorpdfstring{Supplementary Material for the Paper ``$\mathbf{CoreX}$-RdNN: A Unified Framework for Stable, Balanced, and Structured Shallow \& Deep Ensemble Randomized Learning''}{Supplementary Material for CoreX-RdNN: A Unified Framework for Stable, Balanced, and Structured Shallow and Deep Ensemble Randomized Learning}}

\author[inst1]{A. Rahaman}
\ead{phd2401141001@iiti.ac.in}
\author[inst1]{M. Sajid}
\ead{phd2101241003@iiti.ac.in}
\author[inst1]{M. Tanveer\corref{Correspondingauthor}}
\ead{mtanveer@iiti.ac.in}

\affiliation[inst1]{organization={Department of Mathematics, Indian Institute of Technology Indore},
            addressline={Simrol}, 
            city={Indore},
            postcode={453552}, 
            state={Madhya Pradesh},
            country={India}}
            \cortext[Correspondingauthor]{Corresponding author}
\end{frontmatter}

\makeatletter
\renewcommand*\l@section{\@dottedtocline{1}{0em}{3.2em}}
\renewcommand*\l@subsection{\@dottedtocline{2}{1.5em}{4em}}
\renewcommand*\l@subsubsection{\@dottedtocline{3}{3.8em}{5.2em}}
\makeatother

\noindent
The supplementary material is organized to mirror the main manuscript. Supplementary Section~\ref{sec:supp_theory} presents the theoretical and methodological details, Section~\ref{sec:experimental_protocol} specifies the experimental protocols, Sections~\ref{sec:shallow_supp_results} and~\ref{sec:deep_supp_results} report the detailed shallow and deep results, Sections~\ref{sec:sensitivity_analysis}--\ref{sec:complexity_comparison} provide diagnostic and complexity analyses, and Section~\ref{sec:additional_analyses} collects the additional experiments requested during review.


\section{Methodological and Theoretical Details}
\label{sec:supp_theory}
This section collects the methodological details used by the main manuscript: the graph-regularization foundations, the justification of the trimming range, and the complete workflow of the proposed framework.

\subsection{Graph-Regularization Foundations}
\label{sec:graph_foundations}
Here, we give some essential lemmas and theorems along with their proofs, which will serve as fundamental building blocks in deriving the optimization problem for the proposed $\mathbf{CoreX}$-RVFL-G model.
\begin{lemma}
\label{lemma:1}
Let $\beta \in \mathbb{R}^{n \times m}$ and $D \in \mathbb{R}^{n \times n}$ be two matrices, where $D$ is a degree matrix of an undirected graph. Then, $
{Tr}(\beta^T D \beta) = \sum_{i=1}^n d_i \beta_i^T \beta_i$ ,where {\(\beta_k \in \mathbb{R}^m\) is the transpose
of the \(k^{th}\) row of \(\beta\)}, and \(d_k\) is the $k^{th}$ diagonal entry of \(D\). Here, \({Tr}(\cdot)\) denotes the trace of a matrix.
\end{lemma}
\textbf{Proof:}
Given,
$
\beta \in \mathbb{R}^{n \times m}, \quad D \in \mathbb{R}^{n \times n}
$.

Consider
\[
\begin{aligned}
\beta^T D \beta& =
\begin{bmatrix}
\beta_{11} & \beta_{21} & \cdots & \beta_{n1} \\
\beta_{12} & \beta_{22} & \cdots & \beta_{n2} \\
\vdots & \vdots & \ddots & \vdots \\
\beta_{1m} & \beta_{2m} & \cdots & \beta_{nm}
\end{bmatrix}
\begin{bmatrix}
d_1 & 0 & \cdots & 0 \\
0 & d_2 & \cdots & 0 \\
\vdots & \vdots & \ddots & \vdots \\
0 & 0 & \cdots & d_n
\end{bmatrix}\\&\quad
\begin{bmatrix}
\beta_{11} & \beta_{12} & \cdots & \beta_{1m} \\
\beta_{21} & \beta_{22} & \cdots & \beta_{2m} \\
\vdots & \vdots & \ddots & \vdots \\
\beta_{n1} & \beta_{n2} & \cdots & \beta_{nm}
\end{bmatrix}.
\end{aligned}
\]


So 
\[
\begin{aligned}
{Tr}(\beta^T D \beta) &=
d_1 \beta_{11}^2 + d_2 \beta_{21}^2 + \cdots + d_n \beta_{n1}^2 \\
&\quad + d_1 \beta_{12}^2 + d_2 \beta_{22}^2 + \cdots + d_n \beta_{n2}^2 \\
&\quad + \cdots + d_1 \beta_{1m}^2 + d_2 \beta_{2m}^2 + \cdots + d_n \beta_{nm}^2
\end{aligned}
\]
\[
\begin{aligned}
\implies {Tr}(\beta^T D \beta) = \sum_{p=1}^m \sum_{i=1}^n d_i \beta_{ip}^2
\end{aligned}
\]


\[
\begin{aligned}
\implies {Tr}(\beta^T D \beta)
= \sum_{i=1}^n d_i \sum_{p=1}^m \beta_{ip}^2
\end{aligned}
\]
\[
\begin{aligned}
\implies {Tr}(\beta^T D \beta)
= {\sum_{i=1}^n d_i \|\beta_i\|^2}
\end{aligned}
\]
\[
\begin{aligned}
\implies {Tr}(\beta^T D \beta)
= \sum_{i=1}^n d_i \beta_i^T \beta_i.
\end{aligned}
\]
\begin{lemma}
\label{lemma:2}
Let $\beta \in \mathbb{R}^{n \times m}$ and $Q \in \mathbb{R}^{n \times n}$ be matrices, such that $Q$ is the adjacency matrix of an undirected graph which is also symmetric. Then, $ {Tr}(\beta^\top Q \beta) = \sum_{i,j=1}^n q_{ij} \, (\beta_i^\top \beta_j)$, where {\(\beta_k \in \mathbb{R}^m\) is the transpose
of the \(k^{th}\) row of \(\beta\)}, and $q_{ij}$ denotes the $(i,j)^{th}$ entry of $Q$, for $1 \leq i, j, k \leq n$.
\end{lemma}


\textbf{Proof:}
Given,
$
\beta \in \mathbb{R}^{n \times m}, \quad Q \in \mathbb{R}^{n \times n}
$.

Let
\[\begin{aligned}
\beta =
\begin{bmatrix}
\beta_{11} & \beta_{12} & \cdots & \beta_{1m} \\
\beta_{21} & \beta_{22} & \cdots & \beta_{2m} \\
\vdots & \vdots & \ddots & \vdots \\
\beta_{n1} & \beta_{n2} & \cdots & \beta_{nm}
\end{bmatrix} \text{, and}
\quad Q =
\begin{bmatrix}
q_{11} & q_{12} & \cdots & q_{1n} \\
q_{21} & q_{22} & \cdots & q_{2n} \\
\vdots & \vdots & \ddots & \vdots \\
q_{n1} & q_{n2} & \cdots & q_{nn}
\end{bmatrix}.
\end{aligned}
\]
Now
\[\begin{aligned}
\beta^T Q \beta&=
\begin{bmatrix}
\beta_{11} & \beta_{21} & \cdots & \beta_{n1} \\
\beta_{12} & \beta_{22} & \cdots & \beta_{n2} \\
\vdots & \vdots & \ddots & \vdots \\
\beta_{1m} & \beta_{2m} & \cdots & \beta_{nm}
\end{bmatrix}
\begin{bmatrix}
q_{11} & q_{12} & \cdots & q_{1n} \\
q_{21} & q_{22} & \cdots & q_{2n} \\
\vdots & \vdots & \ddots & \vdots \\
q_{n1} & q_{n2} & \cdots & q_{nn}
\end{bmatrix}\\&\quad
\begin{bmatrix}
\beta_{11} & \beta_{12} & \cdots & \beta_{1m} \\
\beta_{21} & \beta_{22} & \cdots & \beta_{2m} \\
\vdots & \vdots & \ddots & \vdots \\
\beta_{n1} & \beta_{n2} & \cdots & \beta_{nm}
\end{bmatrix}
\end{aligned}
\]
\[
\begin{aligned}
\implies
{Tr}(\beta^T Q \beta)&=
\sum_{j=1}^n q_{j1} \beta_{j1} \beta_{11} + \sum_{j=1}^n q_{j2} \beta_{j1} \beta_{21} + \cdots\\&
+ \sum_{j=1}^n q_{jn} \beta_{j1} \beta_{n1}+\cdots + \sum_{j=1}^n q_{j1} \beta_{jm} \beta_{1m} \\& +  \sum_{j=1}^n q_{j2} \beta_{jm} \beta_{2m}  +\cdots+\sum_{j=1}^n q_{jn} \beta_{jm} \beta_{nm}
\end{aligned}
\]
\[\begin{aligned}
\implies
{Tr}(\beta^T Q \beta) = \sum_{p=1}^m \sum_{j=1}^n \sum_{i=1}^n q_{ji} \beta_{jp} \beta_{ip}  =
\sum_{i=1}^n \sum_{j=1}^n q_{ij} (\beta_j^T \beta_i).   
\end{aligned}\]
Thus 
\[\begin{aligned}
{Tr}(\beta^T Q \beta) =
\sum_{i,j=1}^n q_{ij} (\beta_i^T \beta_j).  
\end{aligned}\]
\begin{theorem}
\label{th:laplacian_psd}
Let \( L \) is a Laplacian matrix of \( n \times n \) of a graph \( G \) such that, 
$L = D - Q$, \( D \) is a degree matrix and \( Q \) is an adjacency matrix of an undirected graph respectively. Then \( L \) is positive semidefinite.
\end{theorem}
 \textbf{Proof:}
Let \( x = \begin{bmatrix} x_1 & x_2 & \dots & x_n \end{bmatrix}^t \in \mathbb{R}^n \) be any column vector.\\
Then
$
x^T L x = x^T (D - A) x
= x^T D x - x^T A x
$.\\
Consider 
\[ \begin{aligned}
\scalebox{.9}{$
D =
\begin{bmatrix}
d_1 & 0 & 0 & \dots & 0 \\
0 & d_2 & 0 & \dots & 0 \\
0 & 0 & d_3 & \dots & 0 \\
\vdots & \vdots & \vdots & \ddots & \vdots \\
0 & 0 & 0 & \dots & d_n
\end{bmatrix}
\text{, and }
Q =
\begin{bmatrix}
q_{11} & q_{12} & \dots & q_{1n} \\
q_{21} & q_{22} & \dots & q_{2n} \\
\vdots & \vdots & \ddots & \vdots \\
q_{n1} & q_{n2} & \dots & q_{nn}
\end{bmatrix}
$}
\text{.}\end{aligned}\]
Now
\[
\begin{aligned}
x^T D x =
\begin{bmatrix} x_1 & x_2 & \dots & x_n \end{bmatrix}
\begin{bmatrix}
d_1 & 0 & 0 & \dots & 0 \\
0 & d_2 & 0 & \dots & 0 \\
0 & 0 & d_3 & \dots & 0 \\
\vdots & \vdots & \vdots & \ddots & \vdots \\
0 & 0 & 0 & \dots & d_n
\end{bmatrix}
\begin{bmatrix} x_1 \\ x_2 \\ \vdots \\ x_n \end{bmatrix}
\end{aligned}
\]

\[
\begin{aligned}
=
\begin{bmatrix}
x_1 d_1 & 0 & \dots & 0 \\
0 & x_2 d_2 & \dots & 0 \\
0 & 0 & \dots & x_n d_n
\end{bmatrix}
\begin{bmatrix} x_1 \\ x_2 \\ \vdots \\ x_n \end{bmatrix} =  \sum_{i=1}^{n} d_i x_i^2 \text{.}
\end{aligned}
\]
And
\[
\begin{aligned}
x^T Q x =
\begin{bmatrix} x_1 & x_2 & \dots & x_n \end{bmatrix}
\begin{bmatrix}
q_{11} & q_{12} & \dots & q_{1n} \\
q_{21} & q_{22} & \dots & q_{2n} \\
\vdots & \vdots & \ddots & \vdots \\
q_{n1} & q_{n2} & \dots & q_{nn}
\end{bmatrix}
\begin{bmatrix} x_1 \\ x_2 \\ \vdots \\ x_n \end{bmatrix}  
\end{aligned}
\]
\[
\begin{aligned}
=
\begin{bmatrix}
\sum\limits_{i=1}^{n} x_i q_{i1}, \sum\limits_{i=1}^{n} x_i q_{i2}, \dots, \sum\limits_{i=1}^{n} x_i q_{in}
\end{bmatrix}
\begin{bmatrix} x_1 \\ x_2 \\ \vdots \\ x_n \end{bmatrix} 
\end{aligned}
\]
\[
\begin{aligned}
 = \sum\limits_{j=1}^{n} \sum\limits_{i=1}^{n} x_i q_{ij} x_j.
\end{aligned}
\]
Further, using the basic properties of degree matrix and adjacency matrix of an undirected graph we can write:  
\[\begin{aligned} 
d_i = \sum\limits_{j=1}^{n} q_{ij} 
\end{aligned}\]
\[\begin{aligned}
\implies
\sum\limits_{i=1}^{n} d_i x_i^2 = \sum\limits_{i=1}^{n} \sum\limits_{j=1}^{n} q_{ij} x_i^2 \text{,}\end{aligned}\]
\text{where} $d_i$ \text{ represents the $i^{th}$ diagonal element of $D$.}
\\So, we can write:
\[2
\sum\limits_{i=1}^{n} \sum\limits_{j=1}^{n} d_i x_i^2 = \sum\limits_{i=1}^{n} \sum\limits_{j=1}^{n} (q_{ij} x_i^2 + q_{ij} x_j^2) 
= \sum\limits_{i=1}^{n} \sum\limits_{j=1}^{n} q_{ij} (x_i^2 + x_j^2)
\text{.}\]
Therefore,
\[\begin{aligned}
x^T L x = \frac{1}{2} \sum\limits_{j=1}^{n} \sum\limits_{j=1}^{n} q_{ij} (x_i^2 + x_j^2) -  \sum\limits_{i=1}^{n} \sum\limits_{j=1}^{n} q_{ij} x_i x_j\end{aligned}
\]
\[\begin{aligned}
= \frac{1}{2} \sum\limits_{i=1}^{n} \sum\limits_{j=1}^{n} q_{ij} (x_i - x_j)^2
\geq 0, \quad \text{as} \quad q_{ij} \geq 0
\text{.}\end{aligned}\]
Thus, \( L \) is positive semi-definite.

\subsection{Justification of the Trimming Range}
\label{sec:alpha_justification}

{
For each hidden feature $j\in\{1,\ldots,e\}$, let
$h_j=E_1[:,j]\in\mathbb{R}^{M}$ denote the $j$th column of the hidden-layer
feature matrix $E_1$, and let
$h_j^{\mathrm{sorted}}=\operatorname{sort}(h_j)$ denote its entries arranged
in ascending order. For a trimming ratio $\alpha$, the number of observations
removed from each tail for estimating the feature-wise center is defined as
}
\begin{equation}
{
k=\lfloor \alpha M\rfloor,
}
\end{equation}
{
where $\lfloor\cdot\rfloor$ denotes the greatest integer (floor) function.
The corresponding trimmed mean is computed as
}
\begin{equation}
{
\mu_j^{(\alpha)}
=
\frac{1}{M-2k}
\sum_{i=k+1}^{M-k}
h_j^{\mathrm{sorted}}[i].
}
\label{eq:trimmed_mean_supp}
\end{equation}

{
Importantly, the trimming operation is used only to obtain a robust estimate
of the center $\mu_j^{(\alpha)}$; the original hidden activations are not
discarded. After estimating the center, all $M$ hidden activations are retained
and recentered as
}
\begin{equation}
{
E_{\mathrm{trimmed}}[:,j]
=
E_1[:,j]-\mu_j^{(\alpha)}\mathbf{1}_{M},
}
\label{eq:trim_center}
\end{equation}
{
where $\mathbf{1}_{M}$ is an $M$-dimensional vector of ones. The enhanced
feature matrix is then constructed as
$E_S=[A\mid E_{\mathrm{trimmed}}]$.
}

\subsubsection{\texorpdfstring{Why $\alpha$ is restricted to $[0,0.45]$}{Why alpha is restricted to [0, 0.45]}}

{
For a two-sided trimmed mean to be well defined, at least one observation
must remain after trimming both tails. Therefore,
}
\begin{equation}
{
M-2\lfloor\alpha M\rfloor>0,
}
\end{equation}
{
which requires $\alpha<0.5$. Rather than allowing $\alpha$ to approach this
limiting value, we use the more conservative upper bound $\alpha=0.45$.
For any $\alpha\leq0.45$,
}
\begin{equation}
{
\begin{aligned}
M-2k
&=M-2\lfloor\alpha M\rfloor\\
&\geq M-2\alpha M\\
&\geq 0.1M.
\end{aligned}
}
\label{eq:alpha_bound}
\end{equation}

{
Thus, even at the maximum trimming ratio, at least $10\%$ of the observations
remain available for estimating the feature-wise center. This keeps the
procedure safely away from the limiting case $\alpha=0.5$, where almost all
observations could be removed from the center estimation. The range
$\alpha\in[0,0.45]$ consequently covers settings from no trimming
($\alpha=0$) to strong trimming ($\alpha=0.45$), while always retaining a
non-vanishing central subset. The value of $\alpha$ is selected during model
selection so that the appropriate degree of trimming can adapt to the
characteristics of each dataset.
}

\subsubsection{Preservation of the Hidden-Feature Structure}

{
The proposed operation performs only a feature-wise translation after the
trimmed mean has been estimated. Consequently, it does not modify the
relative differences between samples within a hidden feature. For any two
samples $p$ and $q$ and any hidden feature $j$,
}
\begin{align}
E_{\mathrm{trimmed}}[p,j]
-
E_{\mathrm{trimmed}}[q,j]
&=
\left(E_1[p,j]-\mu_j^{(\alpha)}\right)
-
\left(E_1[q,j]-\mu_j^{(\alpha)}\right)
\nonumber\\
&=
E_1[p,j]-E_1[q,j].
\label{eq:pairwise_preservation}
\end{align}

{
Hence, the pairwise differences between samples are preserved exactly.
Because the same constant is subtracted from every observation of a given
hidden feature, the ordering of its samples is also unchanged. Furthermore,
translation by a constant does not alter variance; therefore,
}
\begin{equation}
{
\operatorname{Var}\!\left(E_{\mathrm{trimmed}}[:,j]\right)
=
\operatorname{Var}\!\left(E_1[:,j]\right).
}
\label{eq:variance_preservation}
\end{equation}

{
These properties clarify the role of the stabilization module. The method
does not improve robustness by deleting hidden activations or compressing
their sample-wise variation. Instead, it estimates the feature-wise center
from the less tail-sensitive central portion of the hidden activations and
uses this estimate to recenter the complete hidden feature. Thus, the
within-feature relative structure is preserved exactly, while the location
estimate becomes less influenced by extreme activation values. We therefore
limit our theoretical claim to the validity of the trimming range, robust
location estimation, and preservation of the within-feature relative
structure. The resulting improvements in predictive performance and
empirical stability are assessed experimentally rather than asserted as a
universal guarantee for every possible data distribution.
}



\section{Experimental Protocol}\label{sec:experimental_protocol}
This section provides a comprehensive overview of the experimental setup, datasets, and benchmark models used for comparison.

\subsection{Shallow \textbf{CoreX}-RVFL Protocol}
\label{sec:shallow_protocol}

\noindent
\textbf{Computing Environment and Parameters:} 
{The experimental procedures are conducted on a computing system configured with Python 3.12. The system is powered by an Intel(R) Xeon(R) Platinum 8260 CPU operating at 2.30 GHz, featuring 24 cores and 48 logical processors, with 256 GB RAM, running on a Windows 10 platform. A 5-fold cross-validation strategy is adopted, where each fold uses 80\% of the data for training and 20\% for testing. The dataset is partitioned into five equal-sized blocks, with each block used once as the test set while the remaining blocks form the training set. No fixed random seed is used to better evaluate model robustness \cite{10416391}. The final testing accuracy for a given hyperparameter configuration is determined as the average testing accuracy across the five folds.} The proposed models, along with baseline models, are evaluated using a broad range of hyperparameter values, following the methodology outlined in \cite{10416391}. The activation function was also fine-tuned during the experiments. The evaluation utilizes six activation functions: sigmoid, sine, triangular basis function (Tribas), radial basis function (Radbas), hyperbolic tangent sigmoid (Tansig), and rectified linear unit (ReLU). Also the regularization parameter ($C$) is selected from the set $\{10^{-5}, 10^{-4}, \dots, 10^4, 10^5\}$, while the number of hidden layer nodes ($e$) is chosen from the set $\{3, 23, 43, \dots, 203\}$. For the $\mathbf{CoreX}$-RVFL-S model, the  $\alpha$ parameter is selected from the set $\{0, 0.05, 0.10, \dots, 0.45\}$. The threshold ($thd$) in the $\mathbf{CoreX}$-RVFL-B model is chosen from within the set $\{-1, -0.8, -0.6, \dots, 1\}$. In the $\mathbf{CoreX}$-RVFL-G model, $\tau$ is fixed at 0.5, while $\lambda$ is selected from the set $\{10^{-5}, 10^{-4}, \dots, 10^4, 10^5\}$. 
To reduce computational complexity, the search space of hyperparameters for the $\mathbf{CoreX}$-RVFL model we take $\alpha$ parameter from the set $\{0, 0.1, 0.2, 0.3, 0.4, 0.45\}$, while the threshold ($thd$) is chosen from the set $\{-1, -0.5, 0, 0.5, 1\}$ and, $\lambda$ is fine-tuned from the set $\{10^{-2}, 10^{-1}, 10^{0}, 10^{1}, 10^{2}\}$.

\noindent
\textbf{Compared models:} To evaluate the proposed models' performance, we comprehensively compare them against a diverse range of well-established RdNN-based architectures. The considered models are as follows.

\begin{enumerate}
    \item RVFL: The standard RVFL model \cite{pao1994learning}.
    \item RVFLwoDL: RVFL without direct link (also known as Extreme Learning Machine (ELM)) \cite{HUANG2006489}.
    \item NF-RVFL-R: Neuro-Fuzzy Random Vector Functional Link Neural Network with R-means clustering \cite{10416391}.
    \item NF-RVFL-K: Neuro-Fuzzy Random Vector Functional Link Neural Network with K-means clustering \cite{10416391}.
    \item NF-RVFL-C: Neuro-Fuzzy Random Vector Functional Link Neural Network with C-means clustering \cite{10416391}.
    \item MCVELM: Minimum class variance-based ELM \cite{iosifidis2013minimum}.
    \item Total-Var-RVFL: Total variance minimization-based RVFL \cite{10.1007/978-3-030-63823-8_48}.
     \item  IFRVFL: Intuitionistic fuzzy RVFL \cite{9715258}.
    \item GEELM-LFDA: Graph-embedded ELM with local Fisher discriminant analysis (LFDA) \cite{iosifidis2015graph}.
    \item GEELM-LDA: Graph-embedded ELM with linear discriminant analysis (LDA) \cite{iosifidis2015graph}.
    
    \item $\mathbf{CoreX}$-RVFL-S: The proposed stabilization module.
    \item $\mathbf{CoreX}$-RVFL-B: The proposed balancing module.
    
    \item $\mathbf{CoreX}$-RVFL-G: The proposed graph structuring module.
    
    \item $\mathbf{CoreX}$-RVFL: The proposed unified module which combines modules of $\mathbf{CoreX}$-RVFL-S, $\mathbf{CoreX}$-RVFL-B, and $\mathbf{CoreX}$-RVFL-G.
\end{enumerate}

\noindent
\textbf{Datasets:} To evaluate the performance of the proposed $\mathbf{CoreX}$-RVFL-S, $\mathbf{CoreX}$-RVFL-B, $\mathbf{CoreX}$-RVFL-G, and $\mathbf{CoreX}$-RVFL models, we conduct experiments using 73 publicly available datasets from the UCI repository \cite{dua2017uci}. These datasets span multiple domains and vary significantly in size and complexity. For systematic evaluation, datasets are divided into two categories: multiclass dataset (MD) and binary dataset (BD). Both categories consist of small and large size datasets. Among the 73 datasets, 41 are classified as small-size datasets, with sample sizes ranging from 100 to 1,000, while the remaining 32 are large-size datasets, containing between 1,001 and 100,000 instances, and this categorization facilitates a structured analysis of the model’s effectiveness across diverse data distributions and problem scales.

\subsection{\textbf{CoreX}-edRVFL and Deep-Baseline Protocol}
\label{sec:deep_protocol}

For all experiments, hyperparameters are optimized through Bayesian optimization \cite{10552388}, with a maximum of 100 iterations. The UCI \cite{Dua:2017} datasets used in this study come with predefined 4-fold partitions for training, validation, and testing. The training and validation folds are used during hyperparameter tuning, while the test fold is reserved for final evaluation. 


\subsubsection{Dataset Groups}
To facilitate a structured analysis, the datasets are grouped according to their sample size:  
\begin{itemize}
    \item {C-1:} Datasets with 100–1000 samples.  
    \item {C-2:} Datasets with 1000–10,000 samples.  
\end{itemize}  
This categorization allows us to assess model performance across both small- and medium-scale problems. Comprehensive statistics for each dataset are provided in Table~\ref{tab:c1_category_dataset_details} and Table~\ref{tab:c2_category_dataset_details}.

\subsubsection{Compared Models}

To rigorously assess the effectiveness of the proposed framework, we compare the $\mathbf{CoreX}$-edRVFL model with a comprehensive set of baseline and state-of-the-art (SOTA) models. The following models are included in the comparison:

\begin{enumerate}
    \item \textbf{BLS:} Broad Learning System \cite{7987745}.
    \item \textbf{H-ELM:} Hierarchical Extreme Learning Machine \cite{7103337}.
    \item \textbf{dRVFL:} Deep Random Vector Functional Link model \cite{shi2021random}.
    \item \textbf{edRVFL:} Ensemble Deep RVFL model \cite{shi2021random}.
    \item \textbf{Fuzzy BLS:} Neuro-fuzzy-based BLS model \cite{8432091}.
    \item \textbf{edEGERVFL:} Ensemble Deep Extended Graph-Embedded RVFL \cite{9893913}.
    \item \textbf{edRVFL-FIS-R:} Ensemble Deep RVFL with FIS using R-means clustering \cite{10552388}.
    \item \textbf{edRVFL-FIS-K:} Ensemble Deep RVFL with FIS using K-means clustering \cite{10552388}.
    \item \textbf{edRVFL-FIS-C:} Ensemble Deep RVFL with FIS using fuzzy C-means clustering \cite{10552388}.
    \item \textbf{$\mathbf{CoreX}$-edRVFL:} The proposed CoreX extended ensemble deep RVFL model.
\end{enumerate}

Together, these models cover a broad spectrum of learning paradigms, providing a solid basis for evaluating the effectiveness and strengths of the proposed method.

\subsubsection{Proposed Hyperparameter Selection:}  
All hyperparameters are tuned using Bayesian optimization. The regularization parameter $\rho$ for each model is selected from the interval $(2^{-12}, 2^{6})$. Two activation functions, ReLU and Sigmoid, are considered for all models. For RVFL and ELM-based models (both shallow and deep), the number of hidden nodes $e$ is tuned within the range $128 : 1 : 4096$. Following~\cite{9893913}, the graph regularization parameter for edEGERVFL is set equal to $\rho$. The depth of the models is also tuned: for dRVFL, edRVFL, edEGERVFL, edRVFL-FIS, and the proposed $\mathbf{CoreX}$-edRVFL, the number of hidden layers is varied between $1 : 1 : 10$, whereas for H-ELM the search space is restricted to $1 : 1 : 3$ layers.  

Following \cite{shi2021random}, we adopt a two-stage tuning strategy for dRVFL, edRVFL, edEGERVFL, edRVFL-FIS, and $\mathbf{CoreX}$-edRVFL. Further, we adopt the Kaiming \cite{he2015delving} and Xavier \cite{glorot2010understanding} weight initialization technique. In the first stage, the optimal values for the regularization parameter ($\rho^*$), number of hidden nodes ($e^*$), and number of hidden layers ($l^*$) are identified. In the second stage, a fine-grained search is conducted in the neighborhood of these values:  

 $\rho$ is tuned within $(\rho^*/2, 2\rho^*)$,   
 $e$ is tuned within $e^* - 50 : 1 : e^* + 50$,   
 $l$ is tuned within $l^* - 1 : 1 : l^* + 1$ if $1 < l^* < 10$,  within $9 : 1 : 10$ if $l^* = 10$, and within $1 : 1 : 2$ if $l^* = 1$.

For BLS, the number of feature groups is tuned within $N_{2} = 1 : 1 : 21$, and the number of feature nodes per group within $N_{1} = 128 : 1 : 200$. For Fuzzy BLS, the number of fuzzy groups is varied as $N_{fg} = 1 : 2 : 21$, with fuzzy nodes per group selected from $N_{fn} = 128 : 1 : 200$. The number of enhancement nodes is set in the range $N_{3} = 600 : 1 : 701$ for both BLS and Fuzzy BLS \cite{10552388}.  

For the proposed $\mathbf{CoreX}$-edRVFL model, in addition to the above parameters, three model-specific hyperparameters are tuned. The parameter $\alpha$ is selected from the set $\{0, 0.1, 0.2, 0.3, 0.4, 0.45\}$, the threshold $t$ from $\{-1, -0.5, 0, 0.5, 1\}$, and $\lambda$ from $\{10^{-2}, 10^{-1}, 10^{0}, 10^{1}, 10^{2}\}$. These parameters are optimized in both stages of the two-stage tuning process.

\subsubsection{Experimental Setup for Representative Deep Tabular Models}
\label{sec:deep_tabular_setup}

{To further evaluate the scalability and computational efficiency of the
proposed $\mathbf{CoreX}$-edRVFL, we additionally compare it with four
representative deep-learning models for tabular data: FT-Transformer,
RealMLP, TabM, and TabNet. To ensure a fair comparison, all models are
evaluated under the same data-partitioning, preprocessing, model-selection,
and evaluation protocol used for the deep and ensemble-deep randomized
models.}

{Specifically, the predefined training, validation, and test partitions
are kept identical for all competing methods. Feature normalization is
performed using statistics estimated exclusively from the training
partition; the same transformation is then applied to the validation
and test partitions. The validation partition is used only for
hyperparameter selection and early stopping, whereas the test partition
is accessed only once after the final hyperparameters have been selected.
Thus, no information from the test set is used during model selection.}

{For consistency with the randomized deep-model experiments, the
hyperparameters of each representative deep tabular model are optimized
independently using Bayesian optimization with a maximum of $100$
trials. Validation accuracy is used as the common optimization
criterion. Consequently, each competing model receives the same
hyperparameter-search budget, while its model-specific search space is
chosen according to the corresponding architecture. For iterative
deep-learning models, training is performed for a maximum of $60$
epochs with an early-stopping patience of $8$ epochs. The configuration
achieving the highest validation accuracy is subsequently retrained
using the combined training and validation data and evaluated on the
held-out test set.}

{All experiments are conducted on the same computing platform and use
the same dataset partitions for $\mathbf{CoreX}$-edRVFL and all deep
tabular baselines. This protocol ensures that differences in predictive
performance, learned parameter count, and inference time are attributable
to the learning methods rather than differences in preprocessing,
data partitions, or model-selection budgets.}

\subsubsection{Representative Deep Tabular Models}

{The following representative deep tabular learning approaches are
included in the additional comparison:}

{
\begin{enumerate}

    \item \textbf{FT-Transformer} \cite{gorishniy2021revisiting}:
    A Transformer-based architecture specifically designed for tabular data.

    \item \textbf{RealMLP} \cite{holzmuller2024better}:
    A carefully optimized multilayer perceptron architecture for tabular
    classification and regression.

    \item \textbf{TabM} \cite{gorishniy2025tabm}:
    An efficient parameter-sharing ensemble of MLP-based models for
    tabular learning.

    \item \textbf{TabNet} \cite{arik2021tabnet}:
    An attentive deep tabular architecture that performs sequential
    feature selection through multiple decision steps.

\end{enumerate}
}


\begin{table*}[!t]
\centering
{
\caption{Hyperparameter search spaces for the representative deep tabular
models.}
\label{tab:deep_tabular_hyperparameters}

\small
\renewcommand{\arraystretch}{1.25}
\setlength{\tabcolsep}{5pt}

\begin{tabular}{lll}
\hline

\textbf{Model} &
\textbf{Hyperparameter} &
\textbf{Search Space} \\

\hline

FT-Transformer
& Number of Transformer blocks
& $\{1,2,3,4\}$ \\

& Token dimension
& $\{32,64,128,256\}$ \\

& Number of attention heads
& $\{4,8\}$ \\

& Dropout
& $\{0.0,0.1,0.2,0.3,0.4,0.5\}$ \\

& Learning rate
& $\{10^{-4},10^{-3},10^{-2}\}$ \\

& Weight decay
& $\{10^{-6},10^{-5},10^{-4},10^{-3}\}$ \\

\hline

RealMLP
& Hidden-layer width
& $\{128,256,512\}$ \\

& Number of hidden layers
& $\{2,3,4\}$ \\

& Learning rate
& $\{10^{-4},10^{-3},10^{-2}\}$ \\

& Batch size
& $\{256,512,1024\}$ \\

\hline

TabM
& Number of members
& $\{4,8,16,32\}$ \\

& Block dimension
& $\{64,128,256,512\}$ \\

& Dropout
& $\{0.0,0.1,0.2,0.3,0.4\}$ \\

& Learning rate
& $\{10^{-4},10^{-3},10^{-2}\}$ \\

& Batch size
& $\{256,512,1024\}$ \\

\hline

TabNet
& Decision width
& $\{8,16,32,64\}$ \\

& Attention width
& $\{8,16,32,64\}$ \\

& Number of decision steps
& $\{2,3,4,5\}$ \\


& Sparsity regularization coefficient
& $\{10^{-6},10^{-5},10^{-4},10^{-3}\}$ \\

& Learning rate
& $\{10^{-4},10^{-3},10^{-2}\}$ \\

& Batch size
& $\{256,512,1024\}$ \\

\hline
\end{tabular}
}
\end{table*}

{For $\mathbf{CoreX}$-edRVFL, the hyperparameter search space and
two-stage optimization strategy described in the preceding subsection
are retained unchanged. In particular, $\rho$, $e$, $L$, and the
activation function are optimized together with the $\mathbf{CoreX}$-specific
parameters $\alpha$, $t$, and $\lambda$. Hence, all methods are
independently optimized while preserving their architecture-specific
hyperparameters.}

\subsubsection{Computational Efficiency Evaluation}

{In addition to predictive accuracy, the computational efficiency of the
representative models is assessed in terms of the number of learned
parameters and inference time. Parameter counts correspond to the
individually optimized configuration selected for each model and dataset.
Inference time is measured using the same test partition and computational
platform for all methods. The timing excludes data loading and
hyperparameter optimization and includes only prediction on the complete
test set. The theoretical training-time and space complexities of the
compared methods are further summarized in
Table~\ref{tab:complexity_comparison}.}

Inference time is measured after $3$ warm-up runs and averaged over
$10$ independent prediction runs. The mean inference time is reported
for each model and dataset.

\section{Supplementary Results for Shallow \textbf{CoreX}-RVFL}
\label{sec:shallow_supp_results}

\subsection{MD-Category Hyperparameters and Variability}
\label{sec:md_hyperparameters}


\begin{table*}[htbp]
\centering
\caption{Standard deviation (std. dev.) and best hyperparameters for all the proposed models for the experiments on MD category datasets.}
\label{tab:hyperparams}
\renewcommand{\arraystretch}{1.2}

\resizebox{\textwidth}{!}{%
\begin{tabular}{|l|c|c|c|c|}
\hline

\textbf{Dataset}
& \textbf{$\mathbf{CoreX}$-RVFL-S$^{\dagger}$}
& \textbf{$\mathbf{CoreX}$-RVFL-B$^{\dagger}$}
& \textbf{$\mathbf{CoreX}$-RVFL-G$^{\dagger}$}
& \textbf{$\mathbf{CoreX}$-RVFL$^{\dagger}$}
\\

&
$(C,N,\alpha,\text{actfun},\text{std.dev})$
&
$(C,N,\text{thd},\text{actfun},\text{std.dev})$
&
$(C,N,\lambda,\text{actfun},\text{std.dev})$
&
$(C,N,\alpha,\text{thd},\lambda,\text{actfun},\text{std.dev})$
\\

\hline

abalone
&
($1.00\times10^{5}$, 43, 0.25, 1, $1.82\times10^{0}$)
&
($1.00\times10^{2}$, 63, 0.00, 2, $1.74\times10^{0}$)
&
($1.00\times10^{3}$, 123, $1.00\times10^{-4}$, 1, $1.56\times10^{0}$)
&
($1.00\times10^{-1}$, 123, 0.00, -1.00,
 $1.00\times10^{-1}$, 2, $1.43\times10^{0}$)
\\

audiology\_std
&
($1.00\times10^{-2}$, 183, 0.20, 6, $1.21\times10^{1}$)
&
($1.00\times10^{-2}$, 123, 0.80, 2, $1.23\times10^{1}$)
&
($1.00\times10^{-1}$, 103, $1.00\times10^{-4}$, 4, $1.08\times10^{1}$)
&
($1.00\times10^{-2}$, 203, 0.11, -0.20,
 $1.00\times10^{2}$, 6, $1.28\times10^{1}$)
\\

car
&
($1.00\times10^{4}$, 163, 0.45, 1, $5.05\times10^{0}$)
&
($1.00\times10^{3}$, 163, 1.00, 2, $5.51\times10^{0}$)
&
($1.00\times10^{2}$, 203, $1.00\times10^{-5}$, 6, $3.83\times10^{0}$)
&
($1.00\times10^{2}$, 183, 0.45, 1.00,
 $1.00\times10^{-2}$, 4, $5.86\times10^{0}$)
\\

cardiotocography\_10clases
&
($1.00\times10^{-1}$, 183, 0.45, 6, $4.07\times10^{0}$)
&
($1.00\times10^{0}$, 203, 0.40, 6, $3.69\times10^{0}$)
&
($1.00\times10^{4}$, 163, $1.00\times10^{1}$, 6, $5.02\times10^{0}$)
&
($1.00\times10^{3}$, 203, 0.11, 0.60,
 $1.00\times10^{-1}$, 6, $4.01\times10^{0}$)
\\

cardiotocography\_3clases
&
($1.00\times10^{1}$, 83, 0.40, 6, $6.83\times10^{0}$)
&
($1.00\times10^{4}$, 123, 0.80, 6, $6.32\times10^{0}$)
&
($1.00\times10^{0}$, 183, $1.00\times10^{0}$, 5, $6.56\times10^{0}$)
&
($1.00\times10^{-1}$, 143, 0.11, 0.60,
 $1.00\times10^{0}$, 6, $6.12\times10^{0}$)
\\

contrac
&
($1.00\times10^{-4}$, 163, 0.00, 6, $4.47\times10^{0}$)
&
($1.00\times10^{3}$, 83, -0.40, 6, $9.46\times10^{0}$)
&
($1.00\times10^{1}$, 3, $1.00\times10^{-5}$, 2, $4.36\times10^{0}$)
&
($1.00\times10^{2}$, 43, 0.00, -1.00,
 $1.00\times10^{0}$, 6, $6.03\times10^{0}$)
\\

ecoli
&
($1.00\times10^{1}$, 63, 0.40, 5, $2.97\times10^{1}$)
&
($1.00\times10^{0}$, 123, 1.00, 6, $2.88\times10^{1}$)
&
($1.00\times10^{5}$, 23, $1.00\times10^{-1}$, 4, $2.91\times10^{1}$)
&
($1.00\times10^{0}$, 163, 0.00, -1.00,
 $1.00\times10^{-2}$, 6, $2.59\times10^{1}$)
\\

energy\_y1
&
($1.00\times10^{0}$, 183, 0.45, 2, $4.94\times10^{0}$)
&
($1.00\times10^{0}$, 183, 1.00, 2, $3.62\times10^{0}$)
&
($1.00\times10^{-1}$, 83, $1.00\times10^{-4}$, 6, $4.27\times10^{0}$)
&
($1.00\times10^{3}$, 143, 0.11, -0.20,
 $1.00\times10^{-2}$, 2, $2.03\times10^{0}$)
\\

flags
&
($1.00\times10^{-5}$, 163, 0.45, 1, $8.39\times10^{0}$)
&
($1.00\times10^{-2}$, 123, 0.40, 6, $5.86\times10^{0}$)
&
($1.00\times10^{-2}$, 143, $1.00\times10^{-1}$, 6, $1.02\times10^{1}$)
&
($1.00\times10^{0}$, 183, 0.23, -0.20,
 $1.00\times10^{0}$, 1, $1.01\times10^{1}$)
\\

glass
&
($1.00\times10^{0}$, 163, 0.30, 3, $1.04\times10^{1}$)
&
($1.00\times10^{0}$, 123, 0.80, 4, $1.08\times10^{1}$)
&
($1.00\times10^{3}$, 83, $1.00\times10^{1}$, 3, $1.58\times10^{1}$)
&
($1.00\times10^{0}$, 43, 0.23, 1.00,
 $1.00\times10^{2}$, 2, $1.76\times10^{1}$)
\\

hayes\_roth
&
($1.00\times10^{3}$, 63, 0.25, 1, $7.65\times10^{0}$)
&
($1.00\times10^{1}$, 43, 0.20, 2, $5.23\times10^{0}$)
&
($1.00\times10^{1}$, 63, $1.00\times10^{-4}$, 2, $6.43\times10^{0}$)
&
($1.00\times10^{2}$, 103, 0.00, -1.00,
 $1.00\times10^{-2}$, 2, $7.65\times10^{0}$)
\\

heart\_cleveland
&
($1.00\times10^{1}$, 23, 0.35, 5, $7.02\times10^{0}$)
&
($1.00\times10^{4}$, 3, 1.00, 6, $5.44\times10^{0}$)
&
($1.00\times10^{0}$, 23, $1.00\times10^{-3}$, 1, $6.70\times10^{0}$)
&
($1.00\times10^{3}$, 143, 0.45, -1.00,
 $1.00\times10^{1}$, 5, $3.43\times10^{0}$)
\\

heart\_va
&
($1.00\times10^{-2}$, 203, 0.40, 4, $1.87\times10^{0}$)
&
($1.00\times10^{-2}$, 43, -0.20, 4, $4.85\times10^{0}$)
&
($1.00\times10^{-2}$, 203, $1.00\times10^{0}$, 4, $6.12\times10^{0}$)
&
($1.00\times10^{-2}$, 83, 0.23, -0.60,
 $1.00\times10^{0}$, 3, $5.15\times10^{0}$)
\\

led\_display
&
($1.00\times10^{-3}$, 103, 0.00, 6, $2.11\times10^{0}$)
&
($1.00\times10^{-1}$, 163, 0.80, 1, $2.53\times10^{0}$)
&
($1.00\times10^{-2}$, 43, $1.00\times10^{-2}$, 6, $1.85\times10^{0}$)
&
($1.00\times10^{1}$, 163, 0.00, -0.60,
 $1.00\times10^{2}$, 6, $2.40\times10^{0}$)
\\

letter
&
($1.00\times10^{3}$, 203, 0.05, 1, $1.07\times10^{0}$)
&
($1.00\times10^{3}$, 203, 0.80, 6, $8.49\times10^{-1}$)
&
($1.00\times10^{2}$, 203, $1.00\times10^{-1}$, 1, $1.13\times10^{0}$)
&
($1.00\times10^{2}$, 203, 0.00, 1.00,
 $1.00\times10^{-1}$, 6, $1.04\times10^{0}$)
\\

low\_res\_spect
&
($1.00\times10^{-1}$, 183, 0.25, 1, $1.28\times10^{0}$)
&
($1.00\times10^{-2}$, 103, 1.00, 1, $2.95\times10^{0}$)
&
($1.00\times10^{-1}$, 103, $1.00\times10^{-4}$, 1, $2.57\times10^{0}$)
&
($1.00\times10^{-1}$, 163, 0.45, 1.00,
 $1.00\times10^{1}$, 6, $2.96\times10^{0}$)
\\

molec\_biol\_splice
&
($1.00\times10^{-4}$, 203, 0.00, 6, $1.37\times10^{1}$)
&
($1.00\times10^{-5}$, 203, 0.60, 5, $1.65\times10^{1}$)
&
($1.00\times10^{-3}$, 43, $1.00\times10^{-3}$, 2, $6.69\times10^{0}$)
&
($1.00\times10^{-2}$, 183, 0.00, 1.00,
 $1.00\times10^{2}$, 4, $6.41\times10^{0}$)
\\

nursery
&
($1.00\times10^{-3}$, 203, 0.30, 6, $3.44\times10^{0}$)
&
($1.00\times10^{-3}$, 203, -1.00, 6, $2.84\times10^{0}$)
&
($1.00\times10^{-3}$, 183, $1.00\times10^{-3}$, 6, $3.31\times10^{0}$)
&
($1.00\times10^{-1}$, 163, 0.23, -0.20,
 $1.00\times10^{1}$, 6, $2.01\times10^{0}$)
\\

oocytes\_merluccius\_states\_2f
&
($1.00\times10^{2}$, 103, 0.30, 6, $3.11\times10^{0}$)
&
($1.00\times10^{2}$, 163, -0.60, 6, $2.26\times10^{0}$)
&
($1.00\times10^{5}$, 183, $1.00\times10^{-2}$, 1, $2.65\times10^{0}$)
&
($1.00\times10^{0}$, 103, 0.45, 0.60,
 $1.00\times10^{-2}$, 1, $2.56\times10^{0}$)
\\

optical
&
($1.00\times10^{2}$, 203, 0.10, 6, $3.58\times10^{-1}$)
&
($1.00\times10^{1}$, 203, 0.80, 6, $5.84\times10^{-1}$)
&
($1.00\times10^{2}$, 203, $1.00\times10^{0}$, 6, $4.26\times10^{-1}$)
&
($1.00\times10^{5}$, 203, 0.23, 1.00,
 $1.00\times10^{0}$, 6, $1.49\times10^{-1}$)
\\

page\_blocks
&
($1.00\times10^{-1}$, 203, 0.15, 4, $9.66\times10^{-1}$)
&
($1.00\times10^{5}$, 123, -0.60, 5, $1.24\times10^{0}$)
&
($1.00\times10^{0}$, 163, $1.00\times10^{-5}$, 5, $1.07\times10^{0}$)
&
($1.00\times10^{5}$, 163, 0.34, -1.00,
 $1.00\times10^{-1}$, 5, $1.15\times10^{0}$)
\\

pendigits
&
($1.00\times10^{2}$, 203, 0.35, 6, $2.81\times10^{-1}$)
&
($1.00\times10^{5}$, 203, 0.80, 1, $3.49\times10^{-1}$)
&
($1.00\times10^{1}$, 203, $1.00\times10^{-4}$, 1, $3.66\times10^{-1}$)
&
($1.00\times10^{4}$, 203, 0.00, 0.60,
 $1.00\times10^{-2}$, 6, $3.60\times10^{-1}$)
\\

pittsburg\_bridges\_MATERIAL
&
($1.00\times10^{0}$, 23, 0.10, 5, $1.63\times10^{1}$)
&
($1.00\times10^{3}$, 23, 0.20, 6, $1.46\times10^{1}$)
&
($1.00\times10^{0}$, 23, $1.00\times10^{2}$, 5, $1.63\times10^{1}$)
&
($1.00\times10^{-2}$, 43, 0.45, 0.20,
 $1.00\times10^{2}$, 4, $1.52\times10^{1}$)
\\

pittsburg\_bridges\_REL\_L
&
($1.00\times10^{-1}$, 123, 0.20, 4, $1.11\times10^{1}$)
&
($1.00\times10^{2}$, 43, 0.40, 1, $9.27\times10^{0}$)
&
($1.00\times10^{5}$, 3, $1.00\times10^{-4}$, 4, $9.80\times10^{0}$)
&
($1.00\times10^{0}$, 43, 0.45, 1.00,
 $1.00\times10^{1}$, 3, $1.18\times10^{1}$)
\\

seeds
&
($1.00\times10^{3}$, 3, 0.45, 5, $5.71\times10^{0}$)
&
($1.00\times10^{5}$, 3, 1.00, 4, $4.86\times10^{0}$)
&
($1.00\times10^{5}$, 3, $1.00\times10^{-5}$, 2, $3.50\times10^{0}$)
&
($1.00\times10^{3}$, 43, 0.00, -1.00,
 $1.00\times10^{-1}$, 6, $2.13\times10^{0}$)
\\

semeion
&
($1.00\times10^{-2}$, 163, 0.25, 6, $2.41\times10^{0}$)
&
($1.00\times10^{-2}$, 163, 1.00, 6, $2.35\times10^{0}$)
&
($1.00\times10^{-3}$, 163, $1.00\times10^{-3}$, 5, $2.62\times10^{0}$)
&
($1.00\times10^{0}$, 183, 0.23, 1.00,
 $1.00\times10^{2}$, 6, $2.57\times10^{0}$)
\\

soybean
&
($1.00\times10^{5}$, 83, 0.35, 6, $4.71\times10^{0}$)
&
($1.00\times10^{2}$, 63, 0.60, 6, $5.40\times10^{0}$)
&
($1.00\times10^{-2}$, 143, $1.00\times10^{1}$, 6, $5.04\times10^{0}$)
&
($1.00\times10^{4}$, 143, 0.00, -1.00,
 $1.00\times10^{2}$, 6, $4.89\times10^{0}$)
\\

statlog\_landsat
&
($1.00\times10^{4}$, 203, 0.40, 1, $3.45\times10^{0}$)
&
($1.00\times10^{0}$, 203, 1.00, 1, $3.92\times10^{0}$)
&
($1.00\times10^{3}$, 203, $1.00\times10^{-5}$, 5, $3.52\times10^{0}$)
&
($1.00\times10^{2}$, 203, 0.45, 1.00,
 $1.00\times10^{-2}$, 1, $3.92\times10^{0}$)
\\

statlog\_shuttle
&
($1.00\times10^{4}$, 203, 0.10, 4, $3.15\times10^{-2}$)
&
($1.00\times10^{1}$, 203, 0.60, 4, $4.27\times10^{-2}$)
&
($1.00\times10^{5}$, 203, $1.00\times10^{-4}$, 4, $8.23\times10^{-2}$)
&
($1.00\times10^{5}$, 203, 0.45, 0.60,
 $1.00\times10^{-2}$, 4, $5.38\times10^{-2}$)
\\

statlog\_vehicle
&
($1.00\times10^{-1}$, 203, 0.30, 6, $2.38\times10^{0}$)
&
($1.00\times10^{0}$, 163, -0.20, 6, $1.78\times10^{0}$)
&
($1.00\times10^{1}$, 163, $1.00\times10^{-3}$, 1, $2.29\times10^{0}$)
&
($1.00\times10^{-1}$, 143, 0.11, 1.00,
 $1.00\times10^{-2}$, 6, $3.12\times10^{0}$)
\\

synthetic\_control
&
($1.00\times10^{-3}$, 163, 0.05, 6, $3.86\times10^{1}$)
&
($1.00\times10^{1}$, 163, 0.40, 6, $3.81\times10^{1}$)
&
($1.00\times10^{-2}$, 123, $1.00\times10^{-4}$, 6, $3.72\times10^{1}$)
&
($1.00\times10^{4}$, 203, 0.00, 1.00,
 $1.00\times10^{-2}$, 4, $2.93\times10^{1}$)
\\

vertebral\_column\_3clases
&
($1.00\times10^{1}$, 63, 0.30, 6, $3.37\times10^{1}$)
&
($1.00\times10^{0}$, 43, -1.00, 6, $3.47\times10^{1}$)
&
($1.00\times10^{3}$, 3, $1.00\times10^{5}$, 6, $7.57\times10^{0}$)
&
($1.00\times10^{4}$, 3, 0.45, 0.20,
 $1.00\times10^{-1}$, 1, $1.64\times10^{1}$)
\\

wall\_following
&
($1.00\times10^{-2}$, 203, 0.10, 6, $4.32\times10^{0}$)
&
($1.00\times10^{0}$, 203, 0.80, 6, $4.31\times10^{0}$)
&
($1.00\times10^{0}$, 203, $1.00\times10^{-2}$, 6, $5.08\times10^{0}$)
&
($1.00\times10^{-1}$, 183, 0.45, 1.00,
 $1.00\times10^{0}$, 6, $5.01\times10^{0}$)
\\

waveform\_noise
&
($1.00\times10^{-3}$, 203, 0.20, 3, $1.37\times10^{0}$)
&
($1.00\times10^{-3}$, 143, 0.80, 4, $9.32\times10^{-1}$)
&
($1.00\times10^{-3}$, 203, $1.00\times10^{-1}$, 1, $7.68\times10^{-1}$)
&
($1.00\times10^{-3}$, 43, 0.11, 1.00,
 $1.00\times10^{-2}$, 3, $6.63\times10^{-1}$)
\\

waveform
&
($1.00\times10^{-3}$, 203, 0.15, 6, $5.64\times10^{-1}$)
&
($1.00\times10^{-3}$, 183, -1.00, 6, $6.71\times10^{-1}$)
&
($1.00\times10^{-3}$, 143, $1.00\times10^{-1}$, 6, $6.79\times10^{-1}$)
&
($1.00\times10^{-3}$, 183, 0.23, -1.00,
 $1.00\times10^{-2}$, 6, $6.40\times10^{-1}$)
\\

wine
&
($1.00\times10^{-3}$, 143, 0.05, 2, $2.29\times10^{0}$)
&
($1.00\times10^{-1}$, 3, 0.60, 6, $2.29\times10^{0}$)
&
($1.00\times10^{2}$, 143, $1.00\times10^{-2}$, 1, $2.14\times10^{0}$)
&
($1.00\times10^{0}$, 143, 0.00, -0.60,
 $1.00\times10^{1}$, 1, $1.14\times10^{0}$)
\\

wine\_quality\_white
&
($1.00\times10^{-2}$, 143, 0.35, 6, $3.08\times10^{0}$)
&
($1.00\times10^{-3}$, 183, 1.00, 6, $3.63\times10^{0}$)
&
($1.00\times10^{3}$, 203, $1.00\times10^{1}$, 6, $3.96\times10^{0}$)
&
($1.00\times10^{5}$, 163, 0.45, 0.20,
 $1.00\times10^{1}$, 6, $3.84\times10^{0}$)
\\

yeast
&
($1.00\times10^{-1}$, 103, 0.45, 4, $4.40\times10^{0}$)
&
($1.00\times10^{-2}$, 203, 0.80, 5, $5.04\times10^{0}$)
&
($1.00\times10^{-1}$, 163, $1.00\times10^{-3}$, 5, $4.35\times10^{0}$)
&
($1.00\times10^{5}$, 123, 0.00, 0.60,
 $1.00\times10^{0}$, 6, $3.33\times10^{0}$)
\\

zoo
&
($1.00\times10^{1}$, 63, 0.30, 4, $4.00\times10^{0}$)
&
($1.00\times10^{1}$, 23, 1.00, 6, $2.45\times10^{0}$)
&
($1.00\times10^{3}$, 63, $1.00\times10^{-5}$, 4, $4.00\times10^{0}$)
&
($1.00\times10^{1}$, 43, 0.34, 1.00,
 $1.00\times10^{-2}$, 3, $2.45\times10^{0}$)
\\

\hline
\multicolumn{5}{l}{$^{\dagger}$ represents the proposed model.}

\end{tabular}%
}
\end{table*}


\subsection{BD-Category Hyperparameters and Variability}
\label{sec:bd_hyperparameters}



\begin{table*}[htbp]
\centering

\caption{{
Standard deviation (std. dev.) and best hyperparameters for all the proposed
models for the experiments on BD category datasets.
}}
\label{tab:hyperparams2}

\renewcommand{\arraystretch}{1.2}

\resizebox{\textwidth}{!}{%
\begin{tabular}{|l|c|c|c|c|}
\hline

\textbf{Dataset}
& \textbf{$\mathbf{CoreX}$-RVFL-S$^{\dagger}$}
& \textbf{$\mathbf{CoreX}$-RVFL-B$^{\dagger}$}
& \textbf{$\mathbf{CoreX}$-RVFL-G$^{\dagger}$}
& \textbf{$\mathbf{CoreX}$-RVFL$^{\dagger}$}
\\

&
$(C,N,\alpha,\text{actfun},\text{std.dev})$
&
$(C,N,\text{thd},\text{actfun},\text{std.dev})$
&
$(C,N,\lambda,\text{actfun},\text{std.dev})$
&
$(C,N,\alpha,\text{thd},\lambda,\text{actfun},\text{std.dev})$
\\

\hline

acute\_inflammation
&
($1.00\times10^{-5}$, 23, 0.05, 4, $0.00$)
&
($1.00\times10^{-5}$, 63, -1.00, 5, $0.00$)
&
($1.00\times10^{-5}$, 3, $1.00\times10^{-5}$, 1, $0.00$)
&
($1.00\times10^{-5}$, 43, 0.00, -1.00,
 $1.00\times10^{-2}$, 1, $0.00$)
\\

acute\_nephritis
&
($1.00\times10^{-5}$, 23, 0.00, 5, $0.00$)
&
($1.00\times10^{-5}$, 43, -1.00, 2, $0.00$)
&
($1.00\times10^{-5}$, 3, $1.00\times10^{-5}$, 2, $0.00$)
&
($1.00\times10^{-5}$, 43, 0.00, -1.00,
 $1.00\times10^{-2}$, 1, $0.00$)
\\

bank
&
($1.00\times10^{-3}$, 203, 0.10, 6, $2.88\times10^{-1}$)
&
($1.00\times10^{-1}$, 183, 0.40, 6, $4.11\times10^{-1}$)
&
($1.00\times10^{2}$, 163, $1.00\times10^{-1}$, 5,
 $3.92\times10^{-1}$)
&
($1.00\times10^{0}$, 143, 0.45, -1.00,
 $1.00\times10^{0}$, 5, $3.79\times10^{-1}$)
\\

blood
&
($1.00\times10^{-1}$, 143, 0.10, 6, $7.69\times10^{0}$)
&
($1.00\times10^{-1}$, 203, 0.00, 5, $7.91\times10^{0}$)
&
($1.00\times10^{3}$, 163, $1.00\times10^{0}$, 4,
 $7.31\times10^{0}$)
&
($1.00\times10^{0}$, 83, 0.11, 0.20,
 $1.00\times10^{-2}$, 5, $6.77\times10^{0}$)
\\

breast\_cancer\_wisc
&
($1.00\times10^{-3}$, 43, 0.05, 5, $9.54\times10^{-1}$)
&
($1.00\times10^{-3}$, 103, 0.80, 5, $1.48\times10^{0}$)
&
($1.00\times10^{-2}$, 3, $1.00\times10^{3}$, 2,
 $9.76\times10^{-1}$)
&
($1.00\times10^{5}$, 63, 0.34, 0.60,
 $1.00\times10^{1}$, 6, $4.70\times10^{0}$)
\\

breast\_cancer\_wisc\_diag
&
($1.00\times10^{-1}$, 143, 0.20, 1, $1.12\times10^{0}$)
&
($1.00\times10^{-1}$, 183, 0.80, 1, $7.91\times10^{-1}$)
&
($1.00\times10^{2}$, 83, $1.00\times10^{0}$, 5,
 $1.17\times10^{0}$)
&
($1.00\times10^{1}$, 183, 0.11, 0.60,
 $1.00\times10^{-1}$, 1, $8.67\times10^{-1}$)
\\

breast\_cancer\_wisc\_prog
&
($1.00\times10^{1}$, 3, 0.45, 3, $5.98\times10^{0}$)
&
($1.00\times10^{-3}$, 163, -0.20, 6, $4.87\times10^{0}$)
&
($1.00\times10^{4}$, 3, $1.00\times10^{-1}$, 1,
 $5.62\times10^{0}$)
&
($1.00\times10^{-2}$, 163, 0.45, -1.00,
 $1.00\times10^{0}$, 5, $6.99\times10^{0}$)
\\

breast\_cancer
&
($1.00\times10^{-5}$, 3, 0.30, 6, $2.35\times10^{1}$)
&
($1.00\times10^{-5}$, 43, -0.80, 2, $2.19\times10^{1}$)
&
($1.00\times10^{-1}$, 63, $1.00\times10^{5}$, 5,
 $3.03\times10^{1}$)
&
($1.00\times10^{0}$, 183, 0.45, -1.00,
 $1.00\times10^{2}$, 1, $2.65\times10^{1}$)
\\

chess\_krvkp
&
($1.00\times10^{3}$, 203, 0.25, 6, $9.80\times10^{0}$)
&
($1.00\times10^{-2}$, 3, 0.80, 2, $4.65\times10^{0}$)
&
($1.00\times10^{-1}$, 3, $1.00\times10^{4}$, 2,
 $2.70\times10^{0}$)
&
($1.00\times10^{0}$, 203, 0.00, -1.00,
 $1.00\times10^{-1}$, 6, $2.98\times10^{0}$)
\\

conn\_bench\_sonar\_mines\_rocks
&
($1.00\times10^{5}$, 143, 0.30, 6, $1.53\times10^{1}$)
&
($1.00\times10^{5}$, 63, 0.20, 6, $1.38\times10^{1}$)
&
($1.00\times10^{-3}$, 203, $1.00\times10^{-1}$, 2,
 $1.61\times10^{1}$)
&
($1.00\times10^{4}$, 23, 0.00, 0.20,
 $1.00\times10^{2}$, 1, $1.47\times10^{1}$)
\\

connect\_4
&
($1.00\times10^{5}$, 103, 0.25, 1, $3.41\times10^{0}$)
&
($1.00\times10^{-2}$, 123, 0.60, 1, $3.42\times10^{0}$)
&
($1.00\times10^{2}$, 123, $1.00\times10^{-1}$, 1,
 $3.27\times10^{0}$)
&
($1.00\times10^{-3}$, 143, 0.34, 1.00,
 $1.00\times10^{0}$, 5, $3.41\times10^{0}$)
\\

credit\_approval
&
($1.00\times10^{-4}$, 203, 0.05, 6, $1.24\times10^{1}$)
&
($1.00\times10^{1}$, 23, 0.60, 2, $1.21\times10^{1}$)
&
($1.00\times10^{5}$, 3, $1.00\times10^{5}$, 1,
 $1.05\times10^{1}$)
&
($1.00\times10^{4}$, 203, 0.23, -1.00,
 $1.00\times10^{2}$, 1, $9.75\times10^{0}$)
\\

fertility
&
($1.00\times10^{-1}$, 183, 0.00, 5, $7.35\times10^{0}$)
&
($1.00\times10^{0}$, 203, -1.00, 1, $7.07\times10^{0}$)
&
($1.00\times10^{-1}$, 183, $1.00\times10^{-5}$, 5,
 $7.07\times10^{0}$)
&
($1.00\times10^{1}$, 83, 0.23, 1.00,
 $1.00\times10^{0}$, 5, $6.78\times10^{0}$)
\\

haberman\_survival
&
($1.00\times10^{0}$, 63, 0.30, 2, $4.02\times10^{0}$)
&
($1.00\times10^{1}$, 23, -0.20, 4, $3.18\times10^{0}$)
&
($1.00\times10^{2}$, 3, $1.00\times10^{-4}$, 3,
 $3.44\times10^{0}$)
&
($1.00\times10^{1}$, 43, 0.45, -1.00,
 $1.00\times10^{-1}$, 2, $4.22\times10^{0}$)
\\

heart\_hungarian
&
($1.00\times10^{-5}$, 103, 0.05, 6, $8.66\times10^{0}$)
&
($1.00\times10^{-4}$, 23, 0.80, 2, $9.72\times10^{0}$)
&
($1.00\times10^{-4}$, 203, $1.00\times10^{-5}$, 2,
 $7.44\times10^{0}$)
&
($1.00\times10^{-4}$, 63, 0.00, -0.20,
 $1.00\times10^{-2}$, 6, $8.63\times10^{0}$)
\\

hepatitis
&
($1.00\times10^{-3}$, 103, 0.25, 6, $7.36\times10^{0}$)
&
($1.00\times10^{2}$, 23, 0.20, 1, $7.36\times10^{0}$)
&
($1.00\times10^{-2}$, 43, $1.00\times10^{-3}$, 6,
 $6.77\times10^{0}$)
&
($1.00\times10^{-2}$, 63, 0.23, 0.20,
 $1.00\times10^{1}$, 6, $6.64\times10^{0}$)
\\

horse\_colic
&
($1.00\times10^{4}$, 3, 0.40, 3, $5.48\times10^{0}$)
&
($1.00\times10^{-2}$, 103, 0.80, 4, $2.87\times10^{0}$)
&
($1.00\times10^{-2}$, 203, $1.00\times10^{-4}$, 1,
 $3.24\times10^{0}$)
&
($1.00\times10^{-3}$, 83, 0.34, -0.20,
 $1.00\times10^{-1}$, 6, $3.53\times10^{0}$)
\\

ilpd\_indian\_liver
&
($1.00\times10^{4}$, 23, 0.40, 5, $4.71\times10^{0}$)
&
($1.00\times10^{-2}$, 43, 0.40, 5, $3.06\times10^{0}$)
&
($1.00\times10^{-1}$, 103, $1.00\times10^{1}$, 5,
 $3.51\times10^{0}$)
&
($1.00\times10^{3}$, 143, 0.45, 1.00,
 $1.00\times10^{2}$, 3, $3.67\times10^{0}$)
\\

ionosphere
&
($1.00\times10^{-3}$, 183, 0.00, 6, $4.24\times10^{0}$)
&
($1.00\times10^{5}$, 43, -0.40, 6, $6.36\times10^{0}$)
&
($1.00\times10^{-2}$, 83, $1.00\times10^{-2}$, 2,
 $4.64\times10^{0}$)
&
($1.00\times10^{-2}$, 183, 0.00, -0.60,
 $1.00\times10^{2}$, 6, $3.05\times10^{0}$)
\\

magic
&
($1.00\times10^{1}$, 203, 0.00, 6, $1.34\times10^{1}$)
&
($1.00\times10^{4}$, 203, -0.60, 6, $1.34\times10^{1}$)
&
($1.00\times10^{4}$, 203, $1.00\times10^{-5}$, 6,
 $1.34\times10^{1}$)
&
($1.00\times10^{0}$, 203, 0.00, -1.00,
 $1.00\times10^{-2}$, 1, $8.93\times10^{-1}$)
\\

mammographic
&
($1.00\times10^{1}$, 43, 0.20, 2, $3.33\times10^{0}$)
&
($1.00\times10^{2}$, 43, -0.80, 1, $2.92\times10^{0}$)
&
($1.00\times10^{-1}$, 43, $1.00\times10^{3}$, 1,
 $2.99\times10^{0}$)
&
($1.00\times10^{-5}$, 3, 0.23, -0.20,
 $1.00\times10^{-1}$, 1, $3.18\times10^{0}$)
\\

molec\_biol\_promoter
&
($1.00\times10^{-3}$, 103, 0.00, 6, $1.43\times10^{1}$)
&
($1.00\times10^{4}$, 123, 0.40, 2, $5.55\times10^{0}$)
&
($1.00\times10^{-1}$, 3, $1.00\times10^{1}$, 2,
 $5.22\times10^{0}$)
&
($1.00\times10^{3}$, 163, 0.00, 0.60,
 $1.00\times10^{1}$, 2, $8.83\times10^{0}$)
\\

oocytes\_merluccius\_nucleus\_4d
&
($1.00\times10^{2}$, 43, 0.15, 1, $1.95\times10^{0}$)
&
($1.00\times10^{-1}$, 183, -1.00, 6, $1.72\times10^{0}$)
&
($1.00\times10^{-1}$, 183, $1.00\times10^{-4}$, 6,
 $2.02\times10^{0}$)
&
($1.00\times10^{0}$, 203, 0.45, 0.20,
 $1.00\times10^{0}$, 6, $7.96\times10^{-1}$)
\\

parkinsons
&
($1.00\times10^{-2}$, 163, 0.35, 3, $1.89\times10^{1}$)
&
($1.00\times10^{-2}$, 103, 0.80, 4, $1.87\times10^{1}$)
&
($1.00\times10^{-3}$, 63, $1.00\times10^{4}$, 5,
 $1.24\times10^{1}$)
&
($1.00\times10^{3}$, 43, 0.11, 0.20,
 $1.00\times10^{2}$, 1, $6.61\times10^{0}$)
\\

pima
&
($1.00\times10^{4}$, 23, 0.35, 5, $3.52\times10^{0}$)
&
($1.00\times10^{-2}$, 103, 0.60, 4, $3.24\times10^{0}$)
&
($1.00\times10^{1}$, 183, $1.00\times10^{-1}$, 1,
 $4.40\times10^{0}$)
&
($1.00\times10^{5}$, 143, 0.45, 0.60,
 $1.00\times10^{0}$, 6, $2.85\times10^{0}$)
\\

pittsburg\_bridges\_T\_OR\_D
&
($1.00\times10^{-1}$, 63, 0.10, 6, $3.74\times10^{0}$)
&
($1.00\times10^{-1}$, 63, -1.00, 6, $3.74\times10^{0}$)
&
($1.00\times10^{-1}$, 163, $1.00\times10^{0}$, 4,
 $5.10\times10^{0}$)
&
($1.00\times10^{3}$, 23, 0.45, -1.00,
 $1.00\times10^{-2}$, 6, $4.90\times10^{0}$)
\\

spambase
&
($1.00\times10^{-5}$, 183, 0.05, 6, $2.37\times10^{0}$)
&
($1.00\times10^{2}$, 203, 1.00, 1, $5.43\times10^{0}$)
&
($1.00\times10^{-4}$, 3, $1.00\times10^{5}$, 5,
 $2.74\times10^{0}$)
&
($1.00\times10^{-2}$, 183, 0.00, -0.60,
 $1.00\times10^{1}$, 1, $2.49\times10^{0}$)
\\

spect
&
($1.00\times10^{-1}$, 43, 0.15, 5, $6.15\times10^{0}$)
&
($1.00\times10^{-2}$, 83, -0.20, 5, $5.28\times10^{0}$)
&
($1.00\times10^{-2}$, 43, $1.00\times10^{1}$, 2,
 $3.07\times10^{0}$)
&
($1.00\times10^{-2}$, 83, 0.45, -0.20,
 $1.00\times10^{1}$, 1, $4.37\times10^{0}$)
\\

spectf
&
($1.00\times10^{-3}$, 143, 0.40, 2, $2.58\times10^{1}$)
&
($1.00\times10^{-4}$, 203, 0.60, 4, $1.91\times10^{1}$)
&
($1.00\times10^{-5}$, 123, $1.00\times10^{-5}$, 1,
 $1.91\times10^{1}$)
&
($1.00\times10^{-4}$, 3, 0.34, 0.20,
 $1.00\times10^{0}$, 6, $1.19\times10^{1}$)
\\

statlog\_australian\_credit
&
($1.00\times10^{-3}$, 163, 0.30, 4, $1.18\times10^{0}$)
&
($1.00\times10^{-2}$, 103, -0.60, 6, $3.16\times10^{0}$)
&
($1.00\times10^{-2}$, 63, $1.00\times10^{2}$, 4,
 $7.10\times10^{-1}$)
&
($1.00\times10^{-2}$, 203, 0.34, 0.20,
 $1.00\times10^{2}$, 4, $1.41\times10^{0}$)
\\

statlog\_german\_credit
&
($1.00\times10^{-3}$, 83, 0.15, 4, $3.26\times10^{0}$)
&
($1.00\times10^{-3}$, 63, 1.00, 2, $2.18\times10^{0}$)
&
($1.00\times10^{0}$, 43, $1.00\times10^{2}$, 6,
 $2.08\times10^{0}$)
&
($1.00\times10^{-3}$, 183, 0.45, 1.00,
 $1.00\times10^{-1}$, 6, $2.22\times10^{0}$)
\\

statlog\_heart
&
($1.00\times10^{-2}$, 163, 0.25, 3, $2.51\times10^{0}$)
&
($1.00\times10^{-4}$, 63, -0.40, 5, $9.07\times10^{-1}$)
&
($1.00\times10^{0}$, 3, $1.00\times10^{-2}$, 4,
 $3.78\times10^{0}$)
&
($1.00\times10^{0}$, 143, 0.00, -1.00,
 $1.00\times10^{1}$, 1, $2.16\times10^{0}$)
\\

titanic
&
($1.00\times10^{3}$, 3, 0.40, 2, $1.38\times10^{1}$)
&
($1.00\times10^{-1}$, 3, -0.60, 2, $1.36\times10^{1}$)
&
($1.00\times10^{-5}$, 63, $1.00\times10^{-3}$, 5,
 $1.38\times10^{1}$)
&
($1.00\times10^{5}$, 3, 0.11, -1.00,
 $1.00\times10^{-1}$, 4, $1.35\times10^{1}$)
\\

vertebral\_column\_2clases
&
($1.00\times10^{-5}$, 43, 0.10, 6, $3.05\times10^{1}$)
&
($1.00\times10^{3}$, 3, -1.00, 5, $4.13\times10^{0}$)
&
($1.00\times10^{-2}$, 3, $1.00\times10^{4}$, 6,
 $1.20\times10^{1}$)
&
($1.00\times10^{2}$, 63, 0.34, -1.00,
 $1.00\times10^{2}$, 1, $1.16\times10^{1}$)
\\

\hline
\multicolumn{5}{l}{$^{\dagger}$ represents the proposed model.}

\end{tabular}%
}

\end{table*}

\subsection{Robustness under Gaussian Feature Noise}
\label{sec:gaussian_robustness}
{To evaluate the robustness of the proposed $\mathbf{CoreX}$-RVFL-S, $\mathbf{CoreX}$-RVFL-B, $\mathbf{CoreX}$-RVFL-G, and $\mathbf{CoreX}$-RVFL models, we selected a diverse collection of six datasets with varying characteristics. Among the selected datasets, three are from the BD category and three are from the MD category; further, among these six datasets, three are large and three are small datasets. To ensure an unbiased evaluation of model performance, we included two datasets where our proposed models did not give the best accuracy compared to other models under 0\% noise. Additionally, we selected four datasets where one of our proposed models outperformed competing models at 0\% noise, showcasing wins for the proposed methods.}

\begin{table*}[!htbp]
\centering

\caption{{
Classification accuracies of the proposed $\mathbf{CoreX}$-RVFL-S,
$\mathbf{CoreX}$-RVFL-B, $\mathbf{CoreX}$-RVFL-G, and
$\mathbf{CoreX}$-RVFL models against the baseline models on UCI datasets
with contaminated Gaussian noise.
}}
\label{tab:noise-datasets}

\renewcommand{\arraystretch}{1.2}

\resizebox{\textwidth}{!}{%
\begin{tabular}{lccccccccccccccccc}
\hline

\textbf{Dataset} $\downarrow$ \textbf{\textbar{} Model} $\rightarrow$
& Noise
& RVFL \cite{pao1994learning}
& $\mathbf{CoreX}$-RVFL-S$^{\dagger}$
& $\mathbf{CoreX}$-RVFL-B$^{\dagger}$
& $\mathbf{CoreX}$-RVFL-G$^{\dagger}$
& $\mathbf{CoreX}$-RVFL$^{\dagger}$
\\

\hline

audiology\_std
& 5\%
& 71.28
& 72.82
& 72.31
& 72.31
& \textbf{73.33}
\\

& 10\%
& 71.28
& \textbf{72.82}
& 72.31
& 70.26
& 72.31
\\

& 15\%
& 70.26
& 70.26
& \textbf{72.31}
& 70.77
& \textbf{72.31}
\\

& 20\%
& 67.69
& 71.28
& 70.26
& 71.28
& \textbf{72.31}
\\

& 30\%
& 68.21
& 68.72
& 67.69
& 65.64
& \textbf{69.23}
\\

Average
& \multicolumn{1}{l}{}
& 69.74
& 71.18
& 70.97
& 70.05
& \textbf{71.90}
\\

\hline

conn\_bench\_sonar\_mines\_rocks
& 5\%
& 66.83
& 71.22
& 68.29
& 71.71
& \textbf{77.56}
\\

& 10\%
& 68.78
& 71.71
& 69.76
& 71.71
& \textbf{77.07}
\\

& 15\%
& 68.29
& 70.24
& 69.76
& 70.24
& \textbf{77.07}
\\

& 20\%
& 64.88
& 68.29
& 66.83
& 72.68
& \textbf{80.98}
\\

& 30\%
& 65.37
& 72.68
& 64.39
& 71.22
& \textbf{76.59}
\\

Average
& \multicolumn{1}{l}{}
& 66.83
& 70.83
& 67.80
& 71.51
& \textbf{77.85}
\\

\hline

parkinsons
& 5\%
& 84.10
& 84.62
& 85.13
& \textbf{86.15}
& 85.64
\\

& 10\%
& 84.10
& 84.62
& 84.10
& \textbf{85.64}
& 85.13
\\

& 15\%
& 83.08
& 84.10
& 84.10
& 87.18
& \textbf{88.21}
\\

& 20\%
& 83.59
& 82.56
& 85.13
& \textbf{86.15}
& 85.64
\\

& 30\%
& 83.59
& 83.08
& 83.08
& \textbf{85.64}
& 84.10
\\

Average
& \multicolumn{1}{l}{}
& 83.69
& 83.79
& 84.31
& \textbf{86.15}
& 85.74
\\

\hline

statlog\_australian\_credit
& 5\%
& 68.41
& 68.26
& 68.84
& 68.84
& \textbf{68.99}
\\

& 10\%
& 68.26
& \textbf{69.28}
& 68.70
& 68.55
& 68.99
\\

& 15\%
& 68.26
& 68.55
& \textbf{69.13}
& 68.84
& \textbf{69.13}
\\

& 20\%
& 68.12
& 68.70
& 68.84
& 68.84
& \textbf{69.28}
\\

& 30\%
& 67.97
& 68.84
& \textbf{68.99}
& 68.84
& \textbf{68.99}
\\

Average
& \multicolumn{1}{l}{}
& 68.20
& 68.72
& 68.90
& 68.78
& \textbf{69.07}
\\

\hline

statlog\_vehicle
& 5\%
& 82.72
& 83.20
& 81.89
& 82.72
& \textbf{83.55}
\\

& 10\%
& 81.07
& 82.25
& 82.25
& 80.47
& \textbf{82.72}
\\

& 15\%
& 78.70
& 78.70
& 78.22
& 78.93
& \textbf{79.76}
\\

& 20\%
& 76.45
& 75.98
& \textbf{77.63}
& 77.16
& 77.28
\\

& 30\%
& 72.90
& 72.07
& 73.25
& 71.24
& \textbf{74.08}
\\

Average
& \multicolumn{1}{l}{}
& 78.37
& 78.44
& 78.65
& 78.11
& \textbf{79.48}
\\

\hline

vertebral\_column\_3clases
& 5\%
& 67.74
& 68.06
& 65.81
& 69.03
& \textbf{76.13}
\\

& 10\%
& 66.77
& 65.16
& 66.45
& \textbf{72.58}
& \textbf{72.58}
\\

& 15\%
& 64.52
& 66.13
& 64.52
& 68.39
& \textbf{72.90}
\\

& 20\%
& 63.23
& 64.84
& 66.13
& \textbf{73.23}
& 71.29
\\

& 30\%
& 60.32
& 60.00
& 57.74
& 63.23
& \textbf{70.32}
\\

Average
& \multicolumn{1}{l}{}
& 64.52
& 64.84
& 64.13
& 69.29
& \textbf{72.65}
\\

\hline

Overall average ACC
& \multicolumn{1}{l}{}
& 71.89
& 72.97
& 72.46
& 73.98
& \textbf{76.12}
\\

\hline

\end{tabular}%
}

\small
{
The best models are shown in boldface.
$^{\dagger}$ indicates the proposed model.
}

\end{table*}

\begin{table*}[!htbp]
\centering

\caption{{Gaussian-noise robustness summarized as average
classification accuracy and standard deviation across the five corruption
levels (5\%, 10\%, 15\%, 20\%, and 30\%).}}
\label{tab:gaussian_robustness_summary}
\small
\renewcommand{\arraystretch}{1.15}
\setlength{\tabcolsep}{3pt}
\begin{tabular*}{\textwidth}{@{\extracolsep{\fill}}lccccc@{}}
\toprule
\textbf{Dataset} &
\textbf{RVFL} &
\makecell[c]{\textbf{$\mathbf{CoreX}$}\\\textbf{-RVFL-S$^{\dagger}$}} &
\makecell[c]{\textbf{$\mathbf{CoreX}$}\\\textbf{-RVFL-B$^{\dagger}$}} &
\makecell[c]{\textbf{$\mathbf{CoreX}$}\\\textbf{-RVFL-G$^{\dagger}$}} &
\makecell[c]{\textbf{$\mathbf{CoreX}$}\\\textbf{-RVFL$^{\dagger}$}} \\
\midrule
\makecell[l]{audiology\\\_std}
& (69.74, 1.52) & (71.18, 1.57) & (70.97, 1.82)
& (70.05, 2.31) & \textbf{(71.90, 1.39)} \\
\makecell[l]{conn\_bench\_sonar\\\_mines\_rocks}
& (66.83, 1.54) & (70.83, 1.49) & (67.80, 2.02)
& (71.51, 0.79) & \textbf{(77.85, 1.59)} \\
parkinsons
& (83.69, 0.38) & (83.79, 0.84) & (84.31, 0.77)
& \textbf{(86.15, 0.56)} & (85.74, 1.36) \\
\makecell[l]{statlog\_australian\\\_credit}
& (68.20, 0.15) & (68.72, 0.34) & (68.90, 0.15)
& (68.78, 0.12) & \textbf{(69.07, 0.12)} \\
statlog\_vehicle
& (78.37, 3.46) & (78.44, 4.10) & (78.65, 3.28)
& (78.11, 3.89) & \textbf{(79.48, 3.50)} \\
\makecell[l]{vertebral\_column\\\_3clases}
& (64.52, 2.64) & (64.84, 2.67) & (64.13, 3.26)
& (69.29, 3.58) & \textbf{(72.65, 1.97)} \\
\midrule
\textbf{Overall average}
& (71.89, 1.61) & (72.97, 1.83) & (72.46, 1.88)
& (73.98, 1.87) & \textbf{(76.12, 1.65)} \\
\bottomrule
\end{tabular*}

\vspace{0.3em}
\begin{minipage}{\textwidth}
\footnotesize
\raggedright
{Each entry is reported as (Avg. Acc., Std. Dev.). The
standard deviation is computed across the five Gaussian-noise levels and
therefore quantifies performance fluctuation as corruption increases.
Boldface indicates the highest average accuracy for each dataset.
$^{\dagger}$ denotes the proposed models.}
\end{minipage}
\end{table*}

{
Table~\ref{tab:gaussian_robustness_summary} complements the level-wise results
in Table~\ref{tab:noise-datasets} by reporting the requested variability
measure. The unified $\mathbf{CoreX}$-RVFL obtains the highest overall average
accuracy of 76.12\% and remains the best method on five of the six datasets;
$\mathbf{CoreX}$-RVFL-G performs best on the remaining {parkinsons}
dataset. The accompanying standard deviations make the performance
fluctuation across increasing Gaussian-noise levels explicit.
}


\begin{figure*}[htp]
\begin{minipage}{.300\linewidth}
\centering
\subfloat[audiology\_std]{\includegraphics[width=\linewidth]{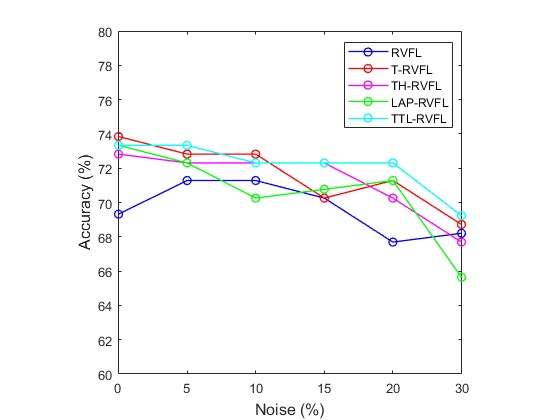}}
\end{minipage}
\begin{minipage}{.300\linewidth}
\centering
\subfloat[vertebral\_column\_3clases]{\includegraphics[width=\linewidth]{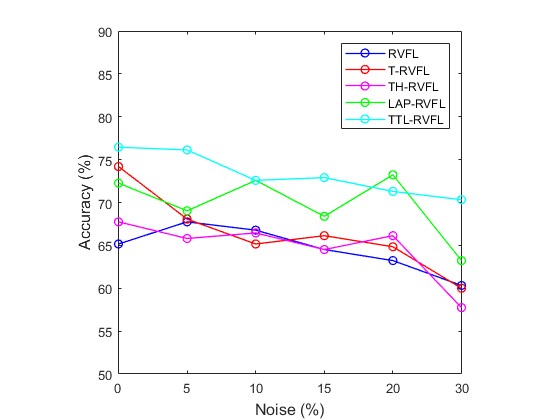}}
\end{minipage}
\begin{minipage}{.300\linewidth}
\centering
\subfloat[conn\_bench\_sonar\_mines\_rocks]{\includegraphics[width=\linewidth]{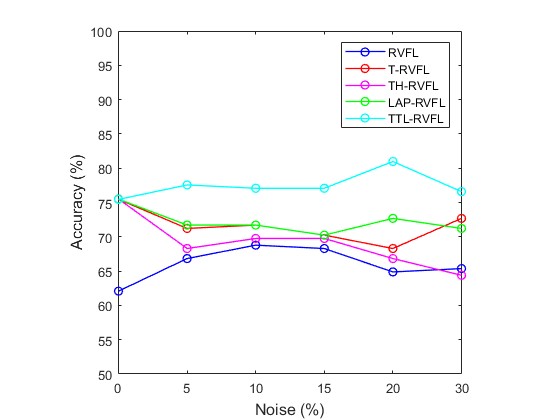}}
\end{minipage}
\par\medskip
\begin{minipage}{.300\linewidth}
\centering
\subfloat[parkinsons]{\includegraphics[width=\linewidth]{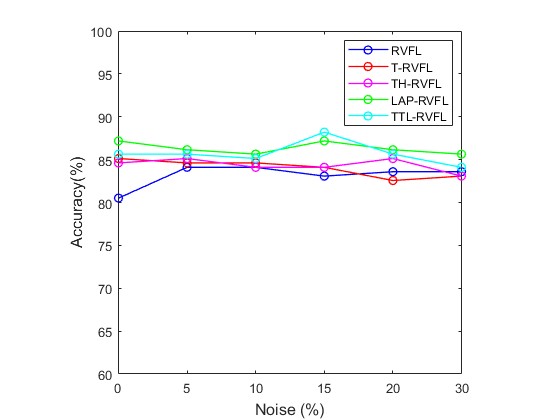}}
\end{minipage}
\begin{minipage}{.300\linewidth}
\centering
\subfloat[statlog\_australian\_credit]{\includegraphics[width=\linewidth]{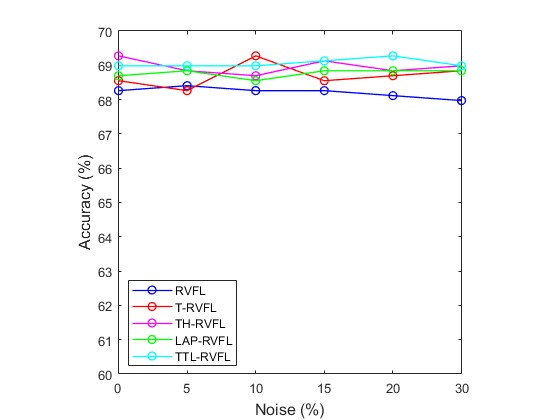}}
\end{minipage}
\begin{minipage}{.300\linewidth}
\centering
\subfloat[statlog\_vehicle]{\includegraphics[width=\linewidth]{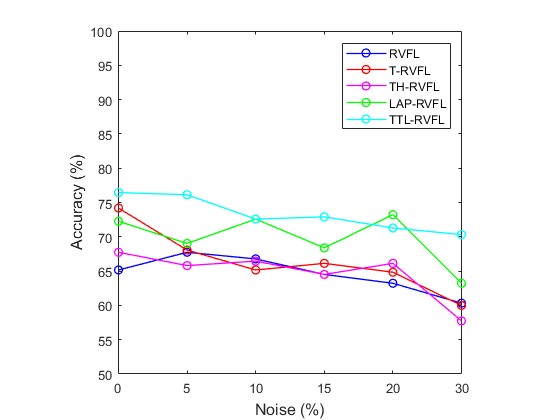}}
\end{minipage}
\par\medskip
\caption{Effect of different Gaussian noise percentage on the performance of the proposed $\mathbf{CoreX}$-RVFL-S, $\mathbf{CoreX}$-RVFL-B, $\mathbf{CoreX}$-RVFL-G, and $\mathbf{CoreX}$-RVFL model along with the RVFL model.}
\label{noise_plot}
\end{figure*}
\begin{table*}[htbp]
\centering

\caption{{
Best hyperparameters for all the proposed models along with RVFL for the
experiments on UCI datasets with noise.
}}
\label{tab:noise_hyperparameters}

\renewcommand{\arraystretch}{1.2}

\resizebox{\textwidth}{!}{%
\begin{tabular}{|c|c|c|c|c|c|c|}
\hline

\textbf{Dataset}
& \textbf{Noise}
& \textbf{RVFL \cite{pao1994learning}}
& \textbf{$\mathbf{CoreX}$-RVFL-S$^{\dagger}$}
& \textbf{$\mathbf{CoreX}$-RVFL-B$^{\dagger}$}
& \textbf{$\mathbf{CoreX}$-RVFL-G$^{\dagger}$}
& \textbf{$\mathbf{CoreX}$-RVFL$^{\dagger}$}
\\

&
&
$(C,N,\text{actfun},\text{std.dev})$
&
$(C,N,\alpha,\text{actfun},\text{std.dev})$
&
$(C,N,\text{thd},\text{actfun},\text{std.dev})$
&
$(C,N,\lambda,\text{actfun},\text{std.dev})$
&
$(C,N,\alpha,\text{thd},\lambda,\text{actfun},\text{std.dev})$
\\

\hline


\multirow{5}{*}{audiology\_std}
&
5\%
&
($1.00\times10^{-2}$, 83, 2, $1.04\times10^{1}$)
&
($1.00\times10^{-1}$, 183, 0.00, 4, $1.08\times10^{1}$)
&
($1.00\times10^{-1}$, 103, 0.40, 4, $1.16\times10^{1}$)
&
($1.00\times10^{-1}$, 203, $1.00\times10^{0}$, 4, $9.92\times10^{0}$)
&
($1.00\times10^{-2}$, 163, 0.23, 0.60,
 $1.00\times10^{-1}$, 1, $9.94\times10^{0}$)
\\

&
10\%
&
($1.00\times10^{-1}$, 183, 4, $1.02\times10^{1}$)
&
($1.00\times10^{-2}$, 203, 0.00, 6, $1.28\times10^{1}$)
&
($1.00\times10^{-2}$, 123, 0.60, 6, $1.00\times10^{1}$)
&
($1.00\times10^{-1}$, 203, $1.00\times10^{-5}$, 4, $8.67\times10^{0}$)
&
($1.00\times10^{-2}$, 183, 0.45, -1.00,
 $1.00\times10^{2}$, 6, $1.21\times10^{1}$)
\\

&
15\%
&
($1.00\times10^{-2}$, 3, 2, $8.67\times10^{0}$)
&
($1.00\times10^{-3}$, 203, 0.00, 6, $8.36\times10^{0}$)
&
($1.00\times10^{-2}$, 203, -0.60, 6, $1.23\times10^{1}$)
&
($1.00\times10^{-2}$, 183, $1.00\times10^{1}$, 6, $1.18\times10^{1}$)
&
($1.00\times10^{-3}$, 143, 0.00, -0.20,
 $1.00\times10^{-2}$, 6, $1.00\times10^{1}$)
\\

&
20\%
&
($1.00\times10^{-3}$, 203, 6, $9.54\times10^{0}$)
&
($1.00\times10^{-3}$, 203, 0.00, 5, $1.28\times10^{1}$)
&
($1.00\times10^{-1}$, 43, 0.40, 4, $8.04\times10^{0}$)
&
($1.00\times10^{0}$, 183, $1.00\times10^{-5}$, 1, $1.20\times10^{1}$)
&
($1.00\times10^{-1}$, 183, 0.11, -0.60,
 $1.00\times10^{-2}$, 1, $1.14\times10^{1}$)
\\

&
30\%
&
($1.00\times10^{-3}$, 143, 6, $1.21\times10^{1}$)
&
($1.00\times10^{-3}$, 103, 0.00, 6, $1.00\times10^{1}$)
&
($1.00\times10^{-2}$, 163, 0.00, 1, $1.25\times10^{1}$)
&
($1.00\times10^{-3}$, 203, $1.00\times10^{0}$, 5, $9.26\times10^{0}$)
&
($1.00\times10^{-3}$, 183, 0.11, -1.00,
 $1.00\times10^{-2}$, 6, $1.34\times10^{1}$)
\\

\hline


\multirow{5}{*}{conn\_bench\_sonar\_mines\_rocks}
&
5\%
&
($1.00\times10^{3}$, 163, 2, $8.81\times10^{0}$)
&
($1.00\times10^{1}$, 203, 0.00, 6, $6.43\times10^{0}$)
&
($1.00\times10^{1}$, 143, 0.40, 6, $7.71\times10^{0}$)
&
($1.00\times10^{-4}$, 163, $1.00\times10^{4}$, 5, $1.39\times10^{1}$)
&
($1.00\times10^{-3}$, 63, 0.00, 0.20,
 $1.00\times10^{1}$, 6, $1.05\times10^{1}$)
\\

&
10\%
&
($1.00\times10^{4}$, 163, 1, $1.31\times10^{1}$)
&
($1.00\times10^{-3}$, 203, 0.00, 6, $1.21\times10^{1}$)
&
($1.00\times10^{0}$, 123, -0.80, 6, $1.46\times10^{1}$)
&
($1.00\times10^{-2}$, 23, $1.00\times10^{5}$, 5, $1.76\times10^{1}$)
&
($1.00\times10^{1}$, 183, 0.00, -1.00,
 $1.00\times10^{2}$, 5, $1.16\times10^{1}$)
\\

&
15\%
&
($1.00\times10^{3}$, 43, 2, $5.12\times10^{0}$)
&
($1.00\times10^{-4}$, 123, 0.00, 6, $1.59\times10^{1}$)
&
($1.00\times10^{4}$, 63, 1.00, 1, $3.31\times10^{0}$)
&
($1.00\times10^{-3}$, 103, $1.00\times10^{-4}$, 2, $1.55\times10^{1}$)
&
($1.00\times10^{4}$, 3, 0.11, -1.00,
 $1.00\times10^{-2}$, 3, $1.64\times10^{1}$)
\\

&
20\%
&
($1.00\times10^{-3}$, 23, 5, $1.38\times10^{1}$)
&
($1.00\times10^{-3}$, 183, 0.00, 5, $1.48\times10^{1}$)
&
($1.00\times10^{-3}$, 163, 1.00, 2, $1.50\times10^{1}$)
&
($1.00\times10^{2}$, 83, $1.00\times10^{5}$, 5, $4.20\times10^{0}$)
&
($1.00\times10^{-5}$, 3, 0.11, 0.20,
 $1.00\times10^{-1}$, 6, $1.33\times10^{1}$)
\\

&
30\%
&
($1.00\times10^{-3}$, 203, 2, $1.57\times10^{1}$)
&
($1.00\times10^{-3}$, 203, 0.00, 6, $1.29\times10^{1}$)
&
($1.00\times10^{2}$, 123, 0.60, 1, $1.39\times10^{1}$)
&
($1.00\times10^{-2}$, 23, $1.00\times10^{-5}$, 2, $1.43\times10^{1}$)
&
($1.00\times10^{-5}$, 23, 0.00, -0.60,
 $1.00\times10^{0}$, 6, $7.96\times10^{0}$)
\\

\hline


\multirow{5}{*}{parkinsons}
&
5\%
&
($1.00\times10^{-2}$, 183, 3, $1.74\times10^{1}$)
&
($1.00\times10^{-1}$, 183, 0.00, 3, $1.81\times10^{1}$)
&
($1.00\times10^{-2}$, 203, 0.80, 4, $1.93\times10^{1}$)
&
($1.00\times10^{-1}$, 83, $1.00\times10^{4}$, 5, $1.36\times10^{1}$)
&
($1.00\times10^{-2}$, 143, 0.34, -0.20,
 $1.00\times10^{-2}$, 4, $1.92\times10^{1}$)
\\

&
10\%
&
($1.00\times10^{-2}$, 163, 4, $1.85\times10^{1}$)
&
($1.00\times10^{-1}$, 143, 0.00, 3, $1.83\times10^{1}$)
&
($1.00\times10^{-2}$, 83, 0.60, 3, $1.88\times10^{1}$)
&
($1.00\times10^{-3}$, 83, $1.00\times10^{3}$, 5, $1.23\times10^{1}$)
&
($1.00\times10^{-3}$, 83, 0.34, -0.20,
 $1.00\times10^{-1}$, 4, $1.85\times10^{1}$)
\\

&
15\%
&
($1.00\times10^{-3}$, 163, 3, $1.83\times10^{1}$)
&
($1.00\times10^{-2}$, 203, 0.00, 4, $1.76\times10^{1}$)
&
($1.00\times10^{-5}$, 43, 0.80, 4, $1.81\times10^{1}$)
&
($1.00\times10^{0}$, 83, $1.00\times10^{5}$, 5, $1.48\times10^{1}$)
&
($1.00\times10^{3}$, 63, 0.11, 1.00,
 $1.00\times10^{0}$, 3, $5.76\times10^{0}$)
\\

&
20\%
&
($1.00\times10^{-1}$, 123, 3, $1.80\times10^{1}$)
&
($1.00\times10^{-2}$, 163, 0.00, 3, $1.74\times10^{1}$)
&
($1.00\times10^{-2}$, 183, 0.60, 4, $1.76\times10^{1}$)
&
($1.00\times10^{0}$, 143, $1.00\times10^{-3}$, 1, $1.63\times10^{1}$)
&
($1.00\times10^{-1}$, 163, 0.45, 1.00,
 $1.00\times10^{-2}$, 3, $1.56\times10^{1}$)
\\

&
30\%
&
($1.00\times10^{-2}$, 83, 4, $1.82\times10^{1}$)
&
($1.00\times10^{-2}$, 123, 0.00, 4, $1.66\times10^{1}$)
&
($1.00\times10^{-3}$, 83, 0.60, 3, $1.86\times10^{1}$)
&
($1.00\times10^{-1}$, 3, $1.00\times10^{4}$, 1, $7.36\times10^{0}$)
&
($1.00\times10^{-2}$, 203, 0.45, 0.60,
 $1.00\times10^{1}$, 3, $1.77\times10^{1}$)
\\

\hline


\multirow{5}{*}{statlog\_australian\_credit}
&
5\%
&
($1.00\times10^{-2}$, 143, 5, $2.18\times10^{0}$)
&
($1.00\times10^{-4}$, 63, 0.00, 6, $1.91\times10^{0}$)
&
($1.00\times10^{-4}$, 43, 0.20, 5, $2.38\times10^{0}$)
&
($1.00\times10^{-3}$, 183, $1.00\times10^{-3}$, 6, $1.45\times10^{0}$)
&
($1.00\times10^{-2}$, 203, 0.45, -0.60,
 $1.00\times10^{1}$, 4, $3.05\times10^{0}$)
\\

&
10\%
&
($1.00\times10^{-4}$, 23, 5, $1.16\times10^{0}$)
&
($1.00\times10^{-2}$, 63, 0.00, 6, $1.42\times10^{0}$)
&
($1.00\times10^{-5}$, 83, -0.60, 5, $1.68\times10^{0}$)
&
($1.00\times10^{-4}$, 3, $1.00\times10^{-3}$, 6, $1.92\times10^{0}$)
&
($1.00\times10^{-2}$, 103, 0.45, -0.60,
 $1.00\times10^{0}$, 4, $1.68\times10^{0}$)
\\

&
15\%
&
($1.00\times10^{-1}$, 23, 6, $1.68\times10^{0}$)
&
($1.00\times10^{-4}$, 143, 0.00, 3, $8.70\times10^{-1}$)
&
($1.00\times10^{2}$, 23, -0.60, 6, $7.39\times10^{-1}$)
&
($1.00\times10^{0}$, 123, $1.00\times10^{1}$, 6, $3.34\times10^{0}$)
&
($1.00\times10^{-2}$, 163, 0.34, 0.20,
 $1.00\times10^{2}$, 6, $1.18\times10^{0}$)
\\

&
20\%
&
($1.00\times10^{-3}$, 43, 5, $1.78\times10^{0}$)
&
($1.00\times10^{-2}$, 83, 0.00, 3, $1.33\times10^{0}$)
&
($1.00\times10^{1}$, 23, -0.20, 2, $2.29\times10^{0}$)
&
($1.00\times10^{-2}$, 163, $1.00\times10^{-5}$, 5, $2.34\times10^{0}$)
&
($1.00\times10^{-2}$, 203, 0.34, -0.20,
 $1.00\times10^{1}$, 4, $7.39\times10^{-1}$)
\\

&
30\%
&
($1.00\times10^{-1}$, 3, 2, $1.25\times10^{0}$)
&
($1.00\times10^{-3}$, 143, 0.00, 6, $2.59\times10^{0}$)
&
($1.00\times10^{-2}$, 83, -0.80, 4, $8.45\times10^{-1}$)
&
($1.00\times10^{-2}$, 23, $1.00\times10^{-5}$, 6, $1.65\times10^{0}$)
&
($1.00\times10^{0}$, 203, 0.34, -0.60,
 $1.00\times10^{0}$, 1, $2.17\times10^{0}$)
\\

\hline


\multirow{5}{*}{statlog\_vehicle}
&
5\%
&
($1.00\times10^{-1}$, 163, 6, $3.07\times10^{0}$)
&
($1.00\times10^{-1}$, 183, 0.00, 6, $4.14\times10^{0}$)
&
($1.00\times10^{4}$, 163, 0.00, 6, $3.30\times10^{0}$)
&
($1.00\times10^{4}$, 183, $1.00\times10^{-3}$, 1, $3.97\times10^{0}$)
&
($1.00\times10^{-1}$, 183, 0.00, 1.00,
 $1.00\times10^{-1}$, 6, $2.10\times10^{0}$)
\\

&
10\%
&
($1.00\times10^{-1}$, 203, 6, $3.57\times10^{0}$)
&
($1.00\times10^{-1}$, 203, 0.00, 6, $3.06\times10^{0}$)
&
($1.00\times10^{3}$, 103, 0.40, 6, $8.37\times10^{-1}$)
&
($1.00\times10^{-1}$, 143, $1.00\times10^{-2}$, 6, $2.62\times10^{0}$)
&
($1.00\times10^{-1}$, 203, 0.00, 0.60,
 $1.00\times10^{-1}$, 6, $1.96\times10^{0}$)
\\

&
15\%
&
($1.00\times10^{-1}$, 203, 6, $4.35\times10^{0}$)
&
($1.00\times10^{-1}$, 163, 0.00, 6, $3.51\times10^{0}$)
&
($1.00\times10^{4}$, 143, 0.00, 6, $3.99\times10^{0}$)
&
($1.00\times10^{4}$, 103, $1.00\times10^{0}$, 6, $3.03\times10^{0}$)
&
($1.00\times10^{0}$, 163, 0.23, 1.00,
 $1.00\times10^{-1}$, 6, $3.99\times10^{0}$)
\\

&
20\%
&
($1.00\times10^{-2}$, 163, 6, $3.14\times10^{0}$)
&
($1.00\times10^{-1}$, 183, 0.00, 6, $4.21\times10^{0}$)
&
($1.00\times10^{-1}$, 203, -0.40, 6, $4.97\times10^{0}$)
&
($1.00\times10^{2}$, 183, $1.00\times10^{-1}$, 6, $3.92\times10^{0}$)
&
($1.00\times10^{-1}$, 183, 0.00, 0.20,
 $1.00\times10^{0}$, 6, $4.44\times10^{0}$)
\\

&
30\%
&
($1.00\times10^{-2}$, 163, 6, $3.25\times10^{0}$)
&
($1.00\times10^{-1}$, 143, 0.00, 1, $2.66\times10^{0}$)
&
($1.00\times10^{-2}$, 183, 0.20, 6, $2.93\times10^{0}$)
&
($1.00\times10^{1}$, 63, $1.00\times10^{-2}$, 6, $3.40\times10^{0}$)
&
($1.00\times10^{5}$, 203, 0.11, 0.60,
 $1.00\times10^{-1}$, 1, $2.88\times10^{0}$)
\\

\hline


\multirow{5}{*}{vertebral\_column\_3clases}
&
5\%
&
($1.00\times10^{-1}$, 203, 6, $3.42\times10^{1}$)
&
($1.00\times10^{0}$, 103, 0.00, 6, $3.44\times10^{1}$)
&
($1.00\times10^{4}$, 43, -1.00, 4, $3.35\times10^{1}$)
&
($1.00\times10^{2}$, 3, $1.00\times10^{4}$, 6, $2.53\times10^{1}$)
&
($1.00\times10^{0}$, 3, 0.45, -1.00,
 $1.00\times10^{1}$, 6, $1.72\times10^{1}$)
\\

&
10\%
&
($1.00\times10^{-1}$, 163, 6, $3.38\times10^{1}$)
&
($1.00\times10^{0}$, 203, 0.00, 5, $3.29\times10^{1}$)
&
($1.00\times10^{0}$, 83, -0.80, 6, $3.36\times10^{1}$)
&
($1.00\times10^{-2}$, 3, $1.00\times10^{5}$, 6, $2.45\times10^{1}$)
&
($1.00\times10^{1}$, 203, 0.00, 1.00,
 $1.00\times10^{1}$, 3, $1.79\times10^{1}$)
\\

&
15\%
&
($1.00\times10^{3}$, 43, 6, $3.27\times10^{1}$)
&
($1.00\times10^{-2}$, 203, 0.00, 6, $3.35\times10^{1}$)
&
($1.00\times10^{-1}$, 23, 0.80, 2, $3.24\times10^{1}$)
&
($1.00\times10^{1}$, 3, $1.00\times10^{4}$, 2, $1.82\times10^{1}$)
&
($1.00\times10^{4}$, 3, 0.45, -1.00,
 $1.00\times10^{-2}$, 6, $2.38\times10^{1}$)
\\

&
20\%
&
($1.00\times10^{-1}$, 103, 4, $3.32\times10^{1}$)
&
($1.00\times10^{-1}$, 143, 0.00, 6, $3.24\times10^{1}$)
&
($1.00\times10^{4}$, 23, -0.40, 5, $3.38\times10^{1}$)
&
($1.00\times10^{4}$, 3, $1.00\times10^{5}$, 6, $1.56\times10^{1}$)
&
($1.00\times10^{5}$, 83, 0.11, 0.60,
 $1.00\times10^{2}$, 1, $2.79\times10^{1}$)
\\

&
30\%
&
($1.00\times10^{2}$, 43, 5, $3.11\times10^{1}$)
&
($1.00\times10^{-2}$, 203, 0.00, 2, $3.10\times10^{1}$)
&
($1.00\times10^{0}$, 143, 0.00, 5, $2.99\times10^{1}$)
&
($1.00\times10^{0}$, 3, $1.00\times10^{4}$, 1, $2.26\times10^{1}$)
&
($1.00\times10^{-1}$, 3, 0.11, 0.20,
 $1.00\times10^{1}$, 6, $8.45\times10^{0}$)
\\

\hline

\multicolumn{7}{l}{
$^{\dagger}$ represents the proposed model.
}
\\

\hline

\end{tabular}%
}

\end{table*}

\section{Supplementary Results for \textbf{CoreX}-edRVFL}
\label{sec:deep_supp_results}

\subsection{C-1 Statistical Results}
\label{sec:c1_statistical_results}

\begin{table*}[!htbp]
\centering
\caption{{
Pairwise win--tie--loss comparison of the proposed model and baseline
models on the twelve C-1 category UCI datasets.
}}
\label{tab:wtl_c1}

\renewcommand{\arraystretch}{1.15}
\setlength{\tabcolsep}{3pt}

\resizebox{\textwidth}{!}{%
\begin{tabular}{lccccccccc}
\hline

&
\textbf{BLS} \cite{7987745}
&
\textbf{H-ELM} \cite{7103337}
&
\textbf{dRVFL} \cite{shi2021random}
&
\textbf{edRVFL} \cite{shi2021random}
&
\textbf{Fuzzy BLS} \cite{8432091}
&
\textbf{edEGERVFL} \cite{9893913}
&
\textbf{edRVFL-FIS-R} \cite{10552388}
&
\textbf{edRVFL-FIS-K} \cite{10552388}
&
\textbf{edRVFL-FIS-C} \cite{10552388}
\\
\hline

\textbf{H-ELM} \cite{7103337}
& $[0,7,5]$
\\

\textbf{dRVFL} \cite{shi2021random}
& $[6,0,6]$
& $[6,0,6]$
\\

\textbf{edRVFL} \cite{shi2021random}
& $[7,2,3]$
& $[9,1,2]$
& $[8,1,3]$
\\

\textbf{Fuzzy BLS} \cite{8432091}
& $[4,3,5]$
& $[4,3,5]$
& $[5,0,7]$
& $[2,2,8]$
\\

\textbf{edEGERVFL} \cite{9893913}
& $[8,3,1]$
& $[9,2,1]$
& $[8,0,4]$
& $[6,3,3]$
& $[8,3,1]$
\\

\textbf{edRVFL-FIS-R} \cite{10552388}
& $[9,0,3]$
& $[10,0,2]$
& $[11,0,1]$
& $[7,2,3]$
& $[9,0,3]$
& $[5,3,4]$
\\

\textbf{edRVFL-FIS-K} \cite{10552388}
& $[11,0,1]$
& $[11,0,1]$
& $[12,0,0]$
& $[11,1,0]$
& $[12,0,0]$
& $[7,2,3]$
& $[7,2,3]$
\\

\textbf{edRVFL-FIS-C} \cite{10552388}
& $[12,0,0]$
& $[12,0,0]$
& $[12,0,0]$
& $[11,1,0]$
& $[12,0,0]$
& $[8,3,1]$
& $[7,3,2]$
& $[4,6,2]$
\\

\textbf{$\mathbf{CoreX}$-edRVFL}$^{\dagger}$
& $[12,0,0]$
& $[12,0,0]$
& $[12,0,0]$
& $[12,0,0]$
& $[11,0,1]$
& $[12,0,0]$
& $[12,0,0]$
& $[10,0,2]$
& $[9,2,1]$
\\

\hline
\end{tabular}%
}

\vspace{0.3em}

\begin{minipage}{\textwidth}
\footnotesize
{
Each entry is reported as [win, tie, loss] for the model in the corresponding
row relative to the model in the corresponding column.
$^{\dagger}$ denotes the proposed model.
}
\end{minipage}

\end{table*}

\begin{table*}[!htbp]
\centering
\caption{{
Ranks of the proposed $\mathbf{CoreX}$-edRVFL model and baseline models
on twelve C-1 category UCI datasets.
}}
\label{tab:rank_c1}

\footnotesize
\renewcommand{\arraystretch}{1.15}
\setlength{\tabcolsep}{2.5pt}

\resizebox{\textwidth}{!}{%
\begin{tabular}{lcccccccccc}
\toprule

\textbf{Dataset}
& \textbf{BLS} \cite{7987745}
& \textbf{H-ELM} \cite{7103337}
& \textbf{dRVFL} \cite{shi2021random}
& \textbf{edRVFL} \cite{shi2021random}
& \textbf{Fuzzy BLS} \cite{8432091}
& \textbf{edEGERVFL} \cite{9893913}
& \textbf{edRVFL-FIS-R} \cite{10552388}
& \textbf{edRVFL-FIS-K} \cite{10552388}
& \textbf{edRVFL-FIS-C} \cite{10552388}
& \textbf{$\mathbf{CoreX}$-edRVFL}$^{\dagger}$
\\

\midrule

breast-cancer-wisc
& 7.00 & 9.00 & 10.00 & 4.00 & 5.50
& 5.50 & 8.00 & 3.00 & 1.50 & 1.50 \\

echocardiogram
& 7.00 & 9.00 & 6.00 & 8.00 & 10.00
& 3.00 & 4.00 & 5.00 & 1.50 & 1.50 \\

ecoli
& 8.00 & 8.00 & 5.00 & 8.00 & 8.00
& 8.00 & 3.50 & 1.00 & 3.50 & 2.00 \\

energy-y1
& 7.50 & 7.50 & 10.00 & 9.00 & 6.00
& 2.50 & 2.50 & 4.00 & 5.00 & 1.00 \\

flags
& 7.00 & 9.00 & 10.00 & 7.00 & 3.00
& 7.00 & 5.00 & 2.00 & 1.00 & 4.00 \\

iris
& 4.00 & 5.00 & 9.00 & 7.50 & 10.00
& 2.50 & 7.50 & 6.00 & 2.50 & 1.00 \\

led-display
& 8.00 & 8.00 & 10.00 & 4.00 & 8.00
& 4.00 & 4.00 & 4.00 & 4.00 & 1.00 \\

mammographic
& 8.50 & 8.50 & 5.50 & 5.50 & 8.50
& 8.50 & 3.00 & 3.00 & 3.00 & 1.00 \\

pittsburg-bridges-REL-L
& 8.50 & 8.50 & 5.00 & 7.00 & 10.00
& 6.00 & 4.00 & 2.50 & 2.50 & 1.00 \\

pittsburg-bridges-T-OR-D
& 5.00 & 6.00 & 7.00 & 4.00 & 10.00
& 8.50 & 8.50 & 2.50 & 2.50 & 1.00 \\

statlog-heart
& 8.50 & 8.50 & 7.00 & 6.00 & 10.00
& 5.00 & 2.00 & 3.50 & 3.50 & 1.00 \\

statlog-vehicle
& 9.50 & 9.50 & 8.00 & 5.50 & 5.50
& 3.00 & 7.00 & 3.00 & 3.00 & 1.00 \\

\midrule

\textbf{Average rank}
& 7.38
& 8.04
& 7.71
& 6.29
& 7.88
& 5.29
& 4.92
& 3.29
& 2.79
& \textbf{1.42}
\\

\bottomrule
\end{tabular}%
}

\vspace{0.3em}

\begin{minipage}{\textwidth}
\footnotesize
{
A lower rank indicates better performance.
$^{\dagger}$ denotes the proposed model.
}
\end{minipage}

\end{table*}

\subsection{Dataset Characteristics}
\label{sec:deep_dataset_characteristics}

\begin{table*}[htbp]
\centering

\caption{{
Details of the eight C-2 category datasets used in the experiments,
sourced from the UCI repository.
}}
\label{tab:c2_category_dataset_details}

\renewcommand{\arraystretch}{1.15}
\begin{tabular}{lccc}
\toprule
\textbf{Dataset} & \textbf{Classes} & \textbf{Samples} & \textbf{Features} \\
\midrule

car                               & 4  & 1728 & 7  \\
cardiotocography-10clases         & 10 & 2126 & 22 \\
cardiotocography-3clases          & 3  & 2126 & 22 \\
chess-krvkp                       & 2  & 3196 & 37 \\
contrac                           & 3  & 1473 & 10 \\
titanic                           & 2  & 2201 & 4  \\
wine-quality-red                  & 6  & 1599 & 12 \\
yeast                             & 10 & 1484 & 9  \\

\bottomrule
\end{tabular}
\end{table*}

\begin{table*}[!htbp]
\centering

\caption{{
Details of the twelve C-1 category datasets used in the experiments,
sourced from the UCI repository.
}}
\label{tab:c1_category_dataset_details}

\renewcommand{\arraystretch}{1.15}

\begin{tabular}{lccc}
\toprule

\textbf{Dataset}
& \textbf{Classes}
& \textbf{Samples}
& \textbf{Features}
\\

\midrule

breast-cancer-wisc
& 2 & 699 & 10 \\

echocardiogram
& 2 & 131 & 11 \\

ecoli
& 8 & 336 & 8 \\

energy-y1
& 3 & 768 & 8 \\

flags
& 8 & 194 & 29 \\

iris
& 3 & 150 & 4 \\

led-display
& 10 & 1000 & 8 \\

mammographic
& 2 & 961 & 5 \\

pittsburg-bridges-REL-L
& 3 & 103 & 8 \\

pittsburg-bridges-T-OR-D
& 2 & 102 & 7 \\

statlog-heart
& 2 & 270 & 14 \\

statlog-vehicle
& 4 & 846 & 18 \\

\bottomrule
\end{tabular}

\end{table*}

\begin{table*}[htbp]
\centering

\caption{{
Details of the large-scale datasets used in the experiments.
}}
\label{tab:large_scale_dataset_details}

\renewcommand{\arraystretch}{1.15}
\begin{tabular}{lccc}
\toprule
\textbf{Dataset} & \textbf{Classes} & \textbf{Samples} & \textbf{Features} \\
\midrule

NDC-10K                 & 2 & 10,000     & 32 \\
NDC-20K                 & 2 & 20,000     & 32 \\
NDC-25K                 & 2 & 25,000     & 32 \\
NDC-30K                 & 2 & 30,000     & 32 \\
NDC-40K                 & 2 & 40,000     & 32 \\
BANK\_MARKETING         & 2 & 45,211     & 16 \\
ADULT                    & 2 & 48,842     & 14 \\
NDC-50K                 & 2 & 50,000     & 32 \\
SHUTTLE                  & 7 & 58,000     & 9  \\
NDC-60K                 & 2 & 60,000     & 32 \\
NDC-70K                 & 2 & 70,000     & 32 \\
NDC-75K                 & 2 & 75,000     & 32 \\
NDC-80K                 & 2 & 80,000     & 32 \\
NDC-90K                 & 2 & 90,000     & 32 \\
NDC-100K                & 2 & 100,000    & 32 \\
NDC-200K                & 2 & 200,000    & 32 \\
SKIN\_SEGMENTATION      & 2 & 245,057    & 3  \\
CDC\_DIABETES           & 2 & 253,680    & 21 \\
CENSUS\_INCOME\_KDD     & 2 & 299,285    & 40 \\
NDC-500K                & 2 & 500,000    & 32 \\
NDC-1M                  & 2 & 1,000,000  & 32 \\
NDC-5M                  & 2 & 5,000,000  & 32 \\
NDC-10M                 & 2 & 10,000,000 & 32 \\

\bottomrule
\end{tabular}

\end{table*}

\subsection{C-2 Statistical Results}
\label{sec:c2_statistical_results}

\begin{table*}[!htbp]
\centering

\caption{{
Ranks of the proposed $\mathbf{CoreX}$-edRVFL model and baseline models
on eight C-2 category UCI datasets.
}}
\label{tab:rank_c2}

\footnotesize
\renewcommand{\arraystretch}{1.15}
\setlength{\tabcolsep}{1.5pt}

\begin{tabular*}{\textwidth}{
@{\extracolsep{\fill}}
lcccccccccc
@{}
}

\toprule

\textbf{Dataset}
&
\makecell[c]{\textbf{BLS}\\\cite{7987745}}
&
\makecell[c]{\textbf{H-ELM}\\\cite{7103337}}
&
\makecell[c]{\textbf{dRVFL}\\\cite{shi2021random}}
&
\makecell[c]{\textbf{edRVFL}\\\cite{shi2021random}}
&
\makecell[c]{\textbf{Fuzzy}\\\textbf{BLS}\\\cite{8432091}}
&
\makecell[c]{\textbf{edEGE}\\\textbf{RVFL}\\\cite{9893913}}
&
\makecell[c]{\textbf{edRVFL}\\\textbf{-FIS-R}\\\cite{10552388}}
&
\makecell[c]{\textbf{edRVFL}\\\textbf{-FIS-K}\\\cite{10552388}}
&
\makecell[c]{\textbf{edRVFL}\\\textbf{-FIS-C}\\\cite{10552388}}
&
\makecell[c]{\textbf{$\mathbf{CoreX}$}\\\textbf{-edRVFL}$^{\dagger}$}
\\

\midrule

car
& 8.50 & 10.00 & 5.50 & 3.00 & 8.50
& 5.50 & 2.00 & 7.00 & 1.00 & 4.00 \\

\makecell[l]{cardiotocography\\-10clases}
& 9.00 & 7.00 & 10.00 & 7.00 & 7.00
& 5.00 & 4.00 & 3.00 & 2.00 & 1.00 \\

\makecell[l]{cardiotocography\\-3clases}
& 9.00 & 7.00 & 10.00 & 4.00 & 8.00
& 5.00 & 6.00 & 2.00 & 3.00 & 1.00 \\

chess-krvkp
& 9.50 & 9.50 & 8.00 & 3.00 & 7.00
& 2.00 & 5.00 & 5.00 & 5.00 & 1.00 \\

contrac
& 9.00 & 8.00 & 4.00 & 5.00 & 7.00
& 10.00 & 6.00 & 2.00 & 3.00 & 1.00 \\

titanic
& 5.00 & 10.00 & 6.50 & 9.00 & 8.00
& 2.00 & 6.50 & 4.00 & 3.00 & 1.00 \\

wine-quality-red
& 8.00 & 6.00 & 10.00 & 4.00 & 9.00
& 7.00 & 2.50 & 5.00 & 2.50 & 1.00 \\

yeast
& 7.50 & 6.00 & 3.00 & 9.00 & 7.50
& 10.00 & 5.00 & 4.00 & 2.00 & 1.00 \\

\midrule

\textbf{Average rank}
& 8.19
& 7.94
& 7.13
& 5.50
& 7.75
& 5.81
& 4.63
& 4.00
& 2.69
& \textbf{1.38}
\\

\bottomrule
\end{tabular*}

\vspace{0.3em}

\begin{minipage}{\textwidth}
\footnotesize
{
A lower rank indicates better performance.
$^{\dagger}$ denotes the proposed model.
}
\end{minipage}

\end{table*}

\begin{table*}[!htbp]
\centering

\caption{{
Pairwise win--tie--loss comparison of the proposed model and baseline
models on the eight C-2 category UCI datasets.
}}
\label{tab:wtl_c2}

\footnotesize
\renewcommand{\arraystretch}{1.15}
\setlength{\tabcolsep}{1.5pt}

\begin{tabular*}{\textwidth}{
@{\extracolsep{\fill}}
lccccccccc
@{}
}

\toprule

&
\makecell[c]{\textbf{BLS}\\\cite{7987745}}
&
\makecell[c]{\textbf{H-ELM}\\\cite{7103337}}
&
\makecell[c]{\textbf{dRVFL}\\\cite{shi2021random}}
&
\makecell[c]{\textbf{edRVFL}\\\cite{shi2021random}}
&
\makecell[c]{\textbf{Fuzzy}\\\textbf{BLS}\\\cite{8432091}}
&
\makecell[c]{\textbf{edEGE}\\\textbf{RVFL}\\\cite{9893913}}
&
\makecell[c]{\textbf{edRVFL}\\\textbf{-FIS-R}\\\cite{10552388}}
&
\makecell[c]{\textbf{edRVFL}\\\textbf{-FIS-K}\\\cite{10552388}}
&
\makecell[c]{\textbf{edRVFL}\\\textbf{-FIS-C}\\\cite{10552388}}
\\

\midrule

\textbf{H-ELM} \cite{7103337}
& $[5,1,2]$
\\

\textbf{dRVFL} \cite{shi2021random}
& $[4,0,4]$
& $[5,0,3]$
\\

\textbf{edRVFL} \cite{shi2021random}
& $[6,0,2]$
& $[6,1,1]$
& $[5,0,3]$
\\

\textbf{Fuzzy BLS} \cite{8432091}
& $[4,2,2]$
& $[4,1,3]$
& $[4,0,4]$
& $[2,1,5]$
\\

\textbf{edEGERVFL} \cite{9893913}
& $[6,0,2]$
& $[5,0,3]$
& $[5,1,2]$
& $[3,0,5]$
& $[6,0,2]$
\\

\textbf{edRVFL-FIS-R} \cite{10552388}
& $[7,0,1]$
& $[8,0,0]$
& $[5,1,2]$
& $[5,0,3]$
& $[8,0,0]$
& $[5,0,3]$
\\

\textbf{edRVFL-FIS-K} \cite{10552388}
& $[8,0,0]$
& $[8,0,0]$
& $[6,0,2]$
& $[5,0,3]$
& $[8,0,0]$
& $[5,0,3]$
& $[5,1,2]$
\\

\textbf{edRVFL-FIS-C} \cite{10552388}
& $[8,0,0]$
& $[8,0,0]$
& $[8,0,0]$
& $[7,0,1]$
& $[8,0,0]$
& $[6,0,2]$
& $[6,2,0]$
& $[5,1,2]$
\\

\textbf{$\mathbf{CoreX}$-edRVFL}$^{\dagger}$
& $[8,0,0]$
& $[8,0,0]$
& $[8,0,0]$
& $[7,0,1]$
& $[8,0,0]$
& $[8,0,0]$
& $[7,0,1]$
& $[8,0,0]$
& $[7,0,1]$
\\

\bottomrule

\end{tabular*}

\vspace{0.3em}

\begin{minipage}{\textwidth}
\footnotesize
{
Each entry is reported as [win, tie, loss] for the model in the corresponding
row relative to the model in the corresponding column.
$^{\dagger}$ denotes the proposed model.
}
\end{minipage}

\end{table*}

\section{Sensitivity Analysis}
\label{sec:sensitivity_analysis}
\begin{figure*}[htp]
\begin{minipage}{.300\linewidth}
\centering
\subfloat[$\mathbf{CoreX}$-RVFL-S \label{fig:minAlpha1}]{\includegraphics[width=\linewidth]{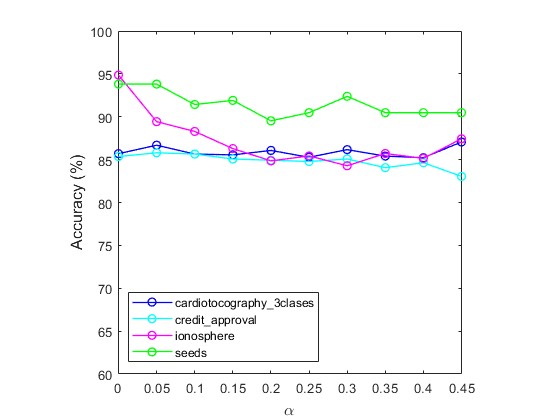}}

\end{minipage}
\begin{minipage}{.300\linewidth}
\centering
\subfloat[$\mathbf{CoreX}$-RVFL-B \label{fig:minTHD1}]{\includegraphics[width=\linewidth]{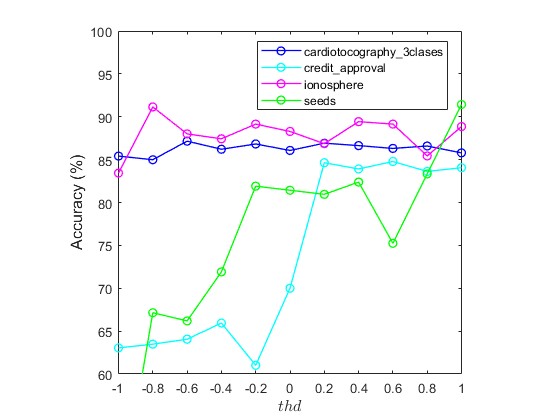}}

\end{minipage}
\begin{minipage}{.300\linewidth}
\centering
\subfloat[$\mathbf{CoreX}$-RVFL-G \label{fig:minLambda1}]{\includegraphics[width=\linewidth]{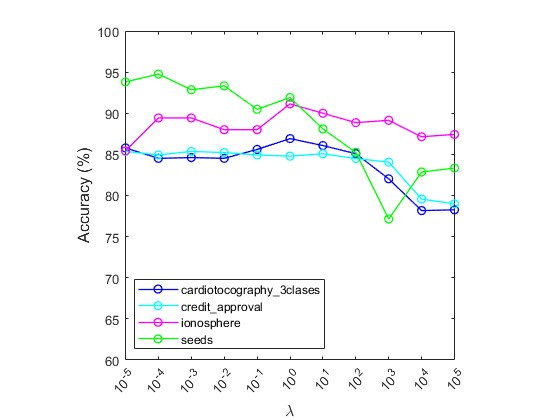}}

\end{minipage}

\caption{  Effect of parameters $\alpha$, $thd$, and $\lambda$ on the performance of the proposed $\mathbf{CoreX}$-RVFL-S, $\mathbf{CoreX}$-RVFL-B, and $\mathbf{CoreX}$-RVFL-G models respectively.}
\label{1d_sensi}
\end{figure*}

\begin{figure*}[htp]
\begin{minipage}{.300\linewidth}
\centering
\subfloat[\label{fig:minAlpha2}]{\includegraphics[width=\linewidth]{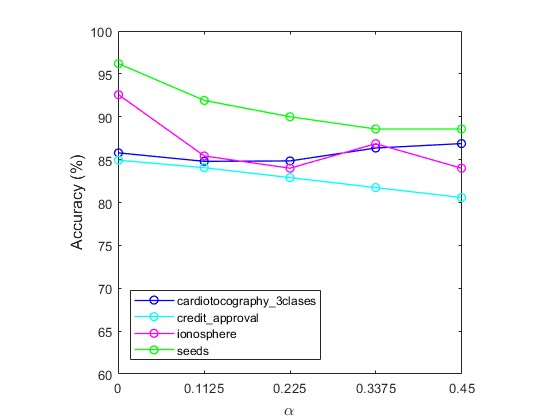}}

 \end{minipage}
\begin{minipage}{.300\linewidth}
\centering
\subfloat[\label{fig:minTHD2}]{\includegraphics[width=\linewidth]{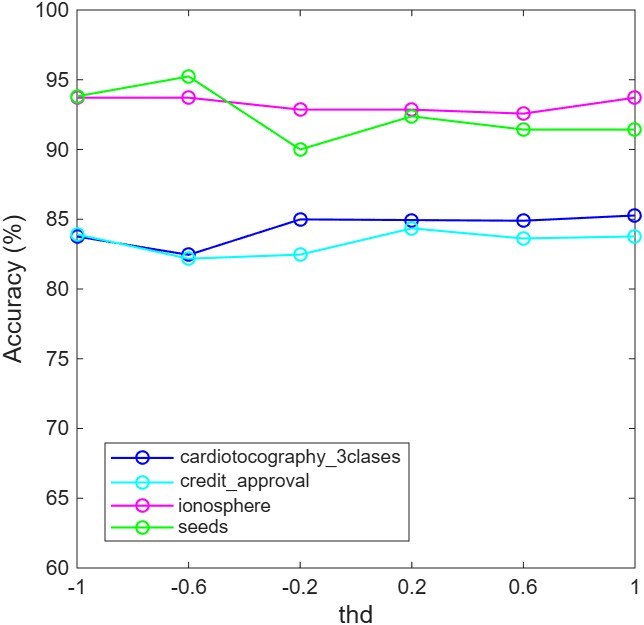}}

\end{minipage}
\begin{minipage}{.300\linewidth}
\centering
\subfloat[\label{fig:minLambda2}]{\includegraphics[width=\linewidth]{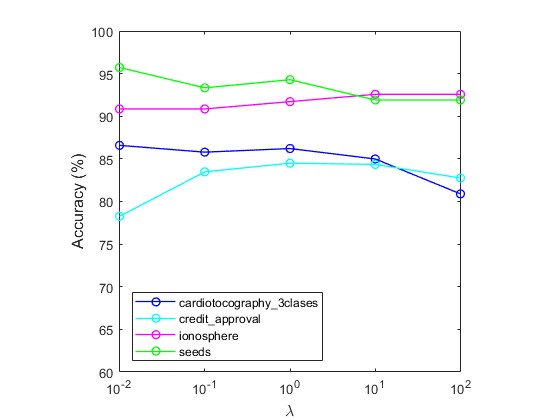}}

\end{minipage}
\caption{ Effect of  parameters $\alpha$, $thd$ and $\lambda$ on the performance of the proposed $\mathbf{CoreX}$-RVFL model.}
\label{2d_sensi}
\end{figure*}

\begin{figure*}[htp]
\begin{minipage}{.245\linewidth}
\centering
\subfloat[cardiotocography\_3clases]{\includegraphics[width=\linewidth]{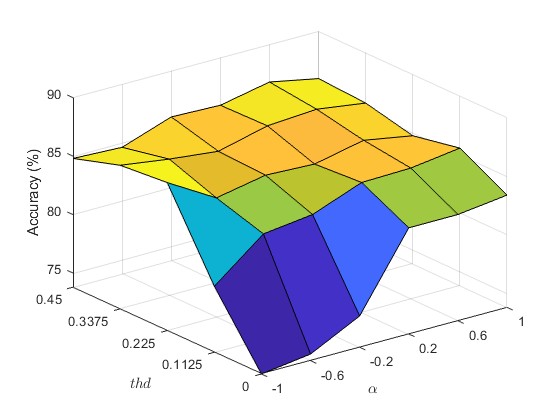}}
\end{minipage}
\begin{minipage}{.245\linewidth}
\centering
\subfloat[credit\_approval]{\includegraphics[width=\linewidth]{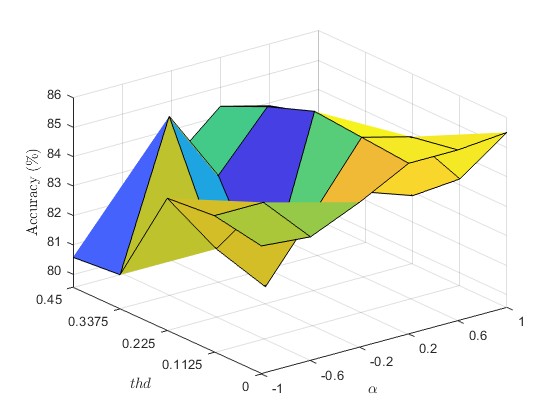}}
\end{minipage}
\begin{minipage}{.245\linewidth}
\centering
\subfloat[ionosphere]{\includegraphics[width=\linewidth]{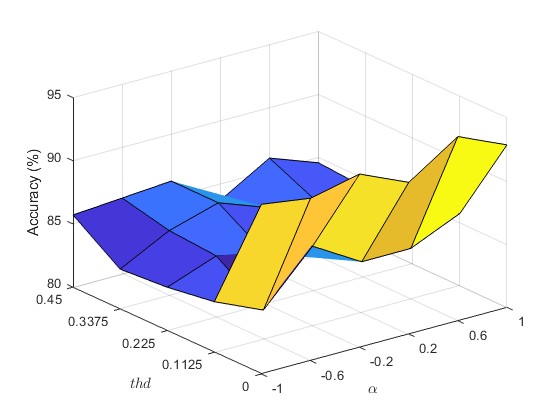}}
\end{minipage}
\begin{minipage}{.245\linewidth}
\centering
\subfloat[seeds]{\includegraphics[width=\linewidth]{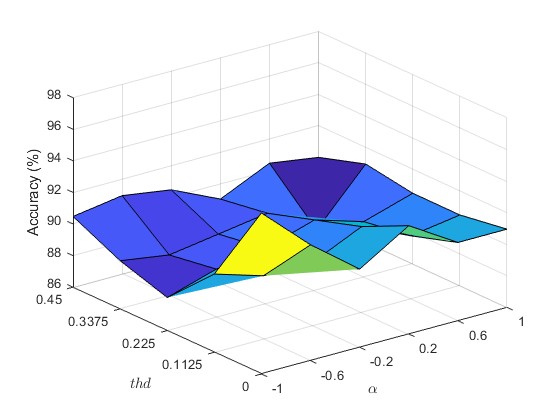}}
\end{minipage}
\caption{Effect of  parameters $\alpha$ and $thd$ on the performance of the proposed $\mathbf{CoreX}$-RVFL model.}
\label{TT}
\end{figure*}

\begin{figure*}[htp]
\begin{minipage}{.245\linewidth}
\centering
\subfloat[cardiotocography\_3clases]{\includegraphics[width=\linewidth]{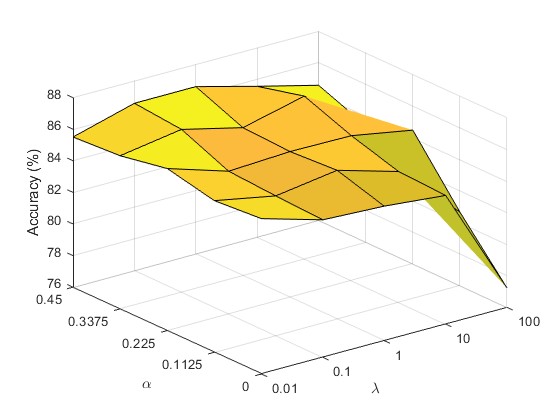}}
\end{minipage}
\begin{minipage}{.245\linewidth}
\centering
\subfloat[credit\_approval]{\includegraphics[width=\linewidth]{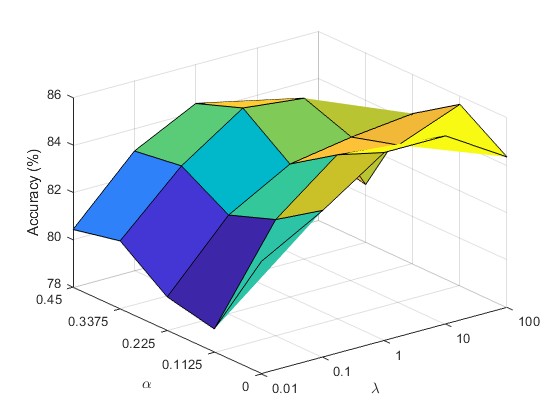}}
\end{minipage}
\begin{minipage}{.245\linewidth}
\centering
\subfloat[ionosphere]{\includegraphics[width=\linewidth]{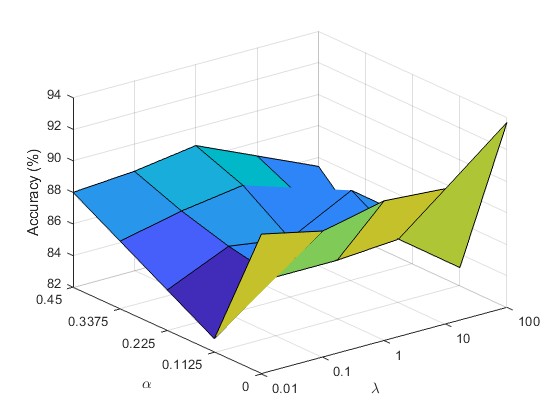}}
\end{minipage}
\begin{minipage}{.245\linewidth}
\centering
\subfloat[seeds]{\includegraphics[width=\linewidth]{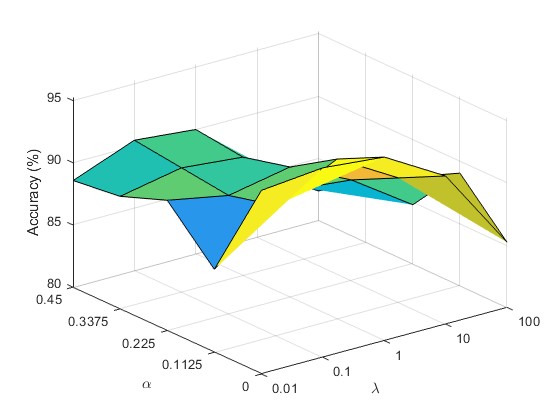}}
\end{minipage}
\caption{Effect of  parameters $\alpha$ and $\lambda$ on the performance of the proposed $\mathbf{CoreX}$-RVFL model.}
\label{TL}
\end{figure*}

\begin{figure*}[htp]
\begin{minipage}{.245\linewidth}
\centering
\subfloat[cardiotocography\_3clases]{\includegraphics[width=\linewidth]{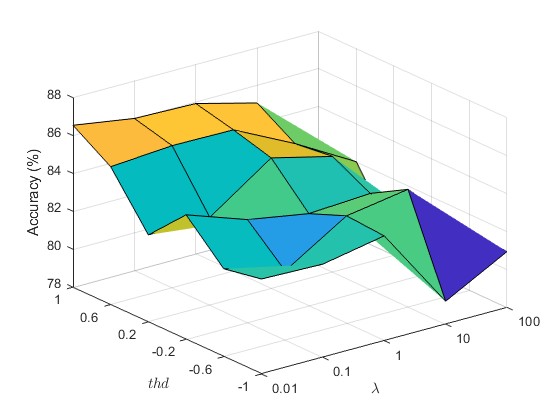}}
\end{minipage}
\begin{minipage}{.245\linewidth}
\centering
\subfloat[credit\_approval]{\includegraphics[width=\linewidth]{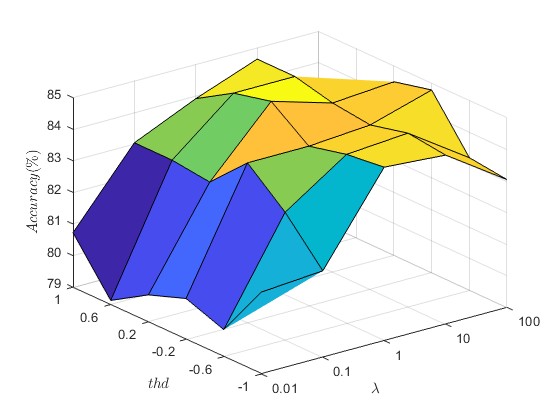}}
\end{minipage}
\begin{minipage}{.245\linewidth}
\centering
\subfloat[ionosphere]{\includegraphics[width=\linewidth]{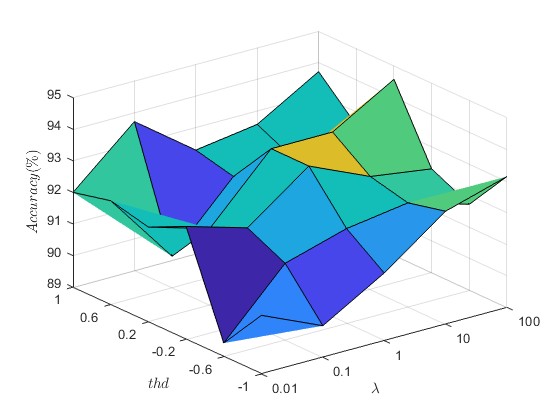}}
\end{minipage}
\begin{minipage}{.245\linewidth}
\centering
\subfloat[seeds]{\includegraphics[width=\linewidth]{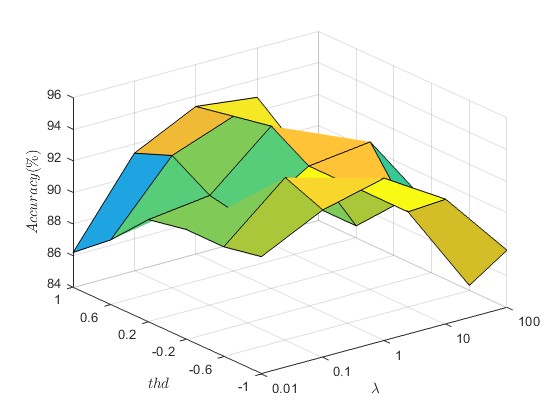}}
\end{minipage}
\caption{ Effect of  parameters $thd$ and $\lambda$ on the performance of the proposed $\mathbf{CoreX}$-RVFL model.}
\label{TTL}
\end{figure*}

In this section, we examine the influence of $\alpha$, $thd$, and $\lambda$ on the predictive performance of the proposed models. The analysis considers each parameter individually and in pairwise combinations on the cardiotocography\_3clases, credit\_approval, ionosphere, and seeds datasets. Figures~\ref{1d_sensi}--\ref{TTL} summarize the corresponding trends.



\begin{enumerate}

    \item[i.] {Effect of trimming hyperparameter $\alpha$:}
    
    Analysis from Figure~\ref{fig:minAlpha1} and Figure~\ref{fig:minAlpha2} indicates that increasing $\alpha$ decreases model performance in some datasets while improving it in others. The optimal model performance varies with $\alpha$ across different datasets. Therefore, we recommend varying $\alpha$ within the full range [0, 0.45] to achieve the best performance.
   \item[ii.] {Effect of threshold hyperparameter $thd$:}
   
   From Figure \ref{fig:minTHD1} and Figure \ref{fig:minTHD2} it is evident that model performance improves as $thd$ value increases and then accuracy became stable after some value of $thd$. Optimal results are often observed when $thd$ is between -0.8 and 1. Thus considering $thd$ value from [-0.8, 1] is recommended to get the best performance of the model.
   \item[iii.] {Effect of Laplacian hyperparameter $\lambda$:} 
   
   Examination of Figure~\ref{fig:minLambda1} and Figure~\ref{fig:minLambda2} reveals that as $\lambda$ increases, the accuracy improves for some datasets while it decreases for others. However, beyond a certain threshold around $1$ for $\mathbf{CoreX}$-RVFL-G and around $10$ for $\mathbf{CoreX}$-RVFL the accuracy of the models begins to decline consistently across all datasets. Therefore, selecting $\lambda$ within the range [$10^{-5}$, $1$] for $\mathbf{CoreX}$-RVFL-G and [$10^{-2}$, $10$] for $\mathbf{CoreX}$-RVFL ensures optimal performance.
   
\item[iv.] {Effect of $\alpha$ and $thd$ at once:}

    Figure~\ref{TT} demonstrates that optimal accuracy is generally achieved as $thd$ increases beyond $-0.6$. Likewise, accuracy tends to improve with increasing $\alpha$, particularly when $\alpha>0.1$. A similar trend is observed across most datasets, suggesting that moderately higher values of these parameters contribute positively to model performance.
    \item[v.] {Effect of $\alpha$ and $\lambda$ at once:}

  According to Figure~\ref{TL}, the model performance generally improves as $\alpha$ increases, especially when $\alpha$ exceeds 0.1. In most datasets, performance declines with increasing $\lambda$, and optimal results are typically observed when $\lambda$ is below 10. However, exceptions exist, such as the ionosphere dataset, where performance benefits from higher $\lambda$ values.
    \item[vi.] {Effect of $thd$ and $\lambda$ at once:}

    As observed in Figure~\ref{TTL}, the impact of both $thd$ and $\lambda$ varies across different datasets, showing no consistent or fixed pattern. Therefore, it is advisable to fine-tune these parameters for each specific dataset to achieve optimal performance.
\end{enumerate}
It is important to note that the performance of our proposed models may vary depending on the dataset and application. Therefore, tuning hyperparameters becomes crucial to improve the overall generalization performance of the proposed models.
\section{Feature-Order Sensitivity of \textbf{{CoreX}}-RVFL-B}
\label{sec:feature_order_sensitivity}
\begin{table*}[!htbp]
\centering

\caption{{
Performance comparison of $\mathbf{CoreX}$-RVFL-B under randomized
feature order permutations and the original feature ordering,
demonstrating robustness to feature sequence variations.
}}
\label{tab:corex_b_seq}

\renewcommand{\arraystretch}{1.2}

\resizebox{\textwidth}{!}{%
\begin{tabular}{lcc}
\hline

\textbf{Dataset}
&
\textbf{Average accuracy over 10 random feature orderings (\%)}
&
\textbf{Accuracy with original feature order ($\mathbf{CoreX}$-RVFL-B) (\%)}
\\

\hline

acute\_inflammation
& 100.00
& 100.00 \\

acute\_nephritis
& 100.00
& 100.00 \\

bank
& 89.98
& 89.89 \\

blood
& 81.21
& 81.21 \\

breast\_cancer\_wisc\_diag & 97.70 & {98.23} \\
breast\_cancer\_wisc\_prog & 81.54 & {82.05} \\
breast\_cancer\_wisc       & 97.12 & {97.55} \\
breast\_cancer             & 71.04 & {71.93} \\

chess\_krvkp
& 84.41
& 82.97 \\

conn\_bench\_sonar\_mines\_rocks
& 67.80
& 67.80 \\

connect\_4
& 75.54
& 75.51 \\

credit\_approval
& 86.09
& 86.23 \\

fertility
& 90.00
& 90.00 \\

haberman\_survival
& 76.72
& 77.38 \\

heart\_hungarian
& 84.14
& 83.10 \\

hepatitis
& 86.45
& 87.10 \\

horse\_colic
& 86.58
& 86.30 \\

ilpd\_indian\_liver
& 73.79
& 73.62 \\

ionosphere
& 91.71
& 92.29 \\

magic
& 80.03
& 80.36 \\

\hline

\textbf{Average}
& 85.09
& 85.18 \\

\hline

\end{tabular}%
}

\end{table*}
{It is important to note that the proposed correlation-driven feature selection follows a sequential set-building mechanism, which is inherently dependent on the initial ordering of the input features $f_1, f_2, \dots, f_N$. Since the inclusion of each subsequent feature is determined based on its correlation with already selected features, different feature orderings may, in principle, lead to different selected subsets. To rigorously assess the practical impact of this ordering sensitivity and to validate the robustness of the proposed $\mathbf{CoreX}$-RVFL-B model, we perform a comprehensive feature order randomization analysis.}

\subsection{Mathematical Formulation of Feature Order Randomization}
{Let $\mathbf{A} \in \mathbb{R}^{M \times N}$ denote the original input feature matrix, where $M$ and $N$ represent the number of samples and features, respectively. While the feature ordering in $\mathbf{A}$ is fixed, it is not unique and can be arbitrarily permuted without altering the underlying data distribution. To examine the effect of feature ordering, we generate $S$ independent random permutations of the feature indices. Let $\pi^{(s)} : \{1,2,\dots,N\} \rightarrow \{1,2,\dots,N\}$ denote the $s^{th}$ permutation, where $s = 1,2,\dots,S$, and $S=10$ in our experiments. Using each permutation $\pi^{(s)}$, we construct a reordered feature matrix: $\mathbf{A}^{(s)} = \mathbf{A}(:, \pi^{(s)}),$ where $\mathbf{A}^{(s)} \in \mathbb{R}^{M \times N}$ contains exactly the same feature values as $\mathbf{A}$, differing only in the ordering of its columns. Therefore, all $\mathbf{A}^{(s)}$ preserve the intrinsic statistical properties of the dataset, ensuring a fair and controlled evaluation.}

{Each permuted matrix $\mathbf{A}^{(s)}$ is then independently provided as input to the $\mathbf{CoreX}$-RVFL-B model, yielding corresponding performance measures $\mathcal{P}^{(s)}$: $\mathcal{P}^{(s)} = \text{$\mathbf{CoreX}$-RVFL-B}(\mathbf{A}^{(s)}), \quad s = 1,2,\dots,S.$ The overall performance across different feature orderings is computed as 
$\bar{\mathcal{P}} = \frac{1}{S} \sum_{s=1}^{S} \mathcal{P}^{(s)}$.
As shown in Table~\ref{tab:corex_b_seq}, the average accuracy over 10 randomized feature orderings (85.0923\%) is highly consistent with the accuracy obtained using the original feature ordering (85.1764\%), indicating negligible variation. This demonstrates that, although the selected feature subset may vary with feature order, the overall predictive performance of $\mathbf{CoreX}$-RVFL-B remains stable. Hence, the proposed framework is robust to feature ordering, and its generalization capability is not affected by the sequential nature of the correlation-based feature selection process.}

\section{Shallow-Model Trimming Ablation}
\label{sec:shallow_ablation}
\begin{table*}[!htbp]
\centering
\caption{{Effect of the trimmed mean operation on model performance: comparison of $\mathbf{CoreX}$-RVFL-S and $\mathbf{CoreX}$-RVFL with and without trimming across benchmark datasets}}
\label{tab:abalation_exp}
\renewcommand{\arraystretch}{1.2}

\resizebox{\textwidth}{!}{%
\begin{tabular}{lcccc}
\hline

\textbf{Dataset}
& \textbf{$\mathbf{CoreX}$-RVFL-S (w/o trimmed mean)}
& \textbf{$\mathbf{CoreX}$-RVFL-S}
& \textbf{$\mathbf{CoreX}$-RVFL (w/o trimmed mean)}
& \textbf{$\mathbf{CoreX}$-RVFL}
\\

\hline

acute\_inflammation
& 100.00 & 100.00 & 100.00 & 100.00 \\

acute\_nephritis
& 100.00 & 100.00 & 100.00 & 100.00 \\

breast\_cancer
& 70.18 & 69.12 & 74.74 & 75.79 \\

contrac
& 40.46 & 44.56 & 53.47 & 52.24 \\

credit\_approval
& 85.22 & 86.52 & 86.67 & 88.12 \\

ecoli
& 60.92 & 63.88 & 73.43 & 67.76 \\

glass
& 37.69 & 45.24 & 51.90 & 54.76 \\

heart\_hungarian
& 73.82 & 84.48 & 86.21 & 87.24 \\

led\_display
& 72.60 & 73.90 & 73.50 & 74.10 \\

magic
& 78.75 & 80.44 & 81.83 & 85.94 \\

mammographic
& 79.92 & 83.33 & 83.33 & 83.96 \\

molec\_biol\_promoter
& 72.77 & 77.14 & 82.86 & 93.33 \\

molec\_biol\_splice
& 52.70 & 62.88 & 69.81 & 69.72 \\

nursery
& 70.39 & 89.46 & 88.86 & 89.85 \\

seeds
& 89.05 & 94.76 & 97.14 & 97.62 \\

spambase
& 88.55 & 91.43 & 91.39 & 92.89 \\

spect
& 68.30 & 72.45 & 72.83 & 73.96 \\

vertebral\_column\_3clases
& 65.16 & 67.42 & 71.94 & 72.58 \\

waveform
& 86.54 & 86.88 & 86.64 & 87.28 \\

wine
& 97.21 & 98.29 & 97.71 & 99.43 \\

\hline

\textbf{Average accuracy}
& 74.51
& 78.61
& 81.21
& \textbf{82.33}
\\

\hline

\end{tabular}%
}

\end{table*}
{{To evaluate the effectiveness of the proposed trimmed mean mechanism, we conduct an ablation study on a diverse set of 20 benchmark datasets, including 10 binary-class and 10 multi-class datasets.} {Table~\ref{tab:abalation_exp} presents a comparative analysis of the $\mathbf{CoreX}$-RVFL-S and $\mathbf{CoreX}$-RVFL models with and without the trimmed mean. The results clearly demonstrate that incorporating the trimmed mean generally improves or maintains classification performance across the majority of datasets. Specifically, for $\mathbf{CoreX}$-RVFL-S, the average accuracy increases from 74.5104\% (without trimming) to 78.6097\%. Similarly, for $\mathbf{CoreX}$-RVFL, the average accuracy improves from 81.2133\% to 82.3284\%. These improvements indicate that the trimmed mean effectively mitigates the influence of extreme activation values, leading to more stable and robust representations.}}

{{Although slight performance variations are observed on a few datasets, the overall trend consistently favors the inclusion of the trimmed mean operation. This suggests that the trimmed values predominantly correspond to extreme values or unstable activations rather than essential discriminative information. Overall, the ablation results validate the contribution of the trimmed mean mechanism in enhancing the robustness and generalization capability of the proposed $\mathbf{CoreX}$-RVFL framework.}}

\section{Comparison with Lightweight Non-RVFL Classifiers}
\label{sec:lightweight_comparison}
\begin{table*}[!htbp]
\centering
\caption{{Performance comparison of $\mathbf{CoreX}$-RVFL variants with lightweight non-RVFL classifiers across benchmark datasets in terms of classification accuracy (\%)}}
\label{tab:other_baselines}
\renewcommand{\arraystretch}{1.2}

\resizebox{\textwidth}{!}{%
\begin{tabular}{lccccccc}
\hline
\textbf{DataSetName | Model}
& \textbf{TRKM} \cite{QUADIR2026108449}
& \textbf{SVM} \cite{cortes1995support}
& \textbf{NN} \cite{montesinos2022fundamentals}
& \textbf{$\mathbf{CoreX}$-RVFL-S}$^{\dagger}$
& \textbf{$\mathbf{CoreX}$-RVFL-B}$^{\dagger}$
& \textbf{$\mathbf{CoreX}$-RVFL-G}$^{\dagger}$
& \textbf{$\mathbf{CoreX}$-RVFL}$^{\dagger}$ \\
\hline

acute\_inflammation
& \textbf{100.00}
& \textbf{100.00}
& \textbf{100.00}
& \textbf{100.00}
& \textbf{100.00}
& \textbf{100.00}
& \textbf{100.00} \\

acute\_nephritis
& \textbf{100.00}
& \textbf{100.00}
& \textbf{100.00}
& \textbf{100.00}
& \textbf{100.00}
& \textbf{100.00}
& \textbf{100.00} \\

bank
& 88.96
& 89.34
& 89.87
& \textbf{89.93}
& 89.89
& 89.85
& 89.91 \\

blood
& 77.99
& 76.78
& 80.81
& 81.34
& 81.21
& 81.48
& \textbf{81.61} \\

breast\_cancer
& 81.40
& \textbf{96.99}
& 61.40
& 69.12
& 71.93
& 75.09
& 75.79 \\

breast\_cancer\_wisc
& 96.55
& 76.92
& 96.98
& \textbf{97.70}
& 97.55
& 97.55
& 84.10 \\

breast\_cancer\_wisc\_diag
& 97.52
& 96.40
& 97.70
& 98.23
& 98.23
& \textbf{98.41}
& 98.05 \\

breast\_cancer\_wisc\_prog
& 78.97
& 57.19
& 81.03
& \textbf{83.59}
& 82.05
& 82.05
& 83.08 \\

chess\_krvkp
& 76.74
& 80.22
& \textbf{87.76}
& 82.88
& 82.97
& 85.48
& 85.85 \\

conn\_bench\_sonar\_mines\_rocks
& \textbf{94.15}
& 45.85
& 60.49
& 71.71
& 67.80
& 71.22
& 78.54 \\

credit\_approval
& 80.72
& 84.49
& 84.93
& 86.52
& 86.23
& 86.96
& \textbf{88.12} \\

fertility
& 90.00
& 88.00
& 90.00
& 91.00
& 90.00
& 90.00
& \textbf{92.00} \\

haberman\_survival
& 75.41
& 73.77
& 75.08
& 77.05
& 77.38
& 77.05
& \textbf{78.03} \\

heart\_hungarian
& 86.90
& 66.21
& 74.48
& 84.48
& 83.10
& 83.45
& \textbf{87.24} \\

hepatitis
& 87.10
& 83.87
& 84.52
& 87.10
& 87.10
& 87.10
& \textbf{88.39} \\

horse\_colic
& 83.29
& 84.93
& 84.11
& 86.30
& 86.30
& 86.30
& \textbf{87.12} \\

ilpd\_indian\_liver
& 72.76
& 71.55
& 72.24
& 73.79
& 73.62
& \textbf{73.97}
& 73.45 \\

ionosphere
& 94.57
& 94.00
& 91.14
& 94.29
& 92.29
& 91.71
& \textbf{95.43} \\

mammographic
& 80.52
& 81.88
& 82.29
& 83.33
& 83.02
& 83.54
& \textbf{83.96} \\

molec\_biol\_promoter
& 90.48
& 42.86
& 60.95
& 77.14
& 81.90
& 80.95
& \textbf{93.33} \\

oocytes\_merluccius\_nucleus\_4d
& 79.22
& 76.67
& 82.35
& 82.94
& \textbf{84.02}
& 83.73
& \textbf{84.02} \\

parkinsons
& 84.62
& 83.59
& 84.10
& 84.10
& 84.62
& \textbf{90.77}
& 85.64 \\

pima
& 74.90
& 76.99
& 77.91
& 78.82
& 78.82
& 78.95
& \textbf{79.22} \\

pittsburg\_bridges\_T\_OR\_D
& 91.00
& 87.00
& 93.00
& \textbf{94.00}
& \textbf{94.00}
& 93.00
& \textbf{94.00} \\

spambase
& 82.67
& 88.61
& 90.20
& 91.43
& 87.76
& 88.76
& \textbf{92.89} \\

spect
& 69.43
& 67.55
& 70.19
& 72.45
& 72.45
& 72.83
& \textbf{73.96} \\

spectf
& \textbf{87.55}
& 71.32
& 74.34
& 81.89
& 82.64
& 82.64
& 83.77 \\

statlog\_australian\_credit
& 68.12
& 67.39
& 68.12
& 68.55
& \textbf{69.28}
& 68.70
& 68.99 \\

statlog\_german\_credit
& 75.30
& 76.10
& 77.30
& 78.10
& 77.70
& 78.10
& \textbf{78.40} \\

statlog\_heart
& 83.33
& 82.96
& 84.44
& 86.30
& 86.30
& \textbf{86.67}
& \textbf{86.67} \\

titanic
& 71.95
& 72.91
& 76.86
& 78.50
& 79.09
& 78.36
& \textbf{79.27} \\

vertebral\_column\_2clases
& 70.65
& 64.19
& 69.68
& 77.10
& 80.32
& 81.61
& \textbf{88.39} \\

\hline

\textbf{Average accuracy}
& 83.52
& 78.33
& 81.38
& 84.05
& 84.05
& 84.57
& \textbf{85.60} \\

\hline

\textbf{Average rank}
& 5.02
& 6.19
& 5.09
& 3.23
& 3.48
& 3.11
& \textbf{1.88} \\

\hline

\multicolumn{8}{l}{
$^{\dagger}$ represents the proposed model. Bold indicates the best performance.
}

\end{tabular}%
}

\end{table*}

{

{To further evaluate the effectiveness of the proposed framework beyond RVFL-based models, we compare $\mathbf{CoreX}$-RVFL with several widely used lightweight non-RVFL classifiers, including twin restricted kernel machine (TRKM) \cite{QUADIR2026108449}, support vector machines (SVM) \cite{cortes1995support}, and standard neural networks (NN) \cite{montesinos2022fundamentals}. Table~\ref{tab:other_baselines} presents the results on 32 benchmark datasets, comparing the proposed CoreX variants with lightweight non-RVFL classifiers.} {The proposed $\mathbf{CoreX}$-RVFL achieves the highest average accuracy of 85.60\%, followed by $\mathbf{CoreX}$-RVFL-G (84.57\%), $\mathbf{CoreX}$-RVFL-S (84.05\%), and $\mathbf{CoreX}$-RVFL-B (84.05\%). All proposed variants outperform the baseline models, where TRKM (83.52\%) is the strongest competitor, followed by NN (81.38\%) and SVM (78.33\%).}

\noindent
{\textbf{Statistical rank:} The average ranks further confirm this trend. $\mathbf{CoreX}$-RVFL attains the best rank of 1.88, while $\mathbf{CoreX}$-RVFL-G (3.11), $\mathbf{CoreX}$-RVFL-S (3.23), and $\mathbf{CoreX}$-RVFL-B (3.48) also consistently outperform the baselines (TRKM: 5.02, NN: 5.09, SVM: 6.19).}

\noindent
{\textbf{Performance gain:} In terms of practical improvement, $\mathbf{CoreX}$-RVFL achieves an absolute average gain of 2.07\% over the best baseline (TRKM) and 4.52\% over the average performance of all non-RVFL baselines (81.08\%). These results highlight the effectiveness and practical significance of the proposed framework.}

\noindent
{\noindent\textbf{Friedman test:} The Friedman test yields $\chi^2_F = 90.34$ and $F_F = 27.55$. The critical value from the F-distribution table for $(6, 186)$ degrees of freedom at the 5\% significance level is $2.14$. Since $27.55 > 2.14$, the null hypothesis is rejected, confirming that the performance differences among the compared models are statistically significant.}

\noindent
{\noindent\textbf{Nemenyi post hoc test:} At the 5\% significance level, the critical value is $q_{\alpha} = 2.95$, resulting in a critical difference (C.D.) of $1.59$. Analyzing the rank differences shows that $\mathbf{CoreX}$-RVFL significantly outperforms TRKM, SVM, and NN, as the differences in average ranks exceed the C.D. threshold ($5.02 - 1.88 = 3.14 > 1.59$, $6.19 - 1.88 = 4.31 > 1.59$, and $5.09 - 1.88 = 3.22 > 1.59$, respectively). Furthermore, the consistently lower ranks of $\mathbf{CoreX}$-RVFL-S, $\mathbf{CoreX}$-RVFL-B, and $\mathbf{CoreX}$-RVFL-G also indicate superior performance compared to the baseline models, reinforcing the robustness of the proposed framework.}

{\noindent\textbf{Win-tie-loss sign test:}
The statistical findings are further supported by the win-tie-loss
(W-T-L) sign test.
{Using the same normal approximation as in
Section~5.1.1 of the main manuscript, the tie-adjusted win score is
\(w+t/2\), where \(w\) and \(t\) are the numbers of wins and ties.
For \(v\) datasets, the approximate cutoff at the unadjusted
two-sided 5\% level is \(v/2+1.96(\sqrt{v}/2)\). For \(v=32\),
the cutoff is approximately \(21.54\), which corresponds to at
least 22 wins when there are no ties.}
The proposed $\mathbf{CoreX}$-RVFL achieves 26 wins against TRKM,
29 wins against SVM, and 28 wins against NN,
{with two ties in each comparison. The resulting
tie-adjusted win scores are 27, 30, and 29, respectively, and all
three exceed the approximate cutoff. The three single-module
variants also exceed this cutoff against each baseline, with a
lowest tie-adjusted score of 23.5.}}

\section{{Complexity Comparison}}
\label{sec:complexity_comparison}

{
Table~\ref{tab:complexity_comparison} compares the dominant time and
space complexities of the proposed models and the competing methods.
} {
The notation used in the analysis is as follows. $M$ denotes the number
of training samples, $N$ the number of input features, $e$ the number of
randomized hidden nodes, $T$ the number of classes, $L$ the number of hidden
layers, $\bar{N}\leq N$ the number of input features retained after
correlation-based feature selection, $r$ the number of fuzzy rules or
clusters, and $v$ the number of clustering iterations. For BLS-based models,
$F$ and $E$ denote the numbers of feature and enhancement nodes, respectively.
For multilayer models, $h_{\ell}$ denotes the width of the $\ell^{th}$ layer,
$h_{\max}$ the maximum hidden-layer width, $h_c$ the dimension supplied to
the final classifier, and $v_{\mathrm{AE}}$ the number of autoencoder
iterations. For the representative deep tabular models, $\mathcal{E}$ is
the number of training epochs, $b$ the mini-batch size, $F_t$ the number
of feature tokens, $d_t$ the token dimension, $B_t$ the number of
Transformer blocks, $k$ the number of TabM members, and $S_t$ the number
of TabNet decision steps. $P_{\mathrm{shared}}$ and
$P_{\mathrm{member}}$ denote the shared and member-specific parameters
of TabM, respectively.
}

{
For compactness, let
}
\begin{equation}
{
q_0=N+e,\qquad
q_B=\bar{N}+e,\qquad
q_F=N+r+e.
}
\label{eq:complexity_q}
\end{equation}

{
The dominant matrix-inversion cost of a closed-form output system with
$q$ features is denoted by
}
\begin{equation}
{
\mathcal{I}(M,q)=
\begin{cases}
\mathcal{O}(M^3), & M\leq q,\\
\mathcal{O}(q^3), & q<M.
\end{cases}
}
\label{eq:inverse_complexity}
\end{equation}

{
The corresponding dominant working-memory requirement is denoted by
}
\begin{equation}
{
\mathcal{S}(M,q)
=
\mathcal{O}\!\left(
Mq+\min\{M,q\}^{2}
\right).
}
\label{eq:space_complexity_general}
\end{equation}

\clearpage
\begin{singlespace}
\small
\begin{longtable}{@{}
>{\raggedright\arraybackslash}p{0.19\textwidth}
>{\raggedright\arraybackslash}p{0.43\textwidth}
>{\raggedright\arraybackslash}p{0.30\textwidth}
@{}}

\caption{{
Comparison of the dominant time and space complexities of the proposed
and competing models.
}}
\label{tab:complexity_comparison}
\\

\toprule
{\textbf{Model}}
&
{\textbf{Time Complexity}}
&
{\textbf{Space Complexity}}
\\
\midrule
\endfirsthead

\toprule
{\textbf{Model}}
&
{\textbf{Time Complexity}}
&
{\textbf{Space Complexity}}
\\
\midrule
\endhead

\midrule
\multicolumn{3}{r}{
{\emph{Continued on next page}}
}
\\
\endfoot

\bottomrule
\endlastfoot


\multicolumn{3}{l}{
{\textbf{Shallow randomized models}}
}
\\
\midrule

{RVFL}
&
{
$\mathcal{I}(M,q_0)$
}
&
{
$\mathcal{S}(M,q_0)$
}
\\

{RVFLwoDL}
&
{
$\mathcal{I}(M,e)$
}
&
{
$\mathcal{S}(M,e)$
}
\\

{MCVELM}
&
{
$\mathcal{O}(Me^2)+\mathcal{I}(M,e)$
}
&
{
$\mathcal{O}(Me+e^2)$
}
\\

{Total-Var-RVFL}
&
{
$\mathcal{I}(M,q_0)$
}
&
{
$\mathcal{S}(M,q_0)$
}
\\

{NF-RVFL-R}
&
{
$\mathcal{O}(Mre)+\mathcal{I}(M,q_F)$
}
&
{
$\mathcal{S}(M,q_F)$
}
\\

{NF-RVFL-K}
&
{
$\mathcal{O}(MNrv+Mre)+\mathcal{I}(M,q_F)$
}
&
{
$\mathcal{S}(M,q_F)$
}
\\

{NF-RVFL-C}
&
{
$\mathcal{O}(MNr^2v+Mre)+\mathcal{I}(M,q_F)$
}
&
{
$\mathcal{S}(M,q_F)$
}
\\

{IFRVFL}
&
{
$\mathcal{O}(MN)+\mathcal{I}(M,q_0)$
}
&
{
$\mathcal{S}(M,q_0)+\mathcal{O}(M)$
}
\\

{GEELM-LDA}
&
{
$\mathcal{O}(M^2e)+\mathcal{I}(M,e)$
}
&
{
$\mathcal{O}(Me+M^2+e^2)$
}
\\

{GEELM-LFDA}
&
{
$\mathcal{O}(M^2N+M^2e)+\mathcal{I}(M,e)$
}
&
{
$\mathcal{O}(Me+M^2+e^2)$
}
\\

\addlinespace[0.2em]

{$\mathbf{CoreX}$-RVFL-S}
&
{
$\mathcal{O}(eM\log M)+\mathcal{I}(M,q_0)$
}
&
{
$\mathcal{O}\!\left(
Mq_0+\min\{M,q_0\}^{2}
\right)$
}
\\

{$\mathbf{CoreX}$-RVFL-B}
&
{
$\mathcal{O}(MN^2)+\mathcal{I}(M,q_B)$
}
&
{
$\mathcal{O}\!\left(
Mq_B+N^2+\min\{M,q_B\}^{2}
\right)$
}
\\

{$\mathbf{CoreX}$-RVFL-G}
&
{
$\mathcal{O}(Mq_0^2)+\mathcal{I}(M,q_0)$
}
&
{
$\mathcal{O}(Mq_0+q_0^2)$
}
\\

{\textbf{$\mathbf{CoreX}$-RVFL}}
&
{
$\mathcal{O}\!\left(
eM\log M
+MN^2
+Mq_B^2
\right)
+\mathcal{I}(M,q_B)$
}
&
{
$\mathcal{O}\!\left(
Mq_B+N^2+q_B^2
\right)$
}
\\


\midrule
\multicolumn{3}{l}{
{\textbf{Deep and ensemble randomized models}}
}
\\
\midrule

{BLS}
&
{
$\mathcal{O}(MNF+MFE)+\mathcal{I}(M,F+E)$
}
&
{
$\mathcal{S}(M,F+E)$
}
\\

{H-ELM}
&
{
$\mathcal{O}\!\left(
v_{\mathrm{AE}}M
\sum_{\ell}h_{\ell-1}h_{\ell}
\right)
+\mathcal{I}(M,h_c)$
}
&
{
$\mathcal{O}(Mh_{\max}+h_{\max}^{2})$
}
\\

{dRVFL}
&
{
$\mathcal{I}(M,N+Le)$
}
&
{
$\mathcal{S}(M,N+Le)$
}
\\

{edRVFL}
&
{
$L\mathcal{I}(M,q_0)$
}
&
{
$\mathcal{O}(Mq_0+q_0^2+Lq_0T)$
}
\\

{Fuzzy BLS}
&
{
$\mathcal{O}(MNrv+MNF+MFE)
+\mathcal{I}(M,F+E)$
}
&
{
$\mathcal{S}(M,F+E)$
}
\\

{edEGERVFL}
&
{
$L\!\left[
\mathcal{O}(M^2q_0)+\mathcal{I}(M,q_0)
\right]$
}
&
{
$\mathcal{O}(M^2+Mq_0+q_0^2+Lq_0T)$
}
\\

{edRVFL-FIS-R}
&
{
$L\mathcal{I}(M,q_F)+\mathcal{O}(r)$
}
&
{
$\mathcal{S}(M,q_F)+\mathcal{O}(MN+Lq_FT)$
}
\\

{edRVFL-FIS-K}
&
{
$L\mathcal{I}(M,q_F)+\mathcal{O}(MNrv)$
}
&
{
$\mathcal{S}(M,q_F)+\mathcal{O}(MN+Lq_FT)$
}
\\

{edRVFL-FIS-C}
&
{
$L\mathcal{I}(M,q_F)+\mathcal{O}(MNr^2v)$
}
&
{
$\mathcal{S}(M,q_F)+\mathcal{O}(MN+Lq_FT)$
}
\\

{\textbf{$\mathbf{CoreX}$-edRVFL}}
&
{
$\mathcal{O}(MN^2)
+
L\!\left[
\mathcal{O}(eM\log M)
+\mathcal{O}(Mq_B^2)
+\mathcal{I}(M,q_B)
\right]$
}
&
{
$\mathcal{O}\!\left(
Mq_B+q_B^2+N^2+Lq_BT
\right)$
}
\\


\midrule
\multicolumn{3}{l}{
{\textbf{Representative deep tabular models}}
}
\\
\midrule

{FT-Transformer}
&
{
$\mathcal{O}\!\left(
\mathcal{E}MB_t
(F_t^2d_t+F_td_t^2)
\right)$
}
&
{
$\mathcal{O}\!\left(
B_td_t^2+
bB_t(F_t^2+F_td_t)
\right)$
}
\\

{RealMLP}
&
{
$\mathcal{O}\!\left(
\mathcal{E}M
\sum_{\ell}h_{\ell-1}h_{\ell}
\right)$
}
&
{
$\mathcal{O}\!\left(
\sum_{\ell}h_{\ell-1}h_{\ell}
+
b\sum_{\ell}h_{\ell}
\right)$
}
\\

{TabM}
&
{
$\mathcal{O}\!\left(
\mathcal{E}Mk
\sum_{\ell}h_{\ell-1}h_{\ell}
\right)$
}
&
{
$\mathcal{O}\!\left(
P_{\mathrm{shared}}
+kP_{\mathrm{member}}
\right)$
}
\\

{TabNet}
&
{
$\mathcal{O}\!\left(
\mathcal{E}MS_t(Ne+e^2)
\right)$
}
&
{
$\mathcal{O}\!\left(
S_t(Ne+e^2)+be
\right)$
}
\\

\end{longtable}
\end{singlespace}

{
The comparison shows that $\mathbf{CoreX}$-RVFL-S adds
$\mathcal{O}(eM\log M)$ time for trimmed-mean estimation,
$\mathbf{CoreX}$-RVFL-B adds $\mathcal{O}(MN^2)$ time for
correlation-based feature selection, and $\mathbf{CoreX}$-RVFL-G adds
$\mathcal{O}(Mq_0^2)$ time for graph construction. Accordingly, the
unified $\mathbf{CoreX}$-RVFL has time complexity
\[
\mathcal{O}(eM\log M+MN^2+Mq_B^2)+\mathcal{I}(M,q_B).
\]
Its space complexity is
\[
\mathcal{O}(Mq_B+N^2+q_B^2).
\]
}

{
Since $q_B=\bar{N}+e$ and $\bar{N}\leq N$, the principal storage
requirement of $\mathbf{CoreX}$-RVFL can be upper bounded by
$\mathcal{O}\!\left(M(N+e)+(N+e)^2\right)$ when the temporary
$N\times N$ input-correlation matrix is excluded.
}

\section{Additional Analyses}
\label{sec:additional_analyses}
\subsection{{Large-Scale Comparison with Representative Deep Models}}
\label{sec:large_scale_deep}

{
To further examine whether the effectiveness of $\mathbf{CoreX}$-edRVFL extends beyond the relatively small UCI datasets considered in the preceding experiments, we conduct an additional large-scale evaluation on 23 tabular classification datasets. This benchmark comprises six real-world datasets obtained from the UCI \cite{Dua:2017} and KEEL \cite{derrac2015keel} repositories, namely Adult, Bank Marketing, CDC Diabetes, Census-Income KDD, Shuttle, and Skin Segmentation, together with 17 synthetic NDC datasets generated using David Musicant's NDC Data Generator \cite{muscant1998ndc}. The NDC datasets span sample sizes from 10,000 to 10 million instances. For example, NDC-50K and NDC-1M contain 50,000 and 1 million samples, respectively. This extended evaluation allows us to assess the predictive performance and scalability of $\mathbf{CoreX}$-edRVFL across a substantially broader range of dataset sizes.
}

{
We compare $\mathbf{CoreX}$-edRVFL with its direct architectural baseline edRVFL and
four representative deep tabular learning models: FT-Transformer, RealMLP,
TabM, and TabNet. These methods cover attention-based, multilayer
perceptron-based, ensemble-based, and attentive feature-selection paradigms
for tabular learning. All competing methods are evaluated using the same
dataset partitions and preprocessing protocol for a consistent comparison.
The complete dataset-wise classification accuracies are reported in
Table~\ref{tab:large_scale_deep}.
}

\begin{table}[!t]
\centering

\caption{{Classification accuracy (\%) of $\mathbf{CoreX}$-edRVFL,
edRVFL, and representative deep tabular learning models on 23 datasets.
Boldface indicates the best result for each dataset.}}
\label{tab:large_scale_deep}
\setlength{\tabcolsep}{3.2pt}
\renewcommand{\arraystretch}{1.12}
\small
\begin{tabular}{lcccccc}
\hline
\textbf{Dataset} &
\textbf{$\mathbf{CoreX}$-edRVFL$^{\dagger}$} &
\textbf{edRVFL} &
\textbf{FT-Transformer} &
\textbf{RealMLP} &
\textbf{TabM} &
\textbf{TabNet} \\
\hline

ADULT
& 84.61
& 84.36
& 84.64
& \textbf{84.70}
& 83.40
& 83.64 \\

BANK\_MARKETING
& \textbf{89.94}
& 89.91
& 89.65
& 89.25
& 89.72
& 88.32 \\

CDC\_DIABETES
& \textbf{86.40}
& 86.26
& 86.11
& 86.21
& 85.36
& 86.35 \\

CENSUS\_INCOME\_KDD
& 94.60
& \textbf{94.66}
& 93.33
& 93.32
& 94.29
& 94.21 \\

SHUTTLE
& \textbf{99.26}
& 97.76
& 99.08
& 99.14
& 99.22
& 99.11 \\

SKIN\_SEGMENTATION
& \textbf{99.60}
& 96.01
& 99.31
& 99.34
& 98.32
& 98.67 \\

NDC-10K
& \textbf{91.80}
& 88.00
& 83.40
& 87.00
& 86.34
& 84.12 \\

NDC-20K
& \textbf{88.45}
& 85.80
& 86.13
& 87.05
& 86.13
& 84.84 \\

NDC-25K
& \textbf{92.60}
& 87.32
& 82.88
& 87.69
& 86.29
& 86.30 \\

NDC-30K
& \textbf{92.20}
& 87.57
& 86.02
& 88.18
& 86.02
& 85.60 \\

NDC-40K
& \textbf{92.48}
& 87.80
& 86.12
& 87.47
& 88.27
& 86.25 \\

NDC-50K
& \textbf{92.10}
& 86.92
& 86.09
& 88.03
& 88.69
& 86.43 \\

NDC-60K
& \textbf{93.30}
& 87.80
& 86.20
& 84.62
& 87.62
& 86.46 \\

NDC-70K
& \textbf{93.27}
& 87.76
& 86.20
& 86.59
& 90.34
& 86.50 \\

NDC-75K
& \textbf{92.84}
& 87.27
& 86.26
& 88.48
& 90.61
& 86.50 \\

NDC-80K
& \textbf{92.99}
& 87.53
& 86.14
& 87.64
& 90.84
& 86.77 \\

NDC-90K
& \textbf{93.31}
& 87.83
& 86.13
& 87.96
& 91.89
& 86.93 \\

NDC-100K
& \textbf{93.23}
& 87.93
& 86.08
& 88.25
& 92.38
& 87.26 \\

NDC-200K
& 93.41
& 87.86
& 85.31
& \textbf{95.04}
& 94.43
& 87.19 \\

NDC-500K
& 93.31
& 88.26
& 85.67
& \textbf{96.05}
& 95.05
& 94.07 \\

NDC-1M
& 93.48
& 88.37
& 93.33
& \textbf{96.48}
& 95.42
& 95.56 \\

NDC-5M
& 89.52
& 86.84
& 96.00
& \textbf{96.87}
& 95.81
& 96.68 \\

NDC-10M
& 89.55
& 87.81
& 96.57
& \textbf{96.91}
& 95.86
& 96.84 \\

\hline
\textbf{Average}
& \textbf{92.27}
& 88.59
& 88.55
& 90.53
& 90.97
& 89.33 \\
\hline

\end{tabular}
\end{table}

{
As shown in Table~\ref{tab:large_scale_deep}, $\mathbf{CoreX}$-edRVFL achieves the
highest overall average classification accuracy of 92.27\%. Among the
competing deep models, TabM obtains the second-highest average accuracy of
90.97\%, followed by RealMLP with 90.53\%, TabNet with 89.33\%, edRVFL
with 88.59\%, and FT-Transformer with 88.55\%. Thus, $\mathbf{CoreX}$-edRVFL improves
upon the strongest competing model, TabM, by 1.30 percentage points.
More importantly, compared with its direct baseline edRVFL, the proposed
model improves the average accuracy by 3.68 percentage points.
}

{
A dataset-wise analysis further demonstrates the consistency of the proposed
model. $\mathbf{CoreX}$-edRVFL achieves the highest classification accuracy on 16 of
the 23 datasets, corresponding to 69.57\% of the evaluated problems.
RealMLP obtains the best result on six datasets, namely Adult, NDC-200K,
NDC-500K, NDC-1M, NDC-5M, and NDC-10M, whereas edRVFL achieves the best
result on Census-Income KDD. FT-Transformer, TabM, and TabNet do not attain
the highest accuracy on any individual dataset.
}

{
Particularly strong improvements are observed over the NDC datasets ranging
from 10K to 100K samples. For example, $\mathbf{CoreX}$-edRVFL achieves 91.80\% on
NDC-10K compared with 88.00\% for edRVFL, while on NDC-100K it achieves
93.23\% compared with 87.93\% for edRVFL. Similar improvements are observed
throughout this range, indicating that the proposed CoreX mechanisms provide
substantial benefits over the underlying edRVFL architecture as the sample
size increases.
}

{
For the largest NDC datasets, particularly from 200K to 10M samples,
RealMLP becomes increasingly competitive and achieves the highest accuracy.
For instance, RealMLP obtains 95.04\%, 96.05\%, 96.48\%, 96.87\%, and
96.91\% on NDC-200K, NDC-500K, NDC-1M, NDC-5M, and NDC-10M,
respectively. Nevertheless, $\mathbf{CoreX}$-edRVFL maintains the highest average
accuracy over the complete 23-dataset benchmark and dominates the majority
of the small-to-large NDC configurations. These results indicate that the
proposed framework provides a strong overall trade-off across heterogeneous
dataset scales rather than being specialized to a particular sample-size
regime.
}

{
Overall, the extended experiment substantially broadens the empirical
validation of $\mathbf{CoreX}$-edRVFL beyond the original C-1/C-2 UCI evaluation.
The proposed method not only consistently improves upon edRVFL but also
remains competitive with representative modern deep tabular learning
models. The contribution of the individual stabilization, balancing, and
graph-structuring modules to this improvement is examined next through a
module-wise ablation study.
}

\subsection{{Module-wise Ablation Study}}
\label{sec:corex_edrvfl_ablation}

{
To quantify the individual and joint contributions of the three CoreX
components to the ensemble deep architecture, we conduct a module-wise
ablation study on 12 representative datasets covering different sample
sizes. We evaluate eight configurations: the original edRVFL without any
CoreX module; three single-module variants incorporating only the
stabilization ($S$), graph-structuring ($G$), or balancing ($B$) module;
three pairwise combinations ($SG$, $SB$, and $BG$); and the complete
$\mathbf{CoreX}$-edRVFL model integrating all three modules ($SBG$). The results are
reported in Table~\ref{tab:corex_edrvfl_ablation}.
}

\begin{table}[!t]
\centering

\caption{{Module-wise ablation study of $\mathbf{CoreX}$-edRVFL on
12 representative datasets. $S$, $B$, and $G$ denote the stabilization,
balancing, and graph-structuring modules, respectively. ``Full'' denotes
the complete $\mathbf{CoreX}$-edRVFL model integrating $S+B+G$. Boldface indicates
the highest accuracy on each dataset.}}
\label{tab:corex_edrvfl_ablation}
\renewcommand{\arraystretch}{1.15}
\setlength{\tabcolsep}{4.2pt}
\small
\begin{tabular}{lcccccccc}
\hline
\textbf{Dataset}
& \textbf{edRVFL}
& \textbf{S}
& \textbf{G}
& \textbf{B}
& \textbf{SG}
& \textbf{SB}
& \textbf{BG}
& \textbf{Full$^{\dagger}$} \\
\hline

ADULT
& 84.36
& 84.41
& 84.60
& 84.43
& 84.58
& 84.59
& 84.53
& \textbf{84.61} \\

CDC\_DIABETES
& 86.26
& 86.29
& 86.36
& 86.32
& 86.37
& 86.36
& 86.29
& \textbf{86.40} \\

SHUTTLE
& 97.76
& 98.21
& 98.26
& 98.69
& 98.75
& 98.68
& 98.51
& \textbf{99.26} \\

SKIN\_SEGMENTATION
& 96.01
& 97.03
& 97.59
& 97.16
& 98.79
& 98.80
& 98.22
& \textbf{99.60} \\

NDC-10K
& 88.00
& 88.00
& 89.90
& 90.60
& 91.60
& 91.10
& 88.90
& \textbf{91.80} \\

NDC-25K
& 87.32
& 87.39
& 88.72
& 91.56
& 92.00
& 92.08
& 88.00
& \textbf{92.60} \\

NDC-40K
& 87.80
& 88.23
& 89.65
& 91.50
& 91.70
& 91.83
& 88.28
& \textbf{92.48} \\

NDC-70K
& 87.76
& 87.89
& 89.57
& 92.21
& 93.14
& 92.57
& 89.41
& \textbf{93.27} \\

NDC-100K
& 87.93
& 88.34
& 89.70
& 92.21
& 92.62
& 92.80
& 89.63
& \textbf{93.23} \\

NDC-500K
& 88.26
& 88.61
& 89.77
& 92.31
& 92.61
& 92.04
& 89.64
& \textbf{93.31} \\

NDC-5M
& 86.84
& 87.01
& 88.29
& 89.51
& 89.16
& 89.45
& 88.34
& \textbf{89.52} \\

NDC-10M
& 87.81
& 87.00
& 88.28
& \textbf{89.55}
& 89.23
& 89.12
& 88.40
& \textbf{89.55} \\

\hline
\textbf{Average}
& 88.84
& 89.03
& 90.06
& 91.34
& 91.71
& 91.62
& 89.85
& \textbf{92.14} \\

\textbf{Avg. Rank}
& 7.88
& 7.08
& 4.88
& 3.88
& 2.75
& 2.96
& 5.54
& \textbf{1.04} \\

\hline
\end{tabular}
\end{table}

{
Table~\ref{tab:corex_edrvfl_ablation} shows that the complete
$\mathbf{CoreX}$-edRVFL architecture provides the strongest overall performance.
The baseline edRVFL obtains an average classification accuracy of
88.84\% and an average rank of 7.88. In contrast, integrating all three
CoreX modules increases the average accuracy to 92.14\%, corresponding
to an absolute improvement of 3.30 percentage points, while reducing
the average rank to 1.04. The full model therefore achieves both the
highest average accuracy and the best overall rank among all eight
configurations.
}

{
The single-module experiments provide insight into the contribution of
each component. The stabilization module ($S$) improves the average
accuracy from 88.84\% to 89.03\%, indicating a modest but consistent
benefit from regulating the randomized hidden representations. The
graph-structuring module ($G$) provides a larger improvement, reaching
90.06\%. Among the individual modules, the balancing module ($B$)
produces the strongest performance, achieving an average accuracy of
91.34\% and an average rank of 3.88. This result indicates that
controlling redundant and highly correlated features in the direct
connections contributes substantially to the predictive performance of
the deep ensemble architecture.
}

{
The two-module configurations further reveal complementary interactions
among the proposed mechanisms. The $SG$ and $SB$ configurations achieve
average accuracies of 91.71\% and 91.62\%, respectively, substantially
improving upon the original edRVFL. Their average ranks of 2.75 and 2.96
are also considerably better than those of the corresponding
single-module variants. In contrast, the $BG$ configuration obtains an
average accuracy of 89.85\% and an average rank of 5.54. This result
indicates that the contribution of the modules is not simply additive;
rather, their effectiveness depends on their interaction within the
overall feature representation.
}

{
Most importantly, none of the reduced configurations matches the
performance of the complete model. $\mathbf{CoreX}$-edRVFL achieves the highest
accuracy on 11 of the 12 datasets and ties with the $B$ variant for the
highest accuracy on NDC-10M. Its average accuracy of 92.14\% is higher
than those of the strongest two-module variants, $SG$ (91.71\%) and
$SB$ (91.62\%), by 0.43 and 0.52 percentage points, respectively.
The improvement is even clearer in terms of ranking, where the full
model achieves an average rank of 1.04 compared with 2.75 for $SG$,
2.96 for $SB$, and 3.88 for the strongest single-module configuration
$B$.
}

{
These observations demonstrate that the improvement achieved by
$\mathbf{CoreX}$-edRVFL cannot be attributed to any single component. The three
modules address complementary aspects of the edRVFL architecture:
$S$ regulates randomized hidden representations, $B$ controls redundant
feature propagation through the direct links, and $G$ incorporates
inter-feature relationships during output-weight estimation. Their
joint integration yields the most consistent performance across the
evaluated datasets and supports the unified design of $\mathbf{CoreX}$-edRVFL.
}

{
Having established the contribution of the individual CoreX modules,
we next investigate whether the resulting predictive improvement comes
at the cost of substantial computational overhead by comparing model
size, fitting time, and inference time with edRVFL and representative
deep tabular learning models.
}

\subsection{{Computational Efficiency}}
\label{sec:corex_edrvfl_efficiency}

{
We further evaluate the computational characteristics of $\mathbf{CoreX}$-edRVFL in
terms of model size, fitting time, and inference time. The comparison includes
edRVFL, FT-Transformer, RealMLP, TabM, and TabNet. The experiments are
conducted on six representative real-world datasets: Adult, Bank Marketing,
CDC Diabetes, Census-Income KDD, Shuttle, and Skin Segmentation. For each
method, we report the average number of model parameters, fitting time, and
inference time across these datasets. The results are summarized in
Table~\ref{tab:computational_efficiency_full}.
}

\begin{table}[!t]
\centering

\caption{{Dataset-wise computational efficiency comparison
of $\mathbf{CoreX}$-edRVFL with edRVFL and representative deep tabular learning models
on six real-world datasets. The evaluation considers model parameters,
fitting time, and inference time. Lower values are preferable. Boldface and
underlined values indicate the best and second-best results, respectively.}}
\label{tab:computational_efficiency_full}
\renewcommand{\arraystretch}{1.15}
\setlength{\tabcolsep}{4.2pt}
\small

\textbf{{(a) Number of parameters}}\\[2mm]

\begin{tabular}{lrrrrrr}
\hline
\textbf{Dataset}
& \textbf{$\mathbf{CoreX}$-edRVFL$^{\dagger}$}
& \textbf{edRVFL}
& \textbf{FT-Transformer}
& \textbf{RealMLP}
& \textbf{TabM}
& \textbf{TabNet} \\
\hline

ADULT
& \underline{2,154}
& \textbf{936}
& 15,318
& 80,049
& 51,756
& 10,248 \\

BANK\_MARKETING
& \underline{1,836}
& \textbf{720}
& 11,862
& 47,703
& 44,628
& 7,224 \\

CDC\_DIABETES
& \underline{520}
& \textbf{344}
& 9,942
& 29,733
& 40,668
& 5,544 \\

CENSUS\_INCOME\_KDD
& \underline{2,412}
& \textbf{1,856}
& 34,134
& 256,155
& 90,564
& 26,712 \\

SHUTTLE
& \textbf{1,407}
& \underline{1,932}
& 9,339
& 23,190
& 41,664
& 4,912 \\

SKIN\_SEGMENTATION
& \underline{786}
& \textbf{272}
& 8,790
& 18,951
& 38,292
& 4,536 \\

\hline
\textbf{Average}
& \underline{1,519}
& \textbf{1,010}
& 14,898
& 75,964
& 51,262
& 9,863 \\
\hline
\end{tabular}

\vspace{3mm}

\textbf{{(b) Fitting time (s)}}\\[2mm]

\begin{tabular}{lrrrrrr}
\hline
\textbf{Dataset}
& \textbf{$\mathbf{CoreX}$-edRVFL$^{\dagger}$}
& \textbf{edRVFL}
& \textbf{FT-Transformer}
& \textbf{RealMLP}
& \textbf{TabM}
& \textbf{TabNet} \\
\hline

ADULT
& \underline{2.030}
& \textbf{0.286}
& 54.402
& 5.383
& 9.216
& 6.978 \\

BANK\_MARKETING
& \underline{1.420}
& \textbf{0.215}
& 26.397
& 4.724
& 10.048
& 10.512 \\

CDC\_DIABETES
& \underline{1.730}
& \textbf{0.510}
& 53.305
& 23.329
& 48.584
& 97.071 \\

CENSUS\_INCOME\_KDD
& \underline{5.760}
& \textbf{1.972}
& 1101.571
& 32.094
& 53.228
& 269.104 \\

SHUTTLE
& \underline{0.298}
& \textbf{0.224}
& 19.996
& 4.077
& 10.151
& 19.884 \\

SKIN\_SEGMENTATION
& \underline{2.921}
& \textbf{0.424}
& 54.978
& 14.496
& 44.218
& 48.662 \\

\hline
\textbf{Average}
& \underline{2.360}
& \textbf{0.605}
& 218.442
& 14.017
& 29.241
& 75.369 \\
\hline
\end{tabular}

\vspace{3mm}

\textbf{{(c) Inference time (s)}}\\[2mm]

\begin{tabular}{lrrrrrr}
\hline
\textbf{Dataset}
& \textbf{$\mathbf{CoreX}$-edRVFL$^{\dagger}$}
& \textbf{edRVFL}
& \textbf{FT-Transformer}
& \textbf{RealMLP}
& \textbf{TabM}
& \textbf{TabNet} \\
\hline

ADULT
& 0.151
& \underline{0.131}
& 0.285
& \textbf{0.097}
& 0.183
& 0.402 \\

BANK\_MARKETING
& \underline{0.063}
& \textbf{0.044}
& 0.092
& 0.075
& 0.114
& 0.169 \\

CDC\_DIABETES
& \underline{0.145}
& \textbf{0.132}
& 0.458
& 0.298
& 0.189
& 0.794 \\

CENSUS\_INCOME\_KDD
& 0.875
& \textbf{0.579}
& 5.014
& \underline{0.801}
& 2.736
& 4.274 \\

SHUTTLE
& \textbf{0.036}
& 0.068
& \underline{0.047}
& 0.082
& 0.062
& 0.209 \\

SKIN\_SEGMENTATION
& 0.237
& \textbf{0.131}
& 0.346
& \underline{0.145}
& 0.151
& 0.761 \\

\hline
\textbf{Average}
& 0.251
& \textbf{0.181}
& 1.040
& \underline{0.250}
& 0.572
& 1.101 \\
\hline

\end{tabular}
\end{table}

{
Table~\ref{tab:computational_efficiency_full} presents the dataset-wise
computational characteristics of all six models. In terms of model size,
$\mathbf{CoreX}$-edRVFL remains highly compact across all evaluated datasets. It uses
an average of only 1,519 parameters, compared with 1,010 for edRVFL,
14,898 for FT-Transformer, 75,964 for RealMLP, 51,262 for TabM, and
9,863 for TabNet. Although $\mathbf{CoreX}$-edRVFL introduces additional parameters
relative to its edRVFL backbone, its model size remains substantially
smaller than those of the representative deep learning models.
}

{
A similar pattern is observed for fitting time. The average fitting time
of $\mathbf{CoreX}$-edRVFL is 2.360~s compared with 0.605~s for edRVFL. This
additional cost arises from the stabilization, correlation-based balancing,
and graph-structured regularization operations introduced by the CoreX
framework. Nevertheless, $\mathbf{CoreX}$-edRVFL remains substantially faster to fit
than FT-Transformer (218.442~s), RealMLP (14.017~s), TabM (29.241~s),
and TabNet (75.369~s). In particular, $\mathbf{CoreX}$-edRVFL is approximately
92.6$\times$, 5.9$\times$, 12.4$\times$, and 31.9$\times$ faster than
FT-Transformer, RealMLP, TabM, and TabNet, respectively, in terms of
average fitting time.
}

{
The dataset-wise results further illustrate this advantage. On
Census-Income KDD, for example, $\mathbf{CoreX}$-edRVFL requires only 5.760~s for
fitting, whereas FT-Transformer requires 1101.571~s, RealMLP 32.094~s,
TabM 53.228~s, and TabNet 269.104~s. This demonstrates that the
computational advantage of the randomized learning framework becomes
particularly pronounced on larger real-world datasets.
}

{
For inference, edRVFL achieves the lowest average time of 0.181~s,
followed by RealMLP at 0.250~s and $\mathbf{CoreX}$-edRVFL at 0.251~s.
Thus, $\mathbf{CoreX}$-edRVFL provides inference efficiency comparable to RealMLP
while remaining considerably faster than FT-Transformer (1.040~s),
TabM (0.572~s), and TabNet (1.101~s). $\mathbf{CoreX}$-edRVFL also achieves the
lowest inference time on the Shuttle dataset, requiring only 0.036~s.
These results indicate that the additional CoreX mechanisms primarily
increase training-side computations without imposing substantial inference
overhead.
}

{
Overall, $\mathbf{CoreX}$-edRVFL introduces a moderate computational overhead over
the lightweight edRVFL baseline but retains the principal efficiency
advantages of randomized learning. When considered together with the
large-scale predictive results, where $\mathbf{CoreX}$-edRVFL achieves an average
accuracy of 92.27\%, the computational evaluation demonstrates a favorable
accuracy--efficiency trade-off: the proposed model substantially improves
predictive performance while requiring markedly fewer parameters and much
shorter fitting times than representative deep tabular learning models.
}

\subsection{Robustness under Feature Missingness and Label Noise}
\label{sec:additional_robustness}

\begin{table*}[!htbp]
\centering

\caption{{
Robustness comparison of RVFL and the proposed $\mathbf{CoreX}$-RVFL
variants under feature missingness and label noise at corruption levels
of 5\%, 10\%, 15\%, 20\%, and 30\%.
}}
\label{tab:additional_robustness}

\small
\renewcommand{\arraystretch}{1.18}
\setlength{\tabcolsep}{1.5pt}

\begin{tabular*}{\textwidth}{
@{\extracolsep{\fill}}
lccccccc
@{}
}

\toprule

\textbf{Model}
&
\makecell[c]{\textbf{audiology}\\\textbf{\_std}}
&
\makecell[c]{\textbf{conn\_bench}\\\textbf{\_sonar\_mines}\\\textbf{\_rocks}}
&
\textbf{parkinsons}
&
\makecell[c]{\textbf{statlog}\\\textbf{\_australian}\\\textbf{\_credit}}
&
\makecell[c]{\textbf{statlog}\\\textbf{\_vehicle}}
&
\makecell[c]{\textbf{vertebral}\\\textbf{\_column}\\\textbf{\_3clases}}
&
\makecell[c]{\textbf{Overall}\\\textbf{Avg.}}
\\

\midrule

\multicolumn{8}{c}{\textbf{(a) Feature Missingness}}
\\
\addlinespace[0.15em]

RVFL \cite{pao1994learning}
& (63.28, 4.49)
& (65.37, 1.31)
& (83.18, 0.60)
& (68.43, 0.43)
& (70.46, 4.22)
& (61.35, 2.98)
& (68.68, 2.34)
\\

$\mathbf{CoreX}$-RVFL-S$^{\dagger}$
& (65.64, 4.24)
& (69.17, 1.84)
& (83.18, 0.50)
& (68.64, 0.24)
& (71.08, 4.35)
& (62.58, 2.60)
& (70.05, 2.30)
\\

$\mathbf{CoreX}$-RVFL-B$^{\dagger}$
& (64.62, 4.84)
& (67.80, 1.66)
& (83.59, 0.73)
& (69.10, 0.21)
& (71.24, 4.69)
& (62.26, 2.83)
& (69.77, 2.49)
\\

$\mathbf{CoreX}$-RVFL-G$^{\dagger}$
& (64.72, 4.61)
& (70.93, 1.00)
& \textbf{(85.23, 0.60)}
& (68.99, 0.18)
& (71.15, 4.50)
& (67.55, 2.99)
& (71.43, 2.32)
\\

\textbf{$\mathbf{CoreX}$-RVFL$^{\dagger}$}
& \textbf{(66.67, 3.92)}
& \textbf{(76.68, 2.01)}
& (84.62, 0.73)
& \textbf{(69.13, 0.24)}
& \textbf{(72.02, 4.50)}
& \textbf{(70.26, 2.70)}
& \textbf{(73.23, 2.35)}
\\

\addlinespace[0.25em]
\midrule
\multicolumn{8}{c}{\textbf{(b) Label Noise}}
\\
\addlinespace[0.15em]

RVFL \cite{pao1994learning}
& (67.69, 3.16)
& (66.54, 2.24)
& (83.18, 1.35)
& (68.09, 0.19)
& (80.17, 1.08)
& (64.45, 1.45)
& (71.69, 1.58)
\\

$\mathbf{CoreX}$-RVFL-S$^{\dagger}$
& (69.23, 2.65)
& (70.63, 1.36)
& (83.59, 0.86)
& (68.35, 0.15)
& (80.92, 1.61)
& (65.68, 1.22)
& (73.07, 1.31)
\\

$\mathbf{CoreX}$-RVFL-B$^{\dagger}$
& (68.82, 2.85)
& (68.68, 2.26)
& (84.10, 0.65)
& (68.87, 0.14)
& (80.31, 1.55)
& (65.48, 1.46)
& (72.71, 1.49)
\\

$\mathbf{CoreX}$-RVFL-G$^{\dagger}$
& (68.31, 2.70)
& (71.90, 2.38)
& \textbf{(85.95, 0.77)}
& (68.64, 0.32)
& (80.33, 1.91)
& (72.00, 3.28)
& (74.52, 1.89)
\\

\textbf{$\mathbf{CoreX}$-RVFL$^{\dagger}$}
& \textbf{(69.74, 2.36)}
& \textbf{(79.02, 2.02)}
& (85.64, 0.56)
& \textbf{(68.96, 0.25)}
& \textbf{(81.35, 1.76)}
& \textbf{(76.13, 2.87)}
& \textbf{(76.81, 1.64)}
\\

\bottomrule

\end{tabular*}

\vspace{0.35em}

\begin{minipage}{\textwidth}
\footnotesize
\raggedright
{
Each entry is reported as (Avg. Acc., Std. Dev.), where Avg. Acc. denotes
the average classification accuracy across the five corruption levels
(5\%, 10\%, 15\%, 20\%, and 30\%), and Std. Dev. denotes the corresponding
standard deviation across these levels. Boldface indicates the highest
Avg. Acc. for each dataset. $^{\dagger}$ denotes the proposed models.
The Overall Avg. column reports the average of the dataset-wise Avg. Acc.
and Std. Dev. values.
}
\end{minipage}

\end{table*}

{
To further assess whether the observed robustness is specific to additive
Gaussian perturbations, we additionally evaluated all models under two
distinct and practically relevant corruption mechanisms: \emph{feature
missingness} and \emph{label noise}. Corruption ratios
$p\in\{0.05,0.10,0.15,0.20,0.30\}$ were considered. The original
cross-validation partitions and evaluation protocol were retained for all
models to ensure a controlled and directly comparable analysis.}
{
For the feature-missingness experiment, missing entries were introduced at
the individual feature-value level rather than by removing complete samples
or complete features. Specifically, for a corruption ratio $p$, a random
mask having the same dimension as the feature matrix was generated, and
approximately $100p\%$ of the feature entries were selected uniformly at
random for corruption. The selected entries were replaced by zero in the
standardized feature space. Since standardization centers each feature around
zero, this operation corresponds to replacing a missing observation by the
training-feature mean in the standardized representation and avoids assigning
an artificially large or out-of-range value to a missing entry. The class
labels were kept unchanged in this experiment. The same corruption level and
corresponding corrupted data were used for every competing model so that
performance differences resulted from the learning algorithms rather than
from different missing-value realizations.}
{
For the label-noise experiment, the input features were kept unchanged and noise was introduced \emph{only into the training labels} of each
cross-validation fold. For a corruption ratio $p$, exactly
$\lfloor pM_{\mathrm{tr}}\rfloor$ training instances were randomly selected
without replacement, where $M_{\mathrm{tr}}$ denotes the number of training
samples in the corresponding fold. For each selected instance, its original
class label was replaced by a randomly selected label from the remaining
classes, thereby guaranteeing that every selected label was actually
corrupted. Importantly, neither the test features nor the ground-truth test
labels were altered by the label-noise procedure. Thus, models were trained
using noisy supervision but were always evaluated against the original clean
test labels, preventing artificial modification of the evaluation target.
The same noisy training labels were provided to all competing models at a
given corruption level to ensure a fair paired comparison.}
{
For each corruption type and each corruption ratio, model evaluation was
performed using the same cross-validation protocol employed in the clean-data
experiments. No information from the test labels was used during corruption,
training, preprocessing, or model selection. Table~\ref{tab:additional_robustness}
summarizes performance over the five corruption levels. Under feature
missingness, $\mathbf{CoreX}$-RVFL achieves the highest overall average
accuracy of 73.23\%, compared with 68.68\% for RVFL, corresponding to an
improvement of 4.55 percentage points. Similarly, under label noise,
$\mathbf{CoreX}$-RVFL obtains the highest overall average accuracy of
76.81\%, exceeding the 71.69\% obtained by RVFL by 5.12 percentage points.
In both corruption settings, $\mathbf{CoreX}$-RVFL achieves the highest
average accuracy on five of the six datasets, whereas
$\mathbf{CoreX}$-RVFL-G provides the best result on the
{parkinsons} dataset. The consistent advantage across multiple
corruption mechanisms and progressively increasing corruption ratios
therefore indicates that the robustness of the proposed framework is not
restricted to additive Gaussian perturbations.
}

\section*{Acknowledgment}
The Council of Scientific and Industrial Research (CSIR), New Delhi, provided a fellowship for M. Sajid's research under the grant 09/1022(13847)/2022-EMR-I.
\bibliography{ref.bib}
\bibliographystyle{unsrtnat}